\pdfoutput=1
\documentclass[acmtog,nonacm]{acmart}

\setcopyright{none}
\renewcommand\footnotetextcopyrightpermission[1]{}
\usepackage{amsmath}
\usepackage{bm}
\usepackage{mathtools}
\usepackage{booktabs}
\usepackage{multirow}
\usepackage{tabularx}
\usepackage{array}
\usepackage{subcaption}
\usepackage{enumitem}
\usepackage[capitalize,noabbrev]{cleveref}

\crefname{equation}{Eq.}{Eqs.}
\Crefname{equation}{Equation}{Equations}
\crefname{figure}{Fig.}{Figs.}
\Crefname{figure}{Figure}{Figures}
\crefname{table}{Table}{Tables}
\Crefname{table}{Table}{Tables}
\crefname{section}{Sec.}{Secs.}
\Crefname{section}{Section}{Sections}
\crefname{appendix}{App.}{Apps.}
\Crefname{appendix}{Appendix}{Appendices}

\newcommand{\R}{\mathbb{R}}
\newcommand{\SO}[1]{\mathrm{SO}(#1)}

\newcommand{\T}{^{\top}}

\begin{document}

\title{PhysFauna: World-Grounded 3D Quadruped Motion Across Species}

\author{Yuhan Wu}
\email{yoharol@outlook.com}
\affiliation{%
  \institution{The University of Tokyo}
  \city{Tokyo}
  \country{Japan}
}
\affiliation{%
  \institution{Autodesk Research}
  \city{Toronto}
  \country{Canada}
}

\author{Jenmy Zhang}
\email{jenmy.zhang@autodesk.com}
\affiliation{%
  \institution{Autodesk Research}
  \city{Toronto}
  \country{Canada}
}

\begin{abstract}
Wildlife footage offers diverse examples of natural quadruped movement that can serve as reference for character animation.
However, recovering 3D quadruped motion in a gravity-aligned world frame from monocular video remains challenging and underconstrained.
Limited public 3D quadruped mocap exists mostly for dogs and horses, and in our experiments, a model trained on these datasets alone struggles to generalize in the wild.
We introduce \textbf{PhysFauna}, a two-phase framework for recovering world-space 3D quadruped motion from monocular video.
In the first phase, an offline optimizer estimates camera motion and bone lengths per clip, solves for rigid-body balance and contacts, and refines limb poses with inverse kinematics.
It yields $20{,}906$ quality-scored trajectories across $23$ species with one shared skeleton.
In the second phase, we train a Temporal Transformer on motion capture and on all reconstructed training clips instead of only the best ones, weighting supervision by reconstruction quality and augmenting camera estimates with noise.
Without species labels, the network estimates bone lengths for each clip and holds them fixed across frames.
On moving-camera renders of a held-out horse, PhysFauna follows the true world path with a median error of $0.23\text{ m}$ when scaled to the true body size, recovers relative foot positions more accurately than AniMer and 3D-Fauna, and reduces pose error relative to the kinematic stage of PhysPony.
On unseen wildlife videos, the slowest paw in each frame, which should stand still, moves less than half as fast as in Kirin.
The contacts of the reconstructed corpus follow a known rule of locomotion: the faster an animal moves, the smaller the share of a stride that each foot spends on the ground.
A simulated body driven only by joint torques can track the recovered motions, and we also retarget them to skinned meshes.
Project page: \url{https://yuhan-wu.xyz/PhysFauna/}.

\end{abstract}



\begin{teaserfigure}
  \centering
  \includegraphics[width=\textwidth]{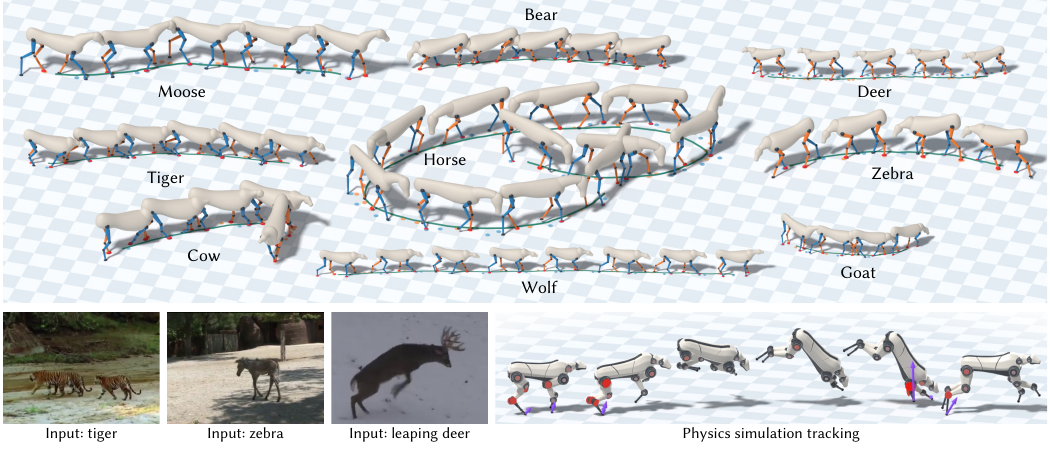}
  \caption{\textbf{PhysFauna recovers 3D quadruped motion in world coordinates from monocular video.} Top: network predictions for nine species on unseen videos. Each animal follows its recovered path and footfalls. Orange legs are left, blue legs are right, and red paws are in contact. Sizes are nominal, and we chose where to place the animals on the shared floor. Bottom: input frames, and a physics simulation that tracks the leaping deer using only joint torques. This leap is a separate clip (video: Backwoods Life), reconstructed by our offline solver, with poses spread apart for display. Redder discs mean more joint torque, and purple arrows are ground forces.}
  \Description{Top: nine clay animals, each repeated along a green path on a checkerboard floor, with a horse walking in a circle at the center. Bottom: video frames of a tiger, a zebra, and a leaping deer, and six robot-like poses of the simulated deer from crouch through flight to the next stride.}
  \label{fig:teaser}
\end{teaserfigure}

\maketitle

\section{Introduction}
\label{sec:intro}

Recovering physically plausible, world-grounded 3D quadruped motion from monocular video is valuable for animation, wildlife analysis, and physics-based animal character control. 
However, turning casual wildlife footage into usable 3D motion remains difficult. 
Animals vary dramatically in body proportions and gaits.
Real-world footage is captured by moving cameras without depth sensors or known scale, and physically convincing motion requires coherent global trajectories, constant bone lengths, and reliable ground contacts. 
Meanwhile, collecting multi-view 3D capture data to cover this diversity is rarely feasible outside controlled settings.

For humans, large motion capture datasets have enabled feed-forward world-space reconstructors~\cite{shin2024wham,shen2024gvhmr}.
Quadrupeds lack comparable data, as multi-view capture datasets remain limited mainly to dogs~\cite{zhang2018mode} and horses~\cite{li2024poses}.
Recent single-image reconstructors such as 3D-Fauna~\cite{li2024fauna} and AniMer~\cite{lyu2025animer} cover many species, while MagicPony~\cite{wu2023magicpony} trains one model per category. All predict a mesh in the camera frame. Predicting each frame independently introduces temporal jitter and inconsistent body morphology across a sequence, and recovering travel additionally requires camera motion and a consistent scale. Meanwhile, species-specific video models trained on specialized mocap data cannot generalize across quadrupeds.
Wildlife video pipelines such as Kirin~\cite{zhao2026kirin} fit a body model to 2D keypoints and add global travel from a 3D point tracker, which gives world-space motion for $23$ species. The resulting trajectories provide a reference for studying how physical constraints affect foot motion.
Physics-based tracking can enforce contact through simulation. For example, PhysPony~\cite{huang2026physpony} uses a horse-specific rig and a controller trained on motion capture. Adapting the controller to individual videos adds substantial computation, which limits scaling to thousands of clips across species.

A model trained on dog and horse motion capture alone leaves large residuals on unseen wildlife tracks.
\Cref{fig:s0_transfer_fail} shows two examples.
A rhino and a tiger get legs that are too long for their bodies, close to the proportions of the dogs and horses in the training data (see \cref{sec:priors}).
Our work is established on the principle that simple motion cues transfer across species.
For example, the motion of a foot relative to the trunk can help identify when the foot is planted and how the body moves over it.
We can therefore use dog and horse motion capture to provide soft guidance on foot contact, forward speed, and turn rate for reconstructing the motion of other species.
Meanwhile, modern 2D keypoint detectors already track diverse animals reliably in monocular video.
Our key insight is that combining these transferable motion cues with 2D tracks, background camera motion, and simple rigid-body physics can help recover physically grounded 3D motion for diverse quadrupeds offline, with one shared skeleton layout and without 3D labels.

Building on this insight, we present \textbf{PhysFauna}, a framework that turns mocap priors and 2D wildlife tracks into world-grounded 3D quadruped motion across species (see \cref{fig:teaser,fig:pipeline}).
We first build a four-stage offline optimizer using a unified quadruped skeleton and a simplified single-rigid-body (SRB) support model (\cref{sec:offline}).
Solving for camera motion, body proportions, foot contacts, and limb poses all at once can fall into poor local minima.
Instead, our solver locks one subproblem at a time.
Specifically, we first use static background tracks to separate camera motion from animal travel, then calibrate clip-constant bone lengths, refine foot contacts and ground support with SRB balance, and finally remove limb flips with inverse kinematics.
Our solver needs no simulation controller and only a static template skeleton and a nominal leg length for each species, so we run it across $23$ quadruped species from AiM3D~\cite{zhao2026kirin} to build a dataset of $20{,}906$ world-space 3D trajectories, each automatically scored on five physical and visual quality metrics.

While offline optimization recovers physically consistent trajectories, it takes about a minute per clip on CPU and sees only the evidence of that clip. Monocular 2D tracks leave depth ambiguous, so shaky cameras, fast motion, and noisy detections still leave visible errors in many fits.
However, quadruped locomotion follows low-dimensional patterns that recur from stride to stride and across species. A network can learn them from many clips, whereas the errors of single fits vary from clip to clip.
Therefore, we train a single feed-forward Temporal Transformer on our reconstructed wildlife dataset together with existing mocap data (\cref{sec:neural_method}). On rendered horse videos with ground truth, it lowers the pose error of the offline fits by more than half (\cref{sec:eval_ext}).
A strict quality filter would discard over four fifths of the reconstructed clips.
We keep all of them, because failures are usually local: a brief foot slip does not invalidate the bone lengths, the camera motion, or the other limbs.
Each clip's quality scores weight the matching training losses, so an imperfect clip still teaches what it recovered well.
We also add synthetic camera rotation noise so the model handles uncalibrated moving cameras at test time.
To generalize without species labels or known scale, the network predicts motion in spine-normalized Gravity-View coordinates with constant bone lengths per clip by construction.
At test time, PhysFauna takes 2D keypoint tracks and lightweight camera analysis, recovering world-space 3D motion in a few milliseconds per clip.
Starting from RGB frames, the complete pipeline runs at a median of $15.1$ frames per second.

We first evaluate whole motions in world space: long paths of animals in the wild, paths against ground truth on moving-camera renders of a held-out horse, and the drift when an animal returns to the same place.
We then compare with single-image methods, video-based methods, and methods made for horses on wildlife and horse videos.
We also show that the recovered contacts change with speed as in real animals, and that a simulated body driven only by joint torques can carry out the motions.
Beyond reconstruction, our pipeline produces a large-scale, physically grounded 3D wildlife motion dataset spanning $23$ species.
Its trajectories can be retargeted to skinned meshes and open the door to broader tasks such as generative modeling of wildlife motion.
In summary, our work makes three main contributions:
\begin{itemize}
  \item We train lightweight prior networks on existing dog and horse motion capture data to predict scale-normalized contact, speed, and initial pose cues for offline fitting.
  \item We formulate a four-stage offline optimizer that sequentially decouples camera travel, constant bone lengths, contact grounding with SRB balance, and limb poses to avoid poor local minima, producing a large-scale dataset of $20{,}906$ world-space 3D trajectories across $23$ species.
  \item We distill all reconstructed training clips, not only the best ones, into a single feed-forward Temporal Transformer that predicts world-space 3D motion from 2D tracks and camera motion without species labels. Compared with training only on clips that pass a strict filter, this lowers the 2D error on unseen wildlife and leaves fewer paws floating. The network runs in a few milliseconds per clip and at a median of $15.1$ frames per second end-to-end from RGB frames.
\end{itemize}

\section{Related Work}
\label{sec:related}

\subsection{Animal Pose and Shape}

Statistical models led by SMAL~\cite{zuffi2017smal} fit articulated shape and pose parameters to 2D keypoints and silhouettes~\cite{zuffi2018lions,zuffi2019safari,biggs2020wldo}.
Further species-specific models have been developed for dogs, adding breed variations and ground-contact constraints~\cite{rueegg2022barc,rueegg2023bite}, and for horses, introducing equine templates and pose priors such as hSMAL and Dessie~\cite{li2021hsmal,li2024dessie}.
Without fixed shape families, template-free neural methods optimize articulated geometry directly from video with differentiable rendering~\cite{yang2021lasr,yang2022banmo}. Animal Avatars~\cite{sabathier2024animalavatar} starts from the SMAL template instead, and DOVE~\cite{wu2023dove} learns a category model from video collections and then predicts from a single image. Per-clip optimization is slow and fragile under occlusion, fast motion, or limited viewpoints, often yielding unstable geometry.

Among recent feed-forward regressors, MagicPony~\cite{wu2023magicpony} learns one model per category, while 3D-Fauna~\cite{li2024fauna} and AniMer~\cite{lyu2025animer} generalize across species using 2D and 3D image datasets~\cite{yang2022apt36k,xu2023animal3d}. All of them predict each frame independently in the camera frame.
Video methods use motion cues to resolve some of these ambiguities. 4D-Fauna~\cite{zhao2025aim} adapts 3D-Fauna to a clip using silhouettes, keypoints and temporal regularization. For equines, 4DEquine~\cite{lyu20264dequine} combines a temporal regressor with per-clip optimization to align a mesh to image evidence. Both recover camera-relative geometry. Kirin~\cite{zhao2026kirin} builds the AiM3D dataset by lifting internet videos into world coordinates with kinematic fitting. We use its archived 2D tracks for our training corpus and for the wildlife tests, run off-the-shelf ViTPose-H~\cite{xu2022vitpose} where we start from RGB frames, and evaluate its 3D poses both as a baseline and as candidate supervision.

\subsection{World-Space Motion Recovery}

Separating camera motion from body travel using foreground landmarks alone is underdetermined. For humans, GLAMR~\cite{yuan2022glamr} predicts global trajectories from local pose motion, while SLAHMR~\cite{ye2023slahmr} combines visual SLAM, 3D tracking~\cite{rajasegaran2022phalp}, and learned motion priors~\cite{rempe2021humor} in sequence optimization. WHAM~\cite{shin2024wham} combines angular velocity and contact prediction. GVHMR~\cite{shen2024gvhmr} regresses pose in a gravity-aligned camera frame to resolve orientation ambiguity.
Animals are harder because body proportions vary widely across species, and multi-species 3D ground truth mocap data is rare.
Unlike camera-space video methods, our method separates camera and animal motion offline using static background tracks, then uses Gravity-View coordinates~\cite{shen2024gvhmr} in a Temporal Transformer without species labels.

\subsection{Physics-Based Motion Capture}

Gait studies relate footfall timing and limb work to speed, body size, and limb design~\cite{hildebrand1965symmetrical,alexander1989optimization,usherwood2020limbing}. Motion capture exists mainly for dogs~\cite{zhang2018mode} and horses~\cite{li2024poses}.
In human video, rigid-body balance reduces floating and foot skating~\cite{rempe2020contact,shimada2020physcap,shimada2021neural}, and later work adds reinforcement-learning tracking policies~\cite{yuan2021simpoe,luo2023embodiedpose}. PhysDiff~\cite{yuan2023physdiff} uses a physics simulator inside human motion generation, and PPR~\cite{yang2023ppr} couples differentiable physics with video reconstruction of humans and quadrupeds.
For horses, PhysPony~\cite{huang2026physpony} combines metric camera estimation, frozen Dessie features~\cite{li2024dessie}, and test-time simulation refinement of a horse-specific hSMAL~\cite{li2021hsmal} controller.
We instead enforce generic single-rigid-body balance and friction-cone constraints~\cite{caron2017zmp,winkler2018towr} offline across species, and distill the resulting world-space trajectories into a fast feed-forward network. \Cref{tab:positioning} lists what each baseline outputs and which quantities we compare.

\begin{table}[!htb]
  \centering\footnotesize
  \caption{\textbf{Comparison scope across evaluated methods.} Each baseline is evaluated on the quantities it estimates.}
  \label{tab:positioning}
  \begin{tabular*}{\columnwidth}{@{\extracolsep{\fill}}lll@{}}
    \toprule
    \textbf{Method} & \textbf{Output} & \textbf{Comparison} \\
    \midrule
    3D-Fauna~\cite{li2024fauna} & Image mesh & Projection, feet \\
    AniMer~\cite{lyu2025animer} & Image mesh & Projection, feet \\
    4D-Fauna~\cite{zhao2025aim} & Video mesh & Projection, feet \\
    4DEquine~\cite{lyu20264dequine} & Horse sequence & Projection, feet \\
    Kirin~\cite{zhao2026kirin} & 3D sequence & Drift, paw motion, simulation \\
    PhysPony~\cite{huang2026physpony} & Horse sequence & Pose, travel, simulation \\
    \textbf{PhysFauna} & 3D sequence & All tests \\
    \bottomrule
  \end{tabular*}
\end{table}

\section{Mocap Priors}
\label{sec:priors}

Our motion capture contains about 27 minutes of dog motion and 47 minutes of horse motion. The priors train on at most 21 minutes per species, and the rest is kept for validation and testing. We first define a world-space body representation that can be shared across species, then describe the motion cues we use as priors across animal families, and finally show where direct mocap supervision breaks down.

\subsection{Shared Quadruped Template}
\label{sec:setup}

\begin{figure}[!htb]
  \centering
  \includegraphics[width=\columnwidth]{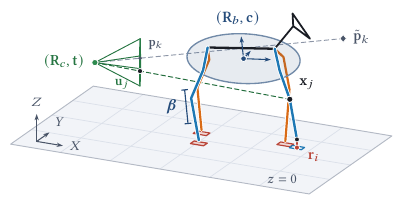}
  \caption{
    \textbf{World setup and notation.} Over flat ground $z=0$, a moving camera $(\mathbf{R}_c,\mathbf{t})$ observes a quadruped with trunk pose $(\mathbf{R}_b,\mathbf{c})$,
    body proportions $\boldsymbol{\beta}$, world joint positions $\mathbf{x}_j$ (projected to $\mathbf{u}_j$), foot contact patches $\mathbf{r}_i$, and static background points $\tilde{\mathbf{p}}_k$ (projected to $\mathbf{p}_k$).
  }
  \Description{A camera and a quadruped above a flat ground plane. Labels mark the trunk pose, a leg bone, one joint and its image point, a foot contact patch, and one background point and its image point.}
  \label{fig:setup_geom}
\end{figure}

We use a shared 17-point skeletal template for dog and horse motion capture and for wildlife reconstruction. The template has four three-link legs and is posed in a \(z\)-up world frame with ground plane \(z=0\) (\cref{fig:setup_geom}). At time \(t\), the trunk has center \(\mathbf c_t\) and orientation \(\mathbf R_{b,t}\), and joint \(j\) has world position \(\mathbf x_{t,j}\). A bilaterally symmetric proportion vector \(\boldsymbol\beta\) sets the bone lengths and hip and shoulder offsets, which are held constant within each clip. To help transfer motion cues across species of different sizes, we map the mocap sequences onto a shared quadruped template and use the same skeletal layout for offline and distilled reconstruction. The offline solver works in meters at a nominal size per species, and the network works in units of spine length.

At frame \(t\), a camera with world-to-camera rotation \(\mathbf R_{c,t}\) and translation \(\mathbf t_t\) projects the 3D joints into the image. We denote the observed 2D location of landmark \(j\) by \(\mathbf u_{t,j}\)~\cite{zhao2026kirin}. \cref{fig:setup_geom} illustrates this geometry for a single frame.

\subsection{Transferable Motion Signals}
\label{sec:cues}

\paragraph{Coarse Motion Predictors.}
We map dog~\cite{zhang2018mode} and horse~\cite{li2024poses} mocap onto the shared quadruped template and normalize the resulting world coordinates by the nominal leg length $L$ of the species. We obtain coarse foot-contact labels from foot height and horizontal speed in the dog and horse motion capture data.
We render the motion sequences through synthetic moving cameras to obtain 2D landmark tracks \(\mathbf u_{1:T}\), where \(\mathbf u_{t,j}\) is the image position of landmark \(j\) at frame \(t\) (shown as \(\mathbf u_j\) in \cref{fig:setup_geom}). We then use the paired 2D tracks and 3D states to train lightweight predictors
\begin{equation}
  f_{\mathrm{cue}}\big(\mathbf{u}_{1:T}\big) \;\longmapsto\; \big\{\widehat{s}_{t,i},\;\widehat{v}_{f,t},\;\widehat{\omega}_t,\;\widehat{\mathbf{x}}_{t,j}\big\}.
  \label{eq:mocap_cues}
\end{equation}
Throughout the paper, we denote the predicted quantities by $\widehat{\cdot}$.
Here, $\widehat{s}_{t,i}$ are per-frame foot-contact probabilities, $\widehat{v}_{f,t}$ and $\widehat{\omega}_t$ are the normalized body-frame forward speed and turning rate, and $\widehat{\mathbf{x}}_{t,j}$ are the coarse 3D joint positions. 
Because lifting 2D tracks to 3D is ill-conditioned, our offline optimizer uses these predictions only as initial guesses and soft guidance.

\paragraph{Temporal Pose Prior.}
Because monocular tracks are noisy and legs frequently self-occlude, we also pretrain a temporal variational autoencoder (VAE) on the same mocap data to capture how the trunk and limbs coordinate over short intervals.
During offline contact optimization, we freeze the pretrained decoder $D$ and jointly optimize a compact per-window latent code $\mathbf{z}_w$ alongside the motion variables via a soft penalty
\begin{equation}
  \mathcal{L}_{\mathrm{vae}} = \sum_{w} \Big(\big\|\mathbf{x}_w - D(\mathbf{z}_w;\,\mathbf{b})\big\|_2^2 + \lambda_z \|\mathbf{z}_w\|_2^2\Big),
  \label{eq:vae_prior_main}
\end{equation}
where $\mathbf{x}_w$ packs a short window of normalized body orientation, trunk height, and bone directions, and $\mathbf{b}$ encodes the animal's body proportions.
The reconstruction error is evaluated on both the normalized pose features and the decoded 3D body points.
Keeping this prior lightly weighted suppresses tracking noise and stabilizes occluded limbs while letting unseen species deviate freely whenever 2D keypoints or rigid-body balance disagree.

\subsection{Limits of Mocap-Only Supervision}
\label{sec:transfer_limits}

\begin{figure}[!t]
  \centering
  \includegraphics[width=\columnwidth]{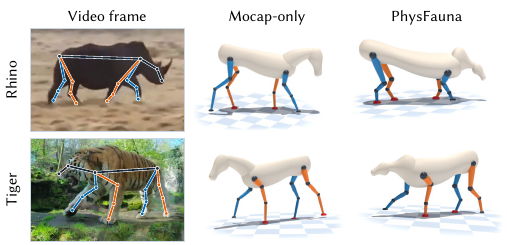}
  \caption{\textbf{Direct mocap supervision fails on unseen species.} 
  We show video frames overlaid with 2D keypoint tracks. 
  A model trained only on dog and horse motion capture gives a rhino and a tiger the longer legs of its training animals, and here it also raises their necks. 
  Training on our wildlife dataset recovers the shorter legs without species labels. The rhino is a strong case: its mocap-only legs are $1.7$ times as long relative to the spine as ours, against a median ratio of $1.15$ (\cref{sec:transfer_limits}).}
  \Description{Two rows comparing a video frame with 2D tracks, the network trained on motion capture alone, and PhysFauna on a rhino and a tiger.}
  \label{fig:s0_transfer_fail}
\end{figure}

While these low-dimensional priors help initialize offline fitting, dog and horse capture alone cannot supervise full 3D reconstruction across species.
When our network (\cref{sec:neural_method}) is trained solely on existing mocap, accuracy is strong on held-out dog and horse takes yet often breaks down on unseen species, as shown in \cref{fig:s0_transfer_fail}.
On the $191$ wildlife test clips without dogs and horses whose offline fit passes our quality checks (\cref{app:neural_details}), its legs, measured from the withers or pelvis to the paw, are $1.15$ times as long relative to the spine as those of PhysFauna (median), and longer in $77\%$ of the clips. The leg bones alone, from shoulder or hip, are $1.05$ times as long.
Motion capture therefore serves as initialization and soft regularization for an offline physics solver introduced in the next section.

\section{Offline Multi-Stage Reconstruction}
\label{sec:offline}

\begin{figure*}[!t]
  \centering
  \includegraphics[width=\textwidth]{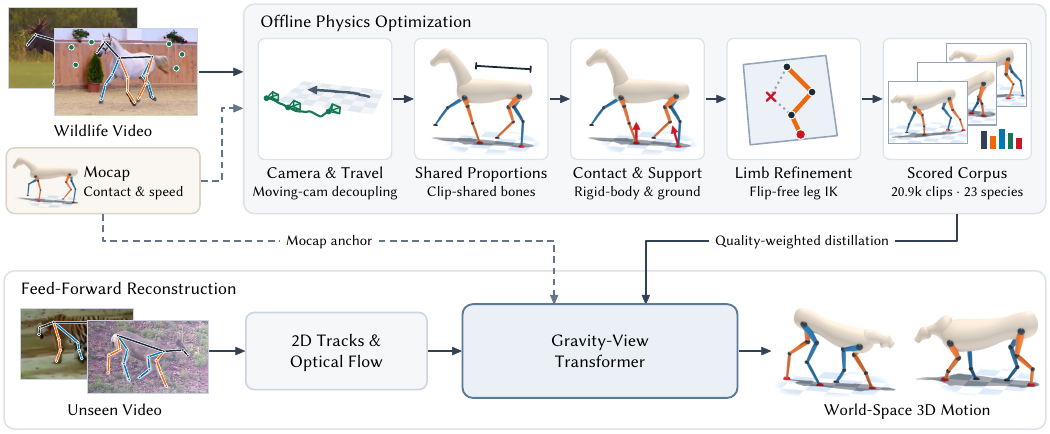}
  \caption{\textbf{PhysFauna overview.} We first learn coarse contact, travel, and pose priors from up to 41 minutes of motion capture. These priors initialize and lightly regularize a four-stage offline optimizer that solves and locks each subproblem sequentially across wildlife videos. Distilling $17.8$k of the resulting $20.9$k trajectories alongside motion capture yields a fast feed-forward network that reconstructs 3D motion without species labels.}
  \Description{Flow diagram. Top: wildlife video and motion capture enter four offline stages, which produce a scored corpus. Bottom: 2D tracks and optical flow of an unseen video enter a Transformer trained on this corpus, which outputs world-space 3D motion.}
  \label{fig:pipeline}
\end{figure*}

To recover realistic motion without 3D labels, we build a multi-stage optimization pipeline (\cref{fig:pipeline}) that enforces the basic structure of quadruped locomotion: coherent camera and body motion, constant bone lengths, balanced foot contacts, and smooth limb poses. It starts from a static template skeleton and a nominal leg length of each species and scales the bone lengths for each clip by at most a factor of $1.35$.
Different 3D reconstructions can fit the same monocular tracks. 
For example, a retreating camera can mimic shorter legs, while foot sliding can absorb missing body movement.
We therefore split offline reconstruction into four sequential stages~(\cref{tab:var_schedule}). 
The camera trajectory, horizontal body path, and bone lengths affect the fit throughout the clip, so we estimate them first (Stages 1 and 2). Fixing these estimates reduces the ambiguity by giving the rigid-body balance solve (Stage 3) a prescribed horizontal acceleration and a fixed skeleton. We then refine the limb poses with the trunk and feet held fixed (Stage 4).
We aim for one plausible reconstruction with fewer visible artifacts such as foot sliding or joint flips, with the tradeoff that deviations from the true trajectories and proportions can persist.
\begin{table}[!htb]
  \centering
  \footnotesize
  \caption{\textbf{Four-stage optimization schedule.} 
  Each stage solves for its own variables and keeps the listed ones fixed. Limb poses are refined in every stage.
  }
  \label{tab:var_schedule}
  \begin{tabularx}{\columnwidth}{@{}l>{\raggedright\arraybackslash}X>{\raggedright\arraybackslash}X@{}}
    \toprule
    \textbf{Stage} & \textbf{Optimized} & \textbf{Fixed} \\
    \midrule
    1. Camera \& Travel & Camera trajectory, body movement, limb poses, scene depths & Intrinsics $\mathbf{K}$, bone lengths, mocap priors \\
    2. Shared Proportions & Bone lengths $\boldsymbol{\beta}$, full-body motion splines & Camera trajectory, horizontal body path, mocap priors \\
    3. Contact \& Support & Foot contacts, ground forces, trunk height and tilt, limb poses, VAE latents & Camera, bone lengths, horizontal body path, VAE weights \\
    4. Limb Refinement & Limb poses & Camera, trunk, feet, forces, bone lengths, head \\
    \bottomrule
  \end{tabularx}
\end{table}

\subsection{Camera and Travel}
\label{sec:offline_cam}

Animal keypoints alone cannot separate camera motion from body movement.
To recover camera motion independently, we track static background points outside a padded box around the animal.
Starting from the coarse initialization described in \cref{app:prior_specs}, we jointly estimate
\begin{equation}
  \Theta_1 = \big\{\mathbf{R}_c,\,\mathbf{t},\,\mathbf{c}_{xy},\,\theta,\,\boldsymbol{\alpha},\,\boldsymbol{\zeta}\big\}.
  \label{eq:cam_vars}
\end{equation}
Here, $(\mathbf{R}_c,\mathbf{t})$ represents the camera trajectory, $\mathbf{c}_{xy}$ and $\theta$ denote the animal's horizontal path and vertical-axis rotation, and $\boldsymbol{\alpha}$ applies small smooth adjustments to the limb segments.
Each of these time-varying trajectories is parameterized as a smooth spline over time. Finally, \(\boldsymbol\zeta\) collects the anchor-frame depths of the background tracks. For each track \(k\), we back-project its anchor-frame observation using the corresponding depth to obtain the static 3D world point \(\tilde{\mathbf p}_k\) (\cref{fig:setup_geom}). We assume fixed camera intrinsics $\mathbf{K}$. When \(\mathbf K\) is unavailable, we estimate the focal length with GeoCalib~\cite{veicht2024geocalib} on three frames of the clip and use the median.

We solve for \(\Theta_1\) by minimizing three energy terms
\begin{equation}
  \Theta_1^* = \operatorname*{arg\,min}_{\Theta_1}\;\; \mathcal{L}_{\mathrm{proj}} + \mathcal{L}_{\mathrm{prior}} + \mathcal{L}_{\mathrm{reg}}.
  \label{eq:cam_obj}
\end{equation}
The reprojection energy \(\mathcal{L}_{\mathrm{proj}}\) compares projected animal joints with the observed 2D landmarks \(\mathbf u_{t,j}\), using visibility weights \(w_{t,j}\). For each background track \(k\), it compares the projection of \(\tilde{\mathbf p}_k\) with its observed 2D location \(\mathbf p_{t,k}\) at frame \(t\). The resulting reprojection energy is
\begin{equation}
  \mathcal{L}_{\mathrm{proj}} = \sum_{t,j} w_{t,j}\,\phi\!\left(\pi_{\mathbf{K}}(\mathbf{x}_{t,j}) - \mathbf{u}_{t,j}\right) + \sum_{t,k} \phi\!\left(\pi_{\mathbf{K}}(\tilde{\mathbf{p}}_k) - \mathbf{p}_{t,k}\right),
  \label{eq:cam_proj}
\end{equation}
where $\pi_{\mathbf{K}}$ projects 3D points through the camera and $\phi$ is a robust penalty~\cite{barron2019general}.

The prior energy $\mathcal{L}_{\mathrm{prior}}$ incorporates the mocap predictors from \cref{sec:cues} as soft guidance.
It pulls the reconstructed foot contact behavior, forward speed, and turning rate toward the predicted cues $\widehat{s}_{t,i}$, $\widehat{v}_{f,t}$, and $\widehat{\omega}_t$, while softly discouraging lateral slip.
Finally, $\mathcal{L}_{\mathrm{reg}}$ penalizes second-order acceleration of the camera and body splines, deviations of the limb poses and background depths from their initial estimates, and camera positions below ground.
Together, these regularizers keep the solved trajectories smooth and limit degenerate scene depths and unrealistic limb distortions when background parallax is weak.
After convergence, the camera trajectory and horizontal body path remain fixed.

\subsection{Shared Proportions}
\label{sec:offline_morph}

The camera trajectory and horizontal body path fixed in Stage 1 constrain the animal’s depth in each frame and anchor the scale of the reconstruction across the clip.
Observing the animal from changing viewpoints as its legs swing and extend through the gait cycle then provides enough multi-frame constraints to recover one consistent skeleton.

In this stage, we optimize the variables
\begin{equation}
  \Theta_2 = \big\{\boldsymbol{\varphi},\,\mathbf{R}_b,\,c_z,\,\boldsymbol{\beta}\big\}.
  \label{eq:morph_vars}
\end{equation}
Here, $\boldsymbol{\varphi}$ denotes the smooth joint-angle splines, $\mathbf{R}_b$ adjusts the trunk roll and pitch while keeping the Stage~1 yaw fixed, and $c_z$ is the trunk height trajectory.
The static vector $\boldsymbol{\beta}$ captures the clip-shared, bilaterally symmetric body proportions.
Forward kinematics places each joint in the world frame at time $t$ as
\begin{equation}
  \mathbf{x}_{t,j} = \mathbf{c}_t + \mathbf{R}_{b,t}\!\left(\mathbf{o}_j + \sum_{e \in \mathcal{P}(j)} l_e\,\mathbf{d}_{t,e}\right),
  \label{eq:morph_fk_main}
\end{equation}
where $\mathbf{o}_j$ is the local position offset and $l_e$ is the clip-constant length of bone $e$, both parameterized by $\boldsymbol{\beta}$.
The unit bone direction $\mathbf{d}_{t,e}$ is determined by the joint angles $\boldsymbol{\varphi}_t$ along the kinematic path $\mathcal{P}(j)$.

We solve for the shared proportions and full-body motion by minimizing
\begin{equation}
  \Theta_2^* = \operatorname*{arg\,min}_{\Theta_2}\;\; \mathcal{L}_{\mathrm{proj}} + \mathcal{L}_{\mathrm{vel}} + \mathcal{L}_{\mathrm{reg}}.
  \label{eq:morph_obj}
\end{equation}
Here, $\mathcal{L}_{\mathrm{proj}}$ fits the 2D animal landmarks, while $\mathcal{L}_{\mathrm{reg}}$ softly limits how far joints bend, though not in which direction, and encourages foot contact and plausible proportions.
Because standard temporal smoothing tends to flatten fast running strides, $\mathcal{L}_{\mathrm{vel}}$ additionally aligns body-relative paw velocity with the observed motion, filtering out tracking noise while preserving rapid limb swings.
After convergence, the bone proportions $\boldsymbol{\beta}$ remain fixed for all remaining stages.

\subsection{Contact and Support Dynamics}
\label{sec:offline_support}

\begin{figure}[!t]
  \centering
  \includegraphics[width=0.85\columnwidth]{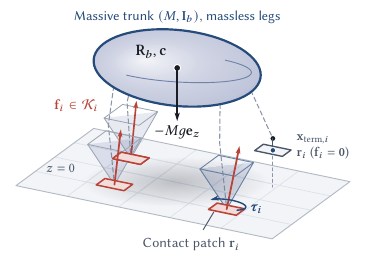}
  \caption{\textbf{Single-rigid-body contact support model.} We approximate the quadruped as a rigid ellipsoid trunk supported by four massless legs with rectangular foot patches. Each planted foot applies a ground wrench (force $\mathbf{f}_i$ and moment $\boldsymbol{\tau}_i$) inside its convex friction and support cone $\mathcal{K}_i$, while lifted feet carry zero load. Each patch center $\mathbf{r}_i$ lies just below the last leg joint $\mathbf{x}_{\mathrm{term},i}$.}
  \Description{An ellipsoid trunk above a ground plane with four dashed legs. Three planted foot patches carry force arrows inside friction cones. The fourth foot is lifted and carries no force.}
  \label{fig:support_prior}
\end{figure}

Although Stage~2 recovers constant proportions, pure kinematic fitting still leaves floating or sliding stance paws and unsupported trunk accelerations.
We therefore model the quadruped as a rigid ellipsoid trunk supported by four massless legs with rectangular foot contact patches, as illustrated in \cref{fig:support_prior}.
At each frame $t$, a binary stance mask $\mathbf{s} \in \{0,1\}^4$ identifies which feet touch the ground.
Each planted foot transmits a ground force and moment within its convex friction and support cone $\mathcal{K}_i$~\cite{caron2017zmp}.
To compare balance across species of different sizes, we normalize forces by body weight and stack them into a single wrench vector $\boldsymbol{\xi}$.
Here, $M$ is the trunk mass, $g$ is gravity, $\mathbf{e}_z$ points upward, and $L$ is the nominal leg length of the species.
Evaluating how well feasible contact wrenches match the trunk's linear acceleration $\ddot{\mathbf{c}}_t$ under gravity and angular momentum rate $\dot{\mathbf{h}}_t$ reduces to a small convex quadratic program
\begin{equation}
  E_{\mathrm{bal}}(t,\mathbf{s}) = \min_{\boldsymbol{\xi} \in \mathcal{K}(\mathbf{s})} \left\|\mathbf{A}_{t,\mathbf{s}} \boldsymbol{\xi} - \begin{bmatrix} \ddot{\mathbf{c}}_t/g + \mathbf{e}_z \\ \dot{\mathbf{h}}_t/(MgL) \end{bmatrix}\right\|_2^2 + \epsilon \|\boldsymbol{\xi}\|_2^2,
  \label{eq:wrench_qp}
\end{equation}
where $\mathbf{A}_{t,\mathbf{s}}$ maps active wrenches to net trunk force and moment, $\mathcal{K}(\mathbf{s})$ enforces the per-foot cones while zeroing swing wrenches, and $\epsilon$ provides mild force regularization.
The exact rectangular cone inequalities are detailed in the appendix.

Because selecting which feet touch the ground at each frame is a discrete problem, we alternate twice between discrete contact search and continuous motion refinement.
In the discrete pass, we evaluate $E_{\mathrm{bal}}(t,\mathbf{s})$ across all sixteen possible stance modes per frame.
We score each mode by combining the predicted contact probabilities $\widehat{s}_{t,i}$, foot height and horizontal speed during stance, and the balance residual $E_{\mathrm{bal}}(t,\mathbf{s})$.
Dynamic programming then recovers a temporally coherent contact schedule $\mathbf{s}$. 
With the contact schedule $\mathbf{s}$ fixed, the continuous pass optimizes the variable set
\begin{equation}
  \Theta_3 = \big\{\boldsymbol{\varphi},\,\mathbf{R}_b,\,c_z,\,\boldsymbol{\xi},\,\mathbf{z}\big\}.
  \label{eq:support_vars}
\end{equation}
Here, $\boldsymbol{\varphi}$ and $\mathbf{R}_b$ refine the joint-angle splines and trunk tilt, $c_z$ is the smooth cubic height spline, $\boldsymbol{\xi}$ denotes the contact wrenches parameterized directly inside $\mathcal{K}(\mathbf{s})$, and $\mathbf{z}$ collects the VAE latent codes from \cref{sec:cues}.
We solve the smooth problem
\begin{equation}
  \Theta_3^* = \operatorname*{arg\,min}_{\Theta_3}\;\; \mathcal{L}_{\mathrm{proj}} + \mathcal{L}_{\mathrm{bal}} + \mathcal{L}_{\mathrm{vae}} + \mathcal{L}_{\mathrm{reg}}.
  \label{eq:support_obj}
\end{equation}
Here, $\mathcal{L}_{\mathrm{reg}}$ settles stance feet onto the ground, suppresses slip, keeps the splines smooth, and weakly penalizes large contact forces.
The term $\mathcal{L}_{\mathrm{vae}}$ applies the frozen pose prior from \cref{eq:vae_prior_main} to stabilize occluded limbs, while $\mathcal{L}_{\mathrm{bal}}$ penalizes the SRB balance residual from \cref{eq:wrench_qp}.
On side-view clips where near and far legs overlap, $\mathcal{L}_{\mathrm{proj}}$ downweights far-side detections so occlusion noise does not corrupt the solved contacts.

\subsection{Coplanar Limb Refinement}
\label{sec:offline_limbs}

\begin{figure}[!t]
  \centering
  \includegraphics[width=0.88\columnwidth]{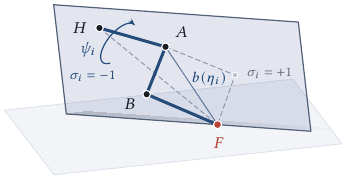}
  \caption{\textbf{Coplanar limb chart.} We assume that each three-link leg lies in a single plane. With hip $H$, foot $F$, and bone lengths locked, it is controlled by the rotation $\psi_i$ of this plane about the line from $H$ to $F$, the distance $b(\eta_i)$ from the first middle joint $A$ to $F$, and the bend direction $\sigma_i$.}
  \Description{A tilted plane that contains a three-link leg from the hip H through the joints A and B to the foot F, with the opposite bend drawn as a dashed line.}
  \label{fig:limb_ik}
\end{figure}

\begin{figure}[!t]
  \centering
  \includegraphics[width=\columnwidth]{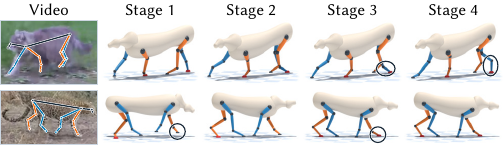}
  \caption{\textbf{Optimization through sequential stages.} Our offline stages progressively resolve misaligned body proportions, foot floating and sliding, and irregular joint bends. Circles mark two of these changes. In Stages 2 and~3, the right hind leg of the cat (blue) folds the wrong way at the hock, and Stage~4 corrects it. The left front paw of the leopard (orange) floats in Stages 1 and~2 and is planted in Stage~3. Red paws are marked as contact by the solver.}
  \Description{A cat and a leopard, each shown as a video frame with 2D tracks and as a clay body after each of the four stages. Circles mark the lower right hind leg of the cat before and after Stage 4 and the left front paw of the leopard in Stages 1 and 3.}
  \label{fig:stage_progression}
\end{figure}

\begin{figure*}[!t]
  \centering
  \includegraphics[width=\textwidth]{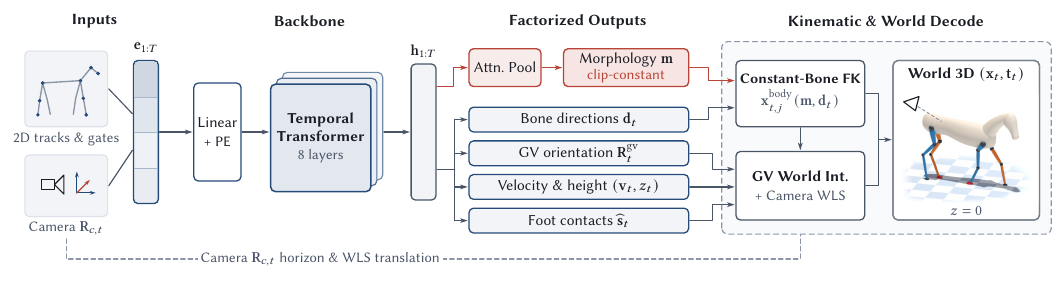}
  \caption{\textbf{Gravity-View Temporal Transformer.} Normalized 2D tracks, visibility gates, and camera rotations feed an $8$-layer Transformer without species labels. Attention pooling predicts clip-constant morphology $\mathbf{m}$, while per-frame heads regress unit bone directions $\mathbf{d}_t$, Gravity-View (GV) trunk rotation $\mathbf{R}_t^{\mathrm{gv}}$, velocity and elevation $(\mathbf{v}_t, z_t)$, and stance probabilities $\widehat{\mathbf{s}}_t$ for constant-bone kinematics and world path integration. WLS: weighted least squares.}
  \Description{Block diagram. 2D tracks and camera rotations pass through a temporal Transformer to heads for morphology, bone directions, orientation, velocity and height, and foot contacts, which are decoded to world-space 3D motion.}
  \label{fig:neural_arch}
\end{figure*}

Even after contacts and trunk dynamics stabilize, noisy 2D detections can occasionally flip a knee, hock, or elbow into an unnatural bend.
Fixing these flips without disturbing the solved ground support requires keeping the trunk, cameras, foot patches, contact forces, and bone lengths strictly locked.
Simply smoothing joint angles along a three-link chain still leaves enough freedom for limbs to bend into awkward angles under noisy 2D detections.
To make the refinement well-constrained, we adopt a simplified coplanar leg assumption, under which each three-link leg reduces to two connected triangles that share a single plane, as shown in \cref{fig:limb_ik}.
For clarity, we omit the leg index and consider a single leg with hip- or shoulder-to-foot distance $d$ and bone lengths $(l_1, l_2, l_3)$.
Triangle inequalities confine the mid-joint distance $b \in [b_{\min}, b_{\max}]$ to the feasible interval
\begin{equation}
  \begin{aligned}
    b_{\min} &= \max\big(|l_2 - l_3|,\; |d - l_1|\big), \\
    b_{\max} &= \min\big(l_2 + l_3,\; d + l_1\big).
  \end{aligned}
  \label{eq:span_bounds_main}
\end{equation}
With both endpoints fixed, the entire limb configuration is controlled by a smooth plane angle $\psi_t$ around the hip-to-foot axis, an unconstrained parameter $\eta_t$ mapping smoothly onto $[b_{\min}, b_{\max}]$, and a discrete bend direction $\sigma \in \{-1, +1\}$.
Because quadruped hindlimbs bend consistently backward, we fix $\sigma = -1$ for hind legs.
For forelimbs, we evaluate both signs and keep the better fit.
Each leg then optimizes independently against 2D reprojection and temporal smoothness, removing mid-joint flips while preserving Stage~3 physics exactly.

\Cref{fig:stage_progression} illustrates how the four stages refine poses in challenging scenes.
Starting from coarse camera estimates, shared-proportion optimization yields better-aligned body geometry.
Contact and support dynamics then plant paws that still float, such as the left front paw of the leopard.
Finally, coplanar limb refinement corrects the inverted right hock of the cat without disturbing the solved support.

\subsection{Corpus Quality Scoring}
\label{sec:offline_scoring}

Running the offline optimizer on AiM3D produces $20{,}906$ trajectories across $23$ quadruped species, which we split by source video into $17{,}807$ training, $1{,}718$ validation, and $1{,}381$ test clips. We evaluate on the $1{,}200$ test clips that remain after we removed footage repeated in the other splits (\cref{app:neural_details}).
In unconstrained wildlife footage, partial failures are common: brief occlusion or a missed paw detection may degrade a single contact transition even when bone lengths, camera motion, and other limbs are reconstructed well.
Applying a strict pass/fail filter would discard over four fifths of the corpus, including about $90\%$ of the head-on clips.

Instead, we retain all completed fits and score each clip continuously along five dimensions: 2D alignment, temporal continuity, paw-motion retention, foot grounding, and dynamic balance. The strict filter keeps only clips that score above $90$ of $100$ on the last four, and we call these clips \emph{screened}.
These scores let our distillation stage give more weight to the aspects of a clip that were reconstructed well, as detailed next.

\section{Neural Distillation}
\label{sec:neural_method}

Offline optimization recovers physically grounded trajectories across diverse species, but it solves every clip from scratch.
This takes nearly a minute per clip on CPU, and it limits accuracy: 2D tracks from one camera constrain depth only weakly, so the solver can fit noisy landmarks closely with the wrong 3D pose.
Yet quadruped locomotion is cyclic and coordinated, and its patterns recur across individuals and species, so plausible motions span far fewer dimensions than the joint angles of the skeleton.
A network trained on the whole corpus can learn this shared structure and use it where a single clip is ambiguous, while motion capture supplies reliable depth.
We therefore treat the offline fits as imperfect supervision that the network can improve on, as \cref{sec:eval_ext} confirms on videos with ground truth.

To reconstruct world-grounded 3D motion directly from video at interactive rates, we distill our $17{,}807$-clip wildlife corpus alongside motion capture into a single feed-forward Temporal Transformer, shown in \cref{fig:neural_arch}.

\subsection{Gravity-View Kinematics}
\label{sec:neural_kin}

At test time, both species identity and body size are unknown, so the network predicts all geometry in normalized spine-length units $S$.
Predicting world-space trunk heading directly from a moving monocular camera is also poorly posed because a camera pan and a body turn produce similar 2D motion.
Following Gravity-View coordinates~\cite{shen2024gvhmr}, we instead predict trunk orientation in a camera frame aligned with gravity, which removes global heading ambiguity and recovers the world trunk orientation $\mathbf{R}_{b,t}$ directly from the camera rotation $\mathbf{R}_{c,t}$.

Each frame token encodes 2D landmark observations, visibility weights, and camera rotations $\mathbf{R}_{c,t}$, without inspecting RGB appearance so the model generalizes across species textures and backgrounds.
An $8$-layer Temporal Transformer~\cite{vaswani2017attention} processes $64$-frame windows ($6.4\text{ s}$ at $10\text{ Hz}$) blended across arbitrary clip lengths, outputting
\begin{equation}
  f_{\mathrm{net}}\big(\mathbf{u}_{1:T},\,\mathbf{R}_{c,1:T}\big) \;\longmapsto\; \big\{\mathbf{m},\;\mathbf{d}_t,\;\mathbf{R}_t^{\mathrm{gv}},\;\mathbf{v}_t,\;z_t,\;\widehat{\mathbf{s}}_t\big\}.
  \label{eq:neural_io}
\end{equation}
Attention pooling over each window, averaged over the windows of a clip, predicts a single clip-constant morphology vector $\mathbf{m}$ that sets the symmetric hip/shoulder offsets $\mathbf{o}_j$ and bone lengths $l_e$.
Per-frame heads predict unit bone directions $\mathbf{d}_t = \{\mathbf{d}_{t,e}\}$, Gravity-View trunk orientation $\mathbf{R}_t^{\mathrm{gv}}$, horizontal trunk velocity $\mathbf{v}_t$, height above ground $z_t$, and four foot-contact probabilities $\widehat{\mathbf{s}}_t$.

Rotating $\mathbf{R}_t^{\mathrm{gv}}$ into the world frame via $\mathbf{R}_{c,t}$ yields the world trunk orientation $\mathbf{R}_{b,t}$ and places every joint through the same constant-bone kinematics as in \cref{eq:morph_fk_main}
\begin{equation}
  \mathbf{x}_{t,j} = \mathbf{c}_t + \mathbf{R}_{b,t}\!\left(\mathbf{o}_j + \sum_{e \in \mathcal{P}(j)} l_e\,\mathbf{d}_{t,e}\right).
  \label{eq:neural_fk}
\end{equation}
Because bone lengths come solely from the clip-constant vector $\mathbf{m}$, limb proportions stay fixed over time.
Trunk height is given directly by $c_{z,t} = z_t$, while the horizontal path $\mathbf{c}_{xy,t}$ integrates the world-rotated velocity $\mathbf{v}_t$ blended with planted-foot odometry whenever consecutive frames share contact.
Given the resulting world joints and 2D observations, per-frame camera translation $\mathbf{t}_t$ follows in closed form via visibility-weighted linear least squares.

\subsection{Learning from Every Clip}
\label{sec:neural_distill}

Training on offline wildlife fits creates a tension between dataset scale and label cleanliness.
A strict quality filter would keep fewer than one fifth of the training clips and leave cat, dog, raccoon, and panther with fewer than $50$ each. Treating all clips alike would trust a clip with occlusion or contact errors as much as a clean one.
Yet failures in wild clips are usually localized: a brief foot slip does not invalidate the animal's bone lengths, camera motion, or other limb poses.
We therefore train on every clip and let its quality decide how strongly each part of it counts.
We map the five quality scores from \cref{sec:offline_scoring} into four per-clip loss weights
\begin{equation}
  \mathcal{L} = w_{\mathrm{pose}}\mathcal{L}_{\mathrm{pose}} + w_{\mathrm{con}}\mathcal{L}_{\mathrm{con}} + w_{\mathrm{dyn}}\mathcal{L}_{\mathrm{dyn}} + w_{\mathrm{morph}}\mathcal{L}_{\mathrm{morph}} + \mathcal{L}_{2\mathrm{D}},
  \label{eq:factorized_loss}
\end{equation}
where 2D alignment governs pose and morphology supervision, foot grounding and paw motion govern contact supervision, balance and temporal continuity govern trunk velocity and height, and $\mathcal{L}_{2\mathrm{D}}$ enforces visibility-weighted reprojection, scaled by $\max(w_{\mathrm{pose}}, 0.25)$.

Monocular depth is most ambiguous in head-on views, and offline fits pass our quality checks there only about half as often as in side views.
To stabilize depth in these views, a quarter of the training windows on average come from dog and horse mocap, projected through random synthetic cameras.
This mocap anchor sharpens 3D articulation and contact timing across extreme viewpoints without overriding wild species proportions.

\subsection{Camera Robustness and Inference}
\label{sec:neural_robust}

During training, per-frame camera rotations $\mathbf{R}_{c,t}$ come from offline bundle adjustment, whereas interactive inference relies on fast background optical flow.
Optical flow cannot see the camera tilt of the first frame, and small rotation errors add up afterwards. Both tilt the perceived ground plane and bias foot contact and trunk height.

To bridge this gap, we perturb training camera inputs with constant tilt offsets, rotation drift, focal-length jitter, and random camera dropout, and attach a lightweight global head that predicts clip-level pitch and roll corrections from the observed motion.

Fast travel needs similar care.
Detector errors persist across neighboring frames, and most animals in the corpus barely move, so a network trained with independent landmark noise and uniform sampling underestimates fast motion (\cref{sec:trajectories}).
We therefore sample clips more evenly across speed, and we perturb the mocap landmarks with temporally correlated noise fitted to real detector errors and with short leg outliers, half of which lock onto the opposite leg.

At inference time, background optical flow supplies relative camera rotations without bundle adjustment, and the Transformer decodes an entire clip in a few milliseconds on GPU without species labels.
Paired with an off-the-shelf detector and ViTPose~\cite{xu2022vitpose}, the full RGB-to-3D pipeline runs at a median of fifteen frames per second.

\section{Results}
\label{sec:results}

We first look at whole motions in world space and test their paths (\cref{sec:trajectories}).
We then compare with previous methods on wildlife video (\cref{sec:eval_wild}) and on horses with ground truth (\cref{sec:eval_ext}), check the recovered gaits against a known rule of animal locomotion (\cref{sec:gait}), and let a simulated body carry out the motions with joint torques alone (\cref{sec:physics}).

\paragraph{Test Data.}
\label{sec:eval_setup}
PhysFauna denotes the feed-forward network and PhysFauna (Offline) the four-stage optimizer.
We split all wildlife clips by source video before training. Some footage was uploaded more than once, so we also leave out $181$ test clips that repeat, or may repeat, a training or validation video. This gives $1{,}200$ unseen test clips from $23$ species (\cref{app:neural_details}).
On these clips, the network receives the lightly smoothed 2D tracks (\cref{app:budgets}) and the camera rotations of the offline fits unless stated otherwise. 2D errors on wildlife are distances to these input tracks, in pixels at $640\times360$, because no other labels exist.
Wildlife video has no 3D ground truth, so we also render $18$ five-second videos at $10\text{ Hz}$ from nine motion capture takes of one held-out horse~\cite{li2024poses}, with cameras that follow the horse.
We train PhysFauna and every ablation variant twice. Results are from the second run, chosen before testing for its lower 2D error on validation clips, and the ablations use both.
\Cref{app:comparisons} describes all protocols.

\subsection{World-Space Motion}
\label{sec:trajectories}

\begin{figure*}[t]
  \centering
  \includegraphics[height=0.2\textwidth]{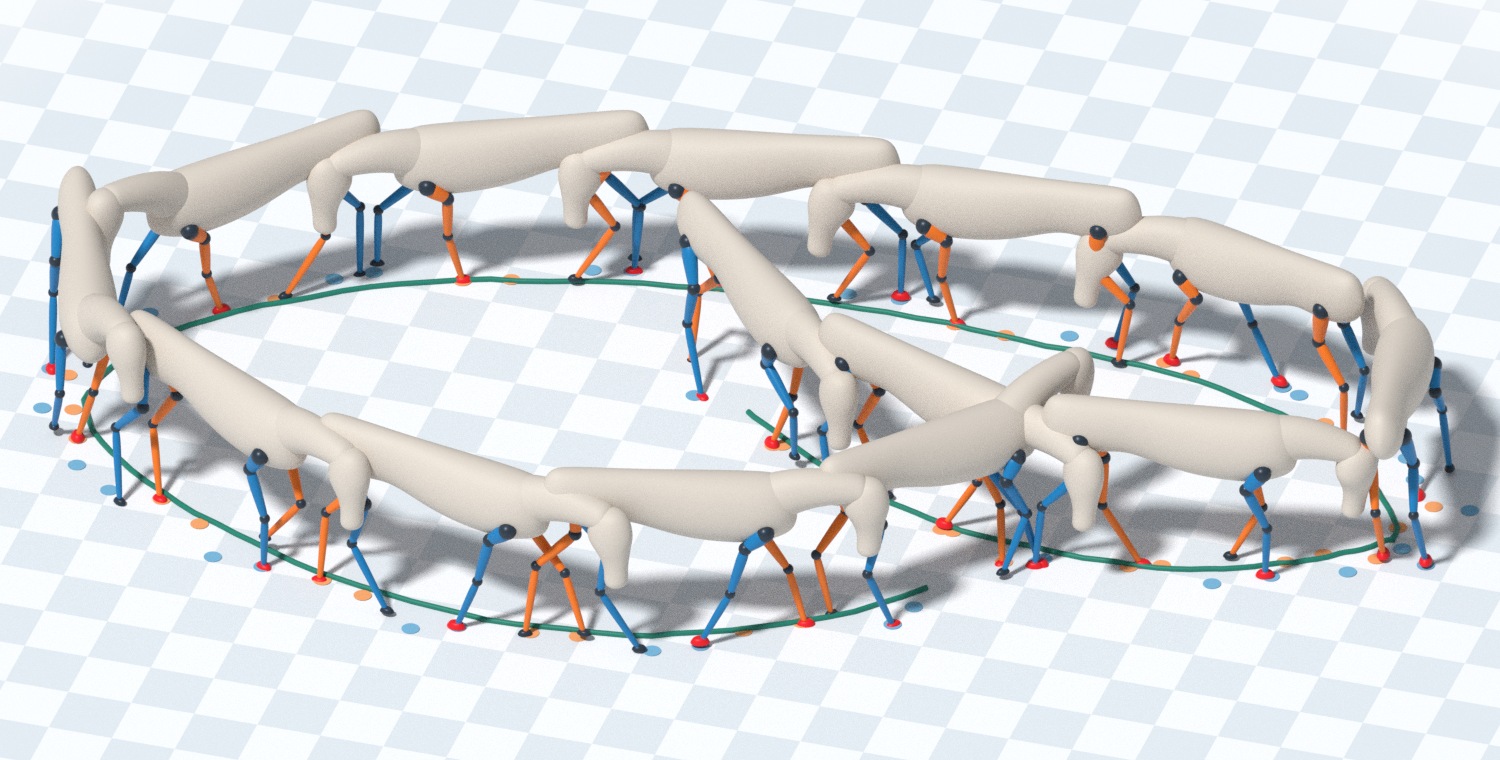}\hfill
  \includegraphics[height=0.2\textwidth]{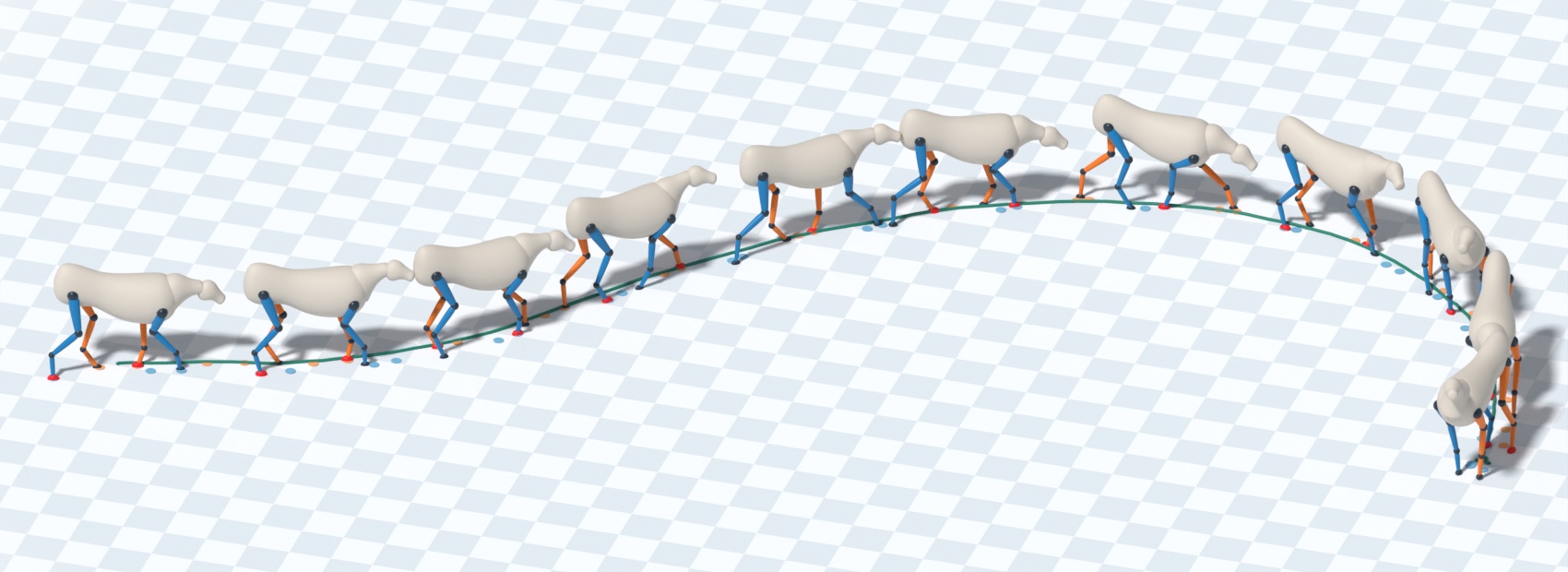}\\[3pt]
  \includegraphics[width=\textwidth]{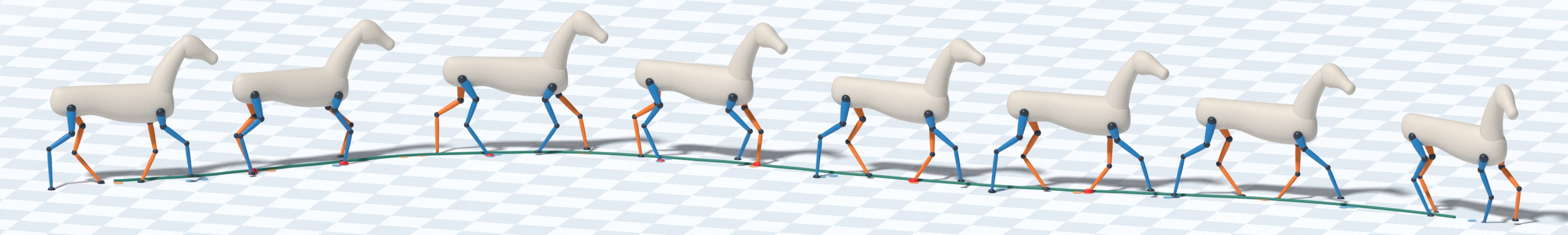}
  \caption{\textbf{World-space motion from single wildlife videos.} Feed-forward reconstructions of a circling horse (top left), a turning wolf (top right), and a trotting horse (bottom), drawn as poses along one continuous world path. The green line is the path of the trunk on the ground, colored disks mark footfalls, and red paws are in contact. All three videos are unseen during training.}
  \Description{Three strobe renderings on checkerboard ground showing repeated poses of an animal along a circular path, a curved path, and a long straight path.}
  \label{fig:strobe}
\end{figure*}

Errors measured around the root of each frame cannot show whether an animal went where the video says it went.
We therefore begin with whole motions in one world frame, where drift, sliding paws, and inconsistent headings are directly visible.

\paragraph{Long Paths in the Wild.}
\Cref{fig:strobe} shows three unseen videos in which the camera follows the animal.
The first horse walks more than a full circle ($456^\circ$) in $17.7\text{ s}$, the wolf turns by $156^\circ$ within $11\text{ s}$, and the second horse trots over $13$ spine lengths in $5.7\text{ s}$.
In each clip, the network recovers one continuous path with regular footfalls. No ground-truth path exists for these videos.

\begin{figure*}[t]
  \centering
  \includegraphics[width=\textwidth]{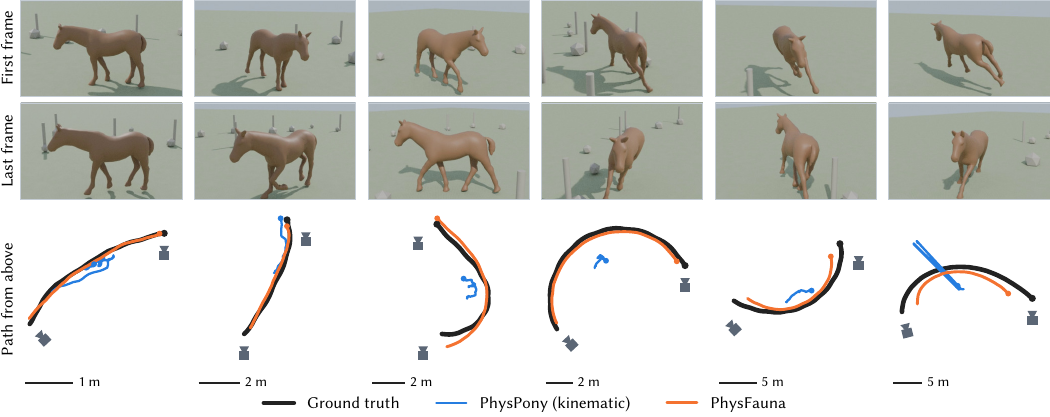}
  \caption{\textbf{Paths against ground truth.} Six of the eighteen rendered test videos, taken as every third clip in order of path length. Top: first and last frame of each five-second video, cropped around the horse. Bottom: path of the root seen from above, scaled by the true spine length and aligned by one horizontal rotation and translation. Dots mark the first frame. Camera symbols show the viewing direction, not the position, in the first and last frame, and the first one looks up the page. The camera follows the horse and turns by at most $43^\circ$, so large changes of view come from the horse. In the last clip, the root of PhysPony twice jumps about $11\text{ m}$ away for three frames.}
  \Description{Six columns. Each shows the first and the last frame of a rendered horse video and, below them, the path of the root seen from above for ground truth, PhysPony kinematic stage, and PhysFauna, with two small camera symbols.}
  \label{fig:gt_paths}
\end{figure*}

\paragraph{Paths Against Ground Truth.}
\Cref{fig:gt_paths} compares recovered paths with ground truth on the rendered horse videos.
The paths are $1$ to $28\text{ m}$ long, and the horse turns by up to $243^\circ$.
After scaling to the true spine length and rigid alignment, the horizontal root error of PhysFauna is $0.23\text{ m}$ (median over nine takes, $95\%$ interval $[0.10, 0.84]\text{ m}$), or $3.7\%$ of the path length for the median clip. The first training run gives $0.31\text{ m}$.
The kinematic stage of PhysPony~\cite{huang2026physpony}, a method made for horses, recovers little of the horizontal travel and has an error of $2.23\text{ m}$ ($[0.85, 4.03]\text{ m}$).

\paragraph{Returning to the Same Place.}
Drift can be measured without ground truth when an animal comes back to a place it has passed before.
We search our screened unseen clips for such returns by registering the background of the video, without any 3D result, and find five, all of one ridden horse (\cref{app:loop}).
After loops of $10$ to $17$ spine lengths, PhysFauna (Offline) misses the earlier position by $0.22$ spine lengths in the median and has the smallest gap in every loop.
The gap is $0.76$ for Kirin~\cite{zhao2026kirin} and $0.89$ for PhysFauna. The offline fit sees the whole clip and a real background that it can track, whereas the network works on windows of $64$ frames and still drifts over long paths.

\paragraph{Fast Motion.}
Paths of fast animals are still too short.
In the nine rendered clips above $2.5\text{ m/s}$, the network recovers about $86\%$ of the path length.
With standard training it recovers only $76\%$, because most animals in the corpus barely move and because real detector errors persist across neighboring frames, unlike the independent noise used in training.
The speed-balanced sampling and correlated landmark noise of \cref{sec:neural_robust}, which we call travel-aware training, address both causes and lower the path error in both training runs without changing the 2D error on wildlife (\cref{tab:travel} in the appendix).

\subsection{Comparisons on Wildlife Video}
\label{sec:eval_wild}

\begin{figure*}[t]
  \centering
  \includegraphics{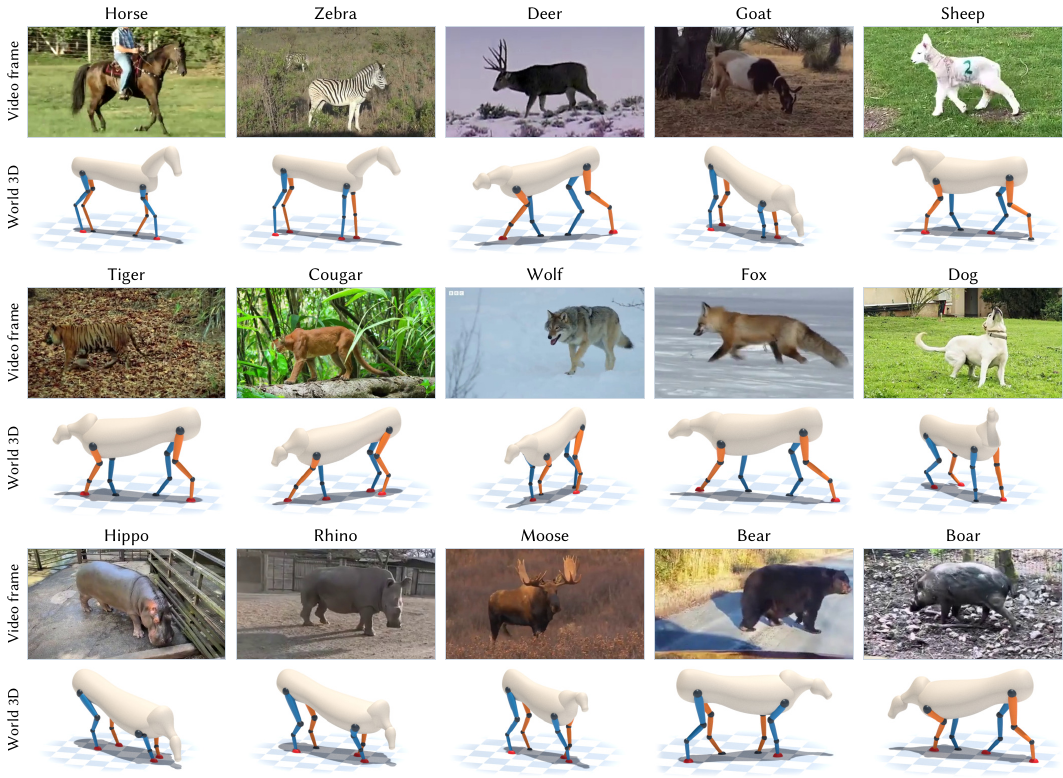}
  \caption{\textbf{Fifteen species, one network.} PhysFauna reconstructs 3D motion from unseen wildlife videos in a single feed-forward pass without species labels. Orange and blue denote left and right legs, and red paws are in contact. Wolf video: BBC.}
  \Description{A grid of fifteen wildlife frames paired with reconstructed 3D poses. Long- and short-legged animals share the same skeleton graph.}
  \label{fig:gallery}
\end{figure*}

\paragraph{Multi-Species Reconstruction.}
\Cref{fig:gallery} shows unseen videos of fifteen species, reconstructed by one network with one skeleton and no species labels.
Their body plans range from tall ungulates such as horse, zebra, and deer to compact carnivores such as tiger, wolf, and fox and to heavy animals such as hippo, rhino, moose, bear, and boar.
Bone lengths stay fixed within a clip by construction, and over all $1{,}200$ unseen test clips, $95\%$ of the paws that the network labels as planted lie within $5\%$ of the leg length of the ground plane.

\begin{figure*}[t]
  \centering
  \includegraphics[width=\textwidth]{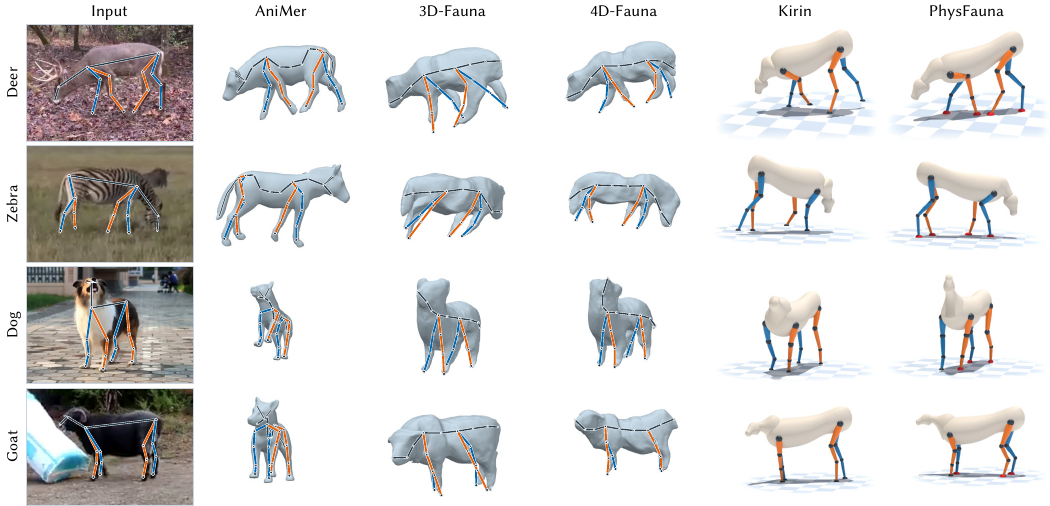}
  \caption{\textbf{Comparison against previous methods.} We compare our reconstructions against AniMer~\cite{lyu2025animer}, 3D-Fauna~\cite{li2024fauna}, 4D-Fauna~\cite{zhao2025aim}, and Kirin~\cite{zhao2026kirin} on unseen wildlife videos. AniMer and 3D-Fauna frequently mispredict animal posture and limb configuration, while 4D-Fauna and Kirin reduce gross pose errors yet still show awkward leg bends. Kirin predicts no floor, so we draw one at its lowest paw, and some of its other standing feet hover above it. In contrast, PhysFauna recovers natural postures, consistent body proportions, and mostly grounded foot contacts in a single feed-forward pass. Kirin and PhysFauna are drawn with the same clay body, which is only for display. Red paws mark predicted contact, which Kirin does not provide. PhysFauna leaves one standing front paw of the dog and of the goat unmarked. Zebra video: Terra Mater.}
  \Description{For a deer, zebra, dog and goat, each row shows the input, three meshes with projected bones, and clay bodies in the Kirin and PhysFauna poses.}
  \label{fig:neural_comparison}
\end{figure*}

\begin{figure*}[t]
  \centering
  \includegraphics[width=0.975\textwidth]{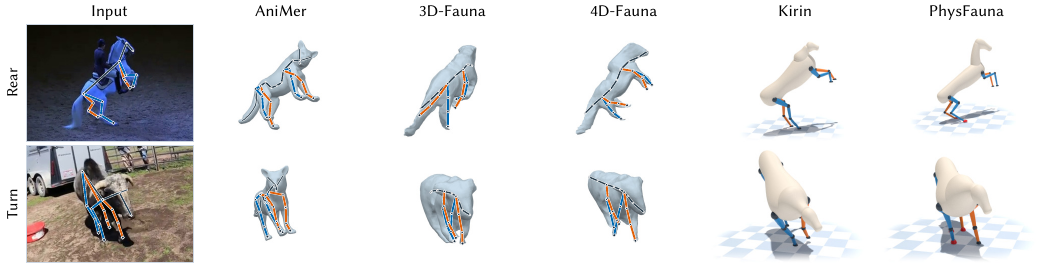}
  \caption{\textbf{Rearing and turning.} We use the same display as in \cref{fig:neural_comparison}. Kirin and PhysFauna both capture the raised forelegs of the rearing horse. As the cow turns toward the camera, its legs overlap in projection and the body hides most of the hind legs. Horse video: ORF.}
  \Description{A horse rears and a cow turns. The three meshes with projected bones and the two clay bodies show differences in leg angles and head orientation.}
  \label{fig:hard_cases}
\end{figure*}

\paragraph{Comparison with Previous Methods.}
\Cref{fig:neural_comparison,fig:hard_cases} compare PhysFauna with the single-image mesh regressors AniMer~\cite{lyu2025animer} and 3D-Fauna~\cite{li2024fauna}, the per-clip mesh optimization 4D-Fauna~\cite{zhao2025aim}, and the video pipeline Kirin~\cite{zhao2026kirin}. Here the network runs on ViTPose-H tracks and optical-flow camera rotations.
Single-image methods treat every frame on its own, so body shape and even the apparent animal category can change within a clip. For the deer in \cref{fig:neural_comparison}, AniMer's shape switches $22$ times in $89$ frames between the dog, horse, and cow families of its body model.
AniMer often falls back to a generic upright posture and collapses when the animal turns toward the camera.
3D-Fauna and 4D-Fauna recover coarse shapes but tangle or foreshorten the legs in frontal views and fast motion, and Kirin shows awkward leg bends and floating paws.
PhysFauna keeps constant proportions, mostly grounded contacts, natural limb bends, and a clear separation of left and right legs in both routine and dynamic motion.

\paragraph{Paw Motion.}
We compare the paw motion of Kirin and PhysFauna on the $533$ test clips ($30{,}942$ frames, $12$ species) for which the released Kirin motion was available to us.
To avoid any assumption about the ground or about contacts, we take the slowest of the four paws in each frame, which should stand still during grounded locomotion, and average its speed over the clip. We also report the RMS paw acceleration. Both are divided by the median leg length $\ell$ of each method, measured from shoulder or hip to paw.
We also estimate the camera rotations from online optical flow instead of offline bundle adjustment on the $145$ clips ($7{,}754$ frames) with clean source video.

\begin{table}[!t]
  \centering\footnotesize
  \caption{\textbf{Paw motion on unseen wildlife clips.} Clip medians over $533$ shared test clips and, in the last block, over $145$ clips with camera rotations from online optical flow. Speed is in $\ell/\mathrm{s}$ and acceleration in $\ell/\mathrm{s}^2$.}
  \label{tab:wild_152}
  \begin{tabular*}{\columnwidth}{@{\extracolsep{\fill}}lrrr@{}}
    \toprule
    \textbf{Method} & \textbf{Clips} & \textbf{Slowest Paw}$\downarrow$ & \textbf{Accel.}$\downarrow$ \\
    \midrule
    Kirin~\cite{zhao2026kirin} & 533 & 0.194 & 4.08 \\
    PhysFauna (Offline) & 533 & \textbf{0.011} & 8.81 \\
    \textbf{PhysFauna} & 533 & 0.080 & \textbf{2.94} \\
    \midrule
    \multicolumn{4}{@{}l}{\emph{Moving clips only}} \\
    Kirin~\cite{zhao2026kirin} & 97 & 0.473 & 11.06 \\
    PhysFauna (Offline) & 97 & \textbf{0.015} & 17.48 \\
    \textbf{PhysFauna} & 97 & 0.165 & \textbf{9.76} \\
    \midrule
    Kirin~\cite{zhao2026kirin} & 145 & 0.172 & 3.44 \\
    \textbf{PhysFauna} & 145 & \textbf{0.072} & \textbf{2.81} \\
    \bottomrule
  \end{tabular*}
\end{table}

As shown in \cref{tab:wild_152}, the slowest paw of PhysFauna moves less than half as fast as that of Kirin, with either source of camera rotations.
PhysFauna (Offline) almost stops it ($0.011\,\ell/\mathrm{s}$), but its discrete contact changes cause higher paw accelerations. The network lies between the two in paw speed and has the lowest accelerations.
Many wildlife clips show an animal that barely travels, which lowers paw speed for every method.
We therefore also report the $97$ clips in which the animal travels more than two spine lengths at over $0.5$ spine lengths per second, as measured by the offline reconstruction. On these clips, the speed falls from $0.473$ to $0.165\,\ell/\mathrm{s}$.

\subsection{Comparisons with Ground Truth}
\label{sec:eval_ext}

On the $18$ rendered horse videos, we compare PhysFauna with the general mesh methods and with two methods made for horses, 4DEquine~\cite{lyu20264dequine} and PhysPony~\cite{huang2026physpony}.
The network of PhysFauna trains on three other horses of the same motion capture dataset. 4DEquine trains on a horse pose dataset derived from it, so we cannot rule out training overlap for that baseline.

\begin{table}[!t]
  \centering\footnotesize
  \caption{\textbf{3D foot configuration on held-out horse renders.} Median 2D image distance and centered camera-space 3D error with $95\%$ bootstrap intervals across nine held-out takes. PhysFauna uses the image width as focal length and no species labels.}
  \label{tab:external_gt}
  \begin{tabular*}{\columnwidth}{@{\extracolsep{\fill}}lrrl@{}}
    \toprule
    \textbf{Method} & \textbf{2D} (px)$\downarrow$ & \textbf{3D} (mm)$\downarrow$ & \textbf{95\% CI} (mm) \\
    \midrule
    AniMer~\cite{lyu2025animer} & 19.96 & 228.1 & [208.0, 306.2] \\
    3D-Fauna~\cite{li2024fauna} & 37.25 & 382.1 & [320.4, 405.2] \\
    4D-Fauna~\cite{zhao2025aim} & 21.69 & 285.4 & [195.8, 334.8] \\
    4DEquine~\cite{lyu20264dequine} & \textbf{4.18} & 95.3 & [78.6, 129.0] \\
    \textbf{PhysFauna} & 8.41 & \textbf{78.5} & [58.3, 97.6] \\
    \midrule
    ViTPose-H (2D input) & 2.96 & --- & --- \\
    \bottomrule
  \end{tabular*}
\end{table}

\paragraph{3D Foot Configuration.}
Mesh and skeleton methods use different joint sets, so we compare the four ordered feet in camera coordinates, after centering them per frame and fitting one scale per clip, with no rotation alignment.
All methods receive the same box around the projected reference landmarks, so this comparison does not test animal detection.
The general mesh methods have large 3D errors ($228$ to $382\text{ mm}$ in \cref{tab:external_gt}), although temporal optimization in 4D-Fauna improves over 3D-Fauna on all nine takes.
4DEquine has the lowest 2D error ($4.18\text{ px}$) and the second-lowest 3D error ($95.3\text{ mm}$).
Its per-clip 2D optimization lowers the 2D error on every take (median $9.83$ to $4.18\text{ px}$) but raises the 3D error on six of nine (median $89.7$ to $95.3\text{ mm}$) and its depth part on all nine, which shows how overfitting 2D evidence can distort depth.
PhysFauna reaches the lowest 3D error ($78.5\text{ mm}$) without species labels or camera calibration and outperforms 4DEquine on seven of nine takes.
Supplying the true intrinsics, whose focal length is $6\%$ longer than our default (the image width), gives similar accuracy ($76.4\text{ mm}$).

\paragraph{Pose and Travel.}
We run PhysPony with its own Mask R-CNN animal boxes on all $900$ frames.
We measure the per-frame Procrustes-aligned error over all $17$ landmarks (PA-17) and over the $12$ limb landmarks (PA-12), the error of the whole sequence with one shared yaw and scale, and the relative error of the horizontal travel distance.
PhysFauna outperforms PhysPony's kinematic estimator on every metric. It lowers PA-17 from $96.7$ to $52.3\text{ mm}$ (a $47.4\text{ mm}$ median paired improvement across takes, $95\%$ interval $[6.9, 60.0]\text{ mm}$), PA-12 from $93.0$ to $44.8\text{ mm}$, the sequence error from $252.8$ to $99.1\text{ mm}$, and the relative travel error from $0.787$ to $0.141$.
Restricted to PhysPony's cropped image window, PhysFauna reaches $61.3\text{ mm}$ PA-17 and $0.117$ travel error, so most of the gain does not come from the wider view.

As motivated in \cref{sec:neural_method}, the network improves on the solver that made its wildlife labels. On the $13$ of $18$ videos that PhysFauna (Offline) finishes, it lowers PA-17 from $125.7$ to $49.4\text{ mm}$ and the path error from $1.05$ to $0.23\text{ m}$ (\cref{tab:offline_gt}).
Like the 2D optimization of 4DEquine, fitting a single clip more closely in 2D costs depth: Stage~2 of our solver lowers the 2D error but raises PA-12 on every take. The fine checkered ground of these renders, which background tracks cannot follow, adds to the path error of the solver (\cref{app:offline_gt}).

\begin{figure}[!t]
  \centering
  \includegraphics[width=\columnwidth]{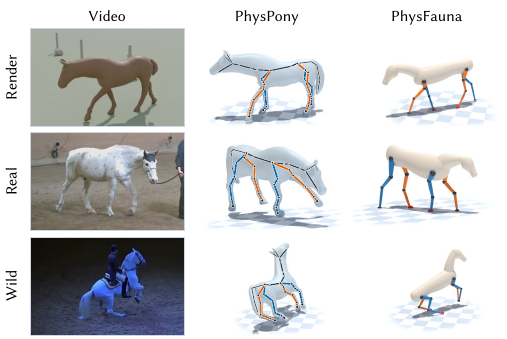}
  \caption{\textbf{Comparison with PhysPony across rendered, real, and wild horse videos.} Even after hours of per-clip physics adaptation, PhysPony struggles to track agile and real-world poses cleanly and frequently loses balance, whereas PhysFauna reconstructs grounded motion in a single feed-forward pass. Wild horse video: ORF.}
  \Description{Three rows comparing video, PhysPony, and PhysFauna on a rendered walking horse, a real indoor horse where PhysPony pitches forward before falling, and a wild rearing horse.}
  \label{fig:physpony_compare}
\end{figure}

\paragraph{Per-Clip Physics Adaptation and Runtime.}
\Cref{fig:physpony_compare} compares PhysFauna with the adapted physics tracker of PhysPony on rendered, real, and wild horse clips.
Without adaptation, the rollouts of the pretrained tracker stop early and cover only $220$ of $900$ rendered frames and $71$ of $892$ wild frames.
Adapting it takes about $8$ to $9$ hours per video on an NVIDIA A10G GPU, and even then it fails on difficult sequences.
On the three rendered clips where adaptation completed (\cref{tab:pony_rollouts}), one rollout ends early and all three have a higher 3D pose error than PhysPony's own kinematic estimate.
On two real videos of the held-out horse, the rollout ends within the first second, at $0.73\text{ s}$ and $0.13\text{ s}$ out of $5\text{ s}$. In the second one a person hides the horse in the first frames, and the animal detector fails.
PhysFauna receives the same boxes, covers both clips to the end, and has a lower pose error than the tracker on the shared frames. However, it recovers only about $70\%$ of the travel, and PhysPony's kinematic stage comes closer on one of the two clips (\cref{app:comparisons}).
On the wild rearing clip, the rollout also ends before the video does.
In contrast, PhysFauna decodes an entire clip in $3.4\text{ ms}$ on a GPU and runs end to end from RGB frames at a median of $15\text{ fps}$ on $26$ clips of nine species, without species-specific rigs or test-time optimization.

\subsection{Gait and Speed}
\label{sec:gait}

\begin{figure}[t]
  \centering
  \includegraphics[width=\columnwidth]{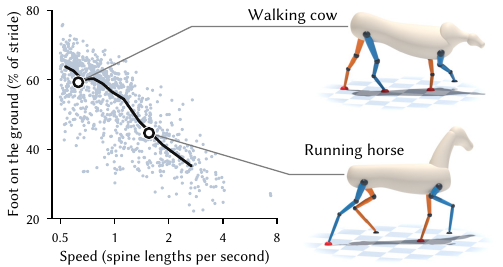}
  \caption{\textbf{The faster an animal moves, the smaller the share of a stride that each foot spends on the ground.} Each dot is one of $1{,}080$ clips of $23$ species, reconstructed with PhysFauna (Offline). The line joins the medians of ten equally large groups of clips sorted by speed. Right: one moment of each marked clip. Red feet are on the ground.}
  \Description{A scatter plot of the share of a stride that a foot stays on the ground against speed. The share falls from about 64 to 35 percent. Two marked clips are drawn on the right: a walking cow with three feet on the ground and a running horse with two.}
  \label{fig:gait}
\end{figure}

The faster an animal moves, the smaller the share of a stride that each foot spends on the ground~\cite{hildebrand1965symmetrical,alexander1989optimization}.
No stage of our method is given this rule or any gait label, so it tests whether the recovered contacts and travel fit together.
\Cref{fig:gait} shows the $1{,}080$ clips of the offline corpus in which the animal travels and at least three feet step regularly (\cref{app:gait}).
The median of this share, known as the duty factor, falls from $64\%$ in the slowest tenth of the clips to $35\%$ in the fastest (Spearman $-0.75$).
The correlation is negative in all $19$ species with at least ten clips.
It also holds without dogs and horses ($-0.64$), the only animals in the motion capture data behind our contact prior.

\subsection{Physics-Based Tracking}
\label{sec:physics}

\begin{figure*}[t]
  \centering
  \includegraphics[width=\textwidth]{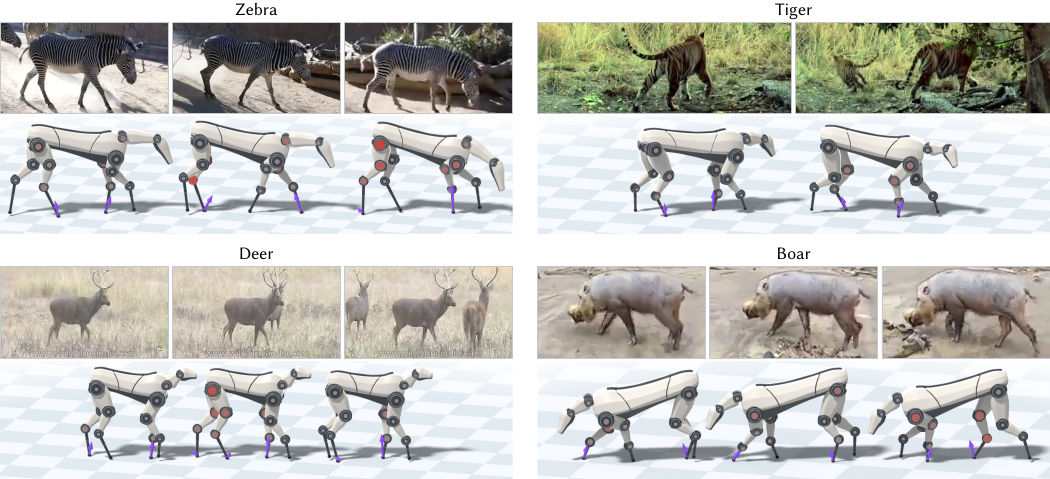}
  \caption{\textbf{From video to simulation for four species.} Each panel shows frames of an unseen video and a simulated body at the same instants, driven only by joint torques to follow PhysFauna's motion. Trunk, neck, and limb lengths follow each animal. Larger, redder discs mean more joint torque, and purple arrows are ground forces. Poses stand at their true places along the path, and floor tiles are half a meter wide. Deer video: wildfilmsindia.com.}
  \Description{Four panels, zebra, tiger, deer, and boar. Each shows two or three video frames of the walking animal and, below each frame, a robot-like simulated body in the same pose on a checkerboard floor.}
  \label{fig:physics_strips}
\end{figure*}

\begin{figure}[!t]
  \centering
  \includegraphics[width=\columnwidth]{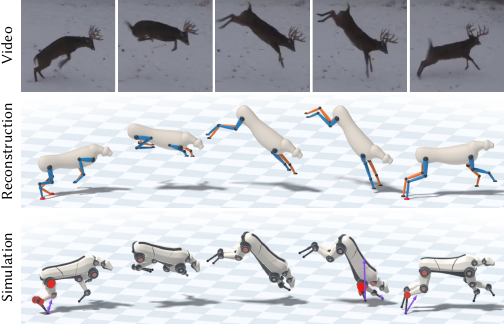}
  \caption{\textbf{A leap, from video to simulation.} Cropped video frames, PhysFauna (Offline) with the jump refinement of \cref{app:sim}, and a MuJoCo~\cite{todorov2012mujoco} simulation that tracks this fit using only joint torques, at the same five instants. In the reconstruction, orange legs are left, blue legs are right, and red paws are in contact. In the simulation, redder discs mean more joint torque, and purple arrows are ground forces. The simulation lands about $0.1\text{ s}$ before the fit. Poses are spread apart for display. Video: Backwoods Life, YouTube.}
  \Description{Three rows of five poses each: a deer pushing off, tucking its legs, descending, reaching the ground with its front feet, and striding on, shown as video frames, as clay reconstructions, and as a robot-like simulated body.}
  \label{fig:deer_leap}
\end{figure}

A motion can look right and still be impossible to carry out.
We therefore let a simulated body track the recovered motions in MuJoCo~\cite{todorov2012mujoco}.
The body floats freely and is driven only by its joint motors, so it moves forward only by pushing against the ground, and it falls if the motion asks for forces that its feet cannot produce.
The model-predictive controller needs no training. It looks $0.27\text{ s}$ ahead and replans $30$ times per second, while torques update at $480\text{ Hz}$ (\cref{app:sim}).

\paragraph{Unseen Wildlife Clips.}
We track the network's output on $30$ unseen clips of $13$ species, $19$ of them picked by hand for visible motion (\cref{fig:physics_strips}, \cref{tab:physics_clips}).
All runs reach the end of the clip, and in $28$ of them only the feet touch the ground.
In the other two, the simulated rhino stumbles onto its chest and recovers, and a rearing horse sits down on its hind legs.
The median root error (RMS) is $2.9\text{ cm}$ horizontally, $1.6\text{ cm}$ vertically, and $1.5^\circ$, and the median joint error is $3.0^\circ$.
Here the controller also receives the contacts that the network predicts.

\paragraph{Comparison with Kirin.}
We let one controller follow the motions of Kirin, PhysFauna, and PhysFauna (Offline) on the $97$ moving clips of \cref{tab:wild_152}, with the same settings for all and without contact labels.
We fixed this protocol before the first run (\cref{app:paired}).
A run is clean if it reaches the end of the clip and only the feet touch the ground.
As shown in \cref{tab:physics_tracking}, this holds for $96$ clips with PhysFauna and for $82$ with Kirin, and the median position error falls by half, from $0.069$ to $0.035$ leg lengths.
PhysFauna's motions travel farther than those of Kirin, but their trunks and paws also move up and down much less, which may make them easier to follow.
PhysFauna (Offline) completes about as many clips as Kirin ($84$). In $24$ of the $97$ clips its fit jumps between two frames (the trunk accelerates by more than $2g$ horizontally or a leg bone turns by more than $90^\circ$ in $0.1\text{ s}$), and ten of its $13$ failures are among them. Only three of the network's motions jump. The network learned mainly from offline fits, yet its motions are easier to carry out than the fits of the same clips.

\begin{table}[!t]
  \centering\footnotesize
  \caption{\textbf{Tracking recovered motions with joint torques.} The same controller follows three reconstructions of the same $97$ moving clips from $43$ unseen videos. Clean runs reach the end and touch the ground only with the feet. Errors are medians over clips in leg lengths $\ell$ and degrees, measured against the motion that is tracked, whose own travel is given on the right.}
  \label{tab:physics_tracking}
  \setlength{\tabcolsep}{3pt}
  \begin{tabular*}{\columnwidth}{@{\extracolsep{\fill}}lrrrr@{}}
    \toprule
    \textbf{Method} & \textbf{Clean Runs}$\uparrow$ & \textbf{Position} ($\ell$)$\downarrow$ & \textbf{Trunk} ($^\circ$)$\downarrow$ & \textbf{Travel} ($\ell$) \\
    \midrule
    Kirin~\cite{zhao2026kirin} & 82 & 0.069 & 4.0 & 4.1 \\
    PhysFauna (Offline) & 84 & 0.061 & 2.1 & 5.8 \\
    \textbf{PhysFauna} & \textbf{96} & \textbf{0.035} & \textbf{1.4} & 4.7 \\
    \bottomrule
  \end{tabular*}
\end{table}

\paragraph{A Leap.}
The leaping deer in \cref{fig:deer_leap} follows PhysFauna (Offline) with the jump refinement of \cref{app:sim}, because the network flattens jumps (\cref{sec:limitations}).
Its video is slow-motion footage. We assume a slowdown of $4.7$ and a leg length of $0.8\text{ m}$, so its times, heights, and loads are estimates.
The run finishes upright and touches the ground only with its feet, with root errors (RMS) of $8.6\text{ cm}$ horizontal, $8.9\text{ cm}$ vertical, and $16.2^\circ$.
The deer lands about $0.1\text{ s}$ before the fit, its trunk peaks at $0.90\text{ m}$ instead of $1.03\text{ m}$, and it hops twice on its front feet before a hind foot touches down.
For this motion only, the controller is also rewarded for matching the lowest paw height of the fit, and seven more runs with other random seeds finish upright as well (\cref{app:sim}).

\section{Ablation Studies}
\label{sec:ablations}

We test what the training data and the camera model contribute to the network, what each stage contributes to the offline optimizer, and whether the results stay consistent over long videos.

\subsection{Training Data and Camera Model}
\label{sec:eval_sources}

\begin{figure}[!t]
  \centering
  \includegraphics[width=\columnwidth]{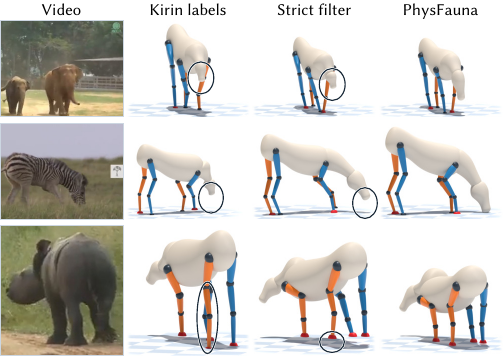}
  \caption{\textbf{Effect of the training clips.} Three unseen videos, reconstructed by networks trained on Kirin's 3D labels, on our labels for strictly filtered clips, and on our labels for all clips, weighted by quality (PhysFauna). The first network saw only seven elephants and no rhino, which explains part of its errors. Circles mark errors: a missing elephant trunk, a muzzle that does not reach the ground, legs that are too long (Kirin), and paws that float (strict filter). We chose clips with large differences; \cref{tab:neural_bench} gives averages. Elephant video: ElephantNews. Zebra video: Terra Mater.}
  \Description{A grid of three rows and four columns. The rows show an elephant walking toward the camera with its trunk swinging to the side and a smaller elephant next to it, a grazing zebra, and a rhino seen from behind. The columns show the video frame and three reconstructions of the larger elephant, the zebra, and the rhino as clay bodies with colored legs on a checkerboard floor: from the network trained on Kirin's labels, from the one trained on strictly filtered clips, and from PhysFauna. Circles mark the short snout of the elephant and the gap between the zebra's muzzle and the floor in the second and third columns, the long legs of the rhino in the second column, and the gap below its paws in the third column. The PhysFauna column has no circles.}
  \label{fig:ablation_visual}
\end{figure}

\begin{table}[!t]
  \centering
  \footnotesize
  \setlength{\tabcolsep}{3.0pt}
  \caption{\textbf{Ablation of the training data and the camera model.} 3D error on eleven held-out motion capture takes in spine units $S$, 2D error on $253$ screened unseen wildlife clips, share of supporting paws that float (on the $153$ unseen clips in which the animal travels), and 3D foot error on the $18$ horse renders with camera rotations from optical flow. Rows are means of two training runs (\cref{app:ablation}).}
  \label{tab:neural_bench}
  \begin{tabular*}{\columnwidth}{@{\extracolsep{\fill}}lrrrr@{}}
    \toprule
    \textbf{Variant} & \textbf{3D} ($S$)$\downarrow$ & \textbf{2D} (px)$\downarrow$ & \textbf{Float} (\%)$\downarrow$ & \textbf{Feet} (mm)$\downarrow$ \\
    \midrule
    No wildlife (mocap only) & 0.045 & 8.39 & 3.9 & 75.8 \\
    Kirin labels ($8.3\text{k}$) & 0.046 & 9.41 & 6.2 & 178.1 \\
    Our labels, same clips ($8.3\text{k}$) & 0.044 & 6.10 & 1.4 & 79.2 \\
    Strict filter ($3.0\text{k}$) & 0.044 & 6.19 & 2.6 & 77.1 \\
    All clips, equal weights ($17.8\text{k}$) & 0.044 & 5.85 & \textbf{1.1} & 80.8 \\
    No mocap & 0.101 & 5.99 & 1.4 & 118.6 \\
    \midrule
    No camera input & \textbf{0.043} & 6.23 & 1.2 & 113.9 \\
    No tilt correction & \textbf{0.043} & \textbf{5.76} & 1.3 & 121.9 \\
    \midrule
    \textbf{PhysFauna (all, $17.8\text{k}$)} & \textbf{0.043} & 5.92 & \textbf{1.1} & \textbf{75.3} \\
    \bottomrule
  \end{tabular*}
\end{table}

\Cref{tab:neural_bench} compares networks that share the architecture and the training recipe, and \cref{fig:ablation_visual} shows the effect of the wildlife supervision on the same videos. \Cref{app:ablation} adds further variants.

\paragraph{Motion Capture Alone Is Not Enough.}
Training on dogs and horses only is about as accurate as the full model on held-out takes of these two species and on the horse renders ($75.8$ against $75.3\text{ mm}$), but its 2D error on unseen wildlife is $42\%$ higher, consistent with the wrong body proportions in \cref{fig:s0_transfer_fail}.

\paragraph{The Labels Matter.}
With Kirin's 3D trajectories as labels, the 2D error stays above $9\text{ px}$, $6.2\%$ of the supporting paws float, and the 3D foot error on the horse renders more than doubles.
With our offline reconstructions of the same $8{,}276$ clips, the 2D error falls to $6.10\text{ px}$ and the share of floating paws to $1.4\%$. Over all $1{,}200$ clips, where most animals barely move, Kirin's labels give fewer floating paws ($4.9\%$ against $6.5\%$) but a much higher 2D error ($11.7$ against $7.4\text{ px}$).

\paragraph{Keeping Every Clip Helps.}
Training only on the $3.0\text{k}$ clips that pass the strict filter leaves the 3D errors unchanged within the spread of the two runs, but the 2D error on wildlife gets worse and more than twice as many paws float.
Over all $1{,}200$ unseen clips, which include poorly tracked ones, the 2D error is $10\%$ higher with the filter, and the share of floating paws rises from $5.6\%$ to $7.9\%$.
Clip by clip, the full model has the lower 2D error on $73\%$ of the clips, and its paws float less often on $38\%$ and more often on $16\%$ of them.

Most of this gain comes from keeping the clips, not from weighting them by quality.
With equal weights for all clips, the 2D error is even slightly lower ($5.85$ against $5.92\text{ px}$).
The weights help in two other ways. Over all $1{,}200$ clips, they lower the share of floating paws from $6.3\%$ to $5.6\%$, although not on the clips in which the animal travels. They also give the elephant in \cref{fig:ablation_visual} its trunk: our 3D labels miss it, and the weights let the 2D landmarks outweigh them. With equal weights it stays short.

\paragraph{Motion Capture Anchors Depth.}
Without motion capture, the 3D error more than doubles although the 2D error on wildlife hardly changes. A low 2D error on wildlife therefore does not imply accurate 3D poses.

\paragraph{Camera Rotations.}
The two camera choices make no clear difference on the motion capture takes, where the true rotations are given, but they matter once the rotations are estimated.
With rotations from optical flow, the foot error on the horse renders rises from $75$ to $114\text{ mm}$ without camera input, and to $122\text{ mm}$ without tilt correction, that is, without the correction head and the camera perturbation that trains it (\cref{sec:neural_robust}). The flow rotations themselves do not lower this error: with one fixed level camera for all frames, the full model reaches $68\text{ mm}$.

\begin{figure}[!t]
  \centering
  \includegraphics[width=\columnwidth]{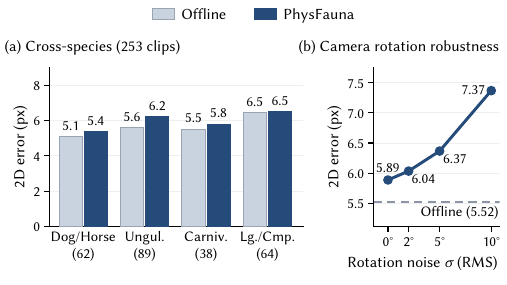}
  \caption{\textbf{Family generalization and camera-noise sensitivity.} (a) Median 2D error over $253$ unseen clips from $22$ species: dogs and horses, other ungulates, other carnivores, and large or compact animals such as elephant, bear, and pig (clip counts in parentheses). (b) 2D error under synthetic rotation noise on $\mathbf{R}_c$. The dashed line is the offline fit without added noise.}
  \Description{Left: grouped bar chart comparing the 2D errors of Offline and PhysFauna across four animal families. Right: line chart showing the 2D error of PhysFauna under increasing camera rotation noise against the clean Offline baseline.}
  \label{fig:neural_diagnostics}
\end{figure}

\Cref{fig:neural_diagnostics} further probes two practical challenges: animal families without mocap data and camera rotation errors.
On the $253$ screened clips, one feed-forward pass stays within $1\text{ px}$ of the offline optimizer in each of four animal families, although the optimizer fits each clip separately. The gap is largest for ungulates ($0.6\text{ px}$) and below $0.1\text{ px}$ for large and compact animals, where the optimizer itself has its largest error. Over all $1{,}200$ clips, it grows to $1.7\text{ px}$ for carnivores.
Synthetic rotation noise degrades the result gracefully: the 2D error rises by $0.5\text{ px}$ at $5^\circ$ and by $1.5\text{ px}$ at $10^\circ$.
Without tilt correction, the 2D error at $10^\circ$ is slightly lower ($6.99$ against $7.29\text{ px}$, means of two runs), so the correction brings no 2D gain in this test. On the horse renders with rotations from optical flow, it also lowers the 2D foot error, from $9.7$ to $8.3\text{ px}$.
\Cref{app:neural_details} evaluates an alternative generative Flow Matching head for sustained leg occlusion.

\subsection{Offline Stages}
\label{sec:eval_offline}

\begin{figure}[!t]
  \centering
  \includegraphics[width=\columnwidth]{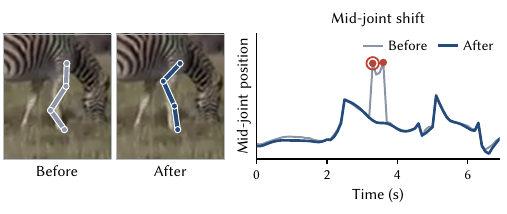}
  \caption{\textbf{Coplanar limb refinement removes limb noise.} Because the optimizer is sensitive to input noise, it can occasionally flip a leg into an awkward bend (left). Our refinement keeps the limb in a consistent, natural posture. Right: the elbow's position relative to the shoulder, where the abrupt jump (red dots) disappears after refinement. The ring marks the frame on the left. Video: Terra Mater.}
  \Description{Left: before and after projections of a zebra front leg overlaid on the cropped savanna video frame show a flipped leg in gray before coplanar refinement and a natural posture in navy after. Right: a time series titled Mid-joint shift plots the elbow position relative to the shoulder over time; the gray Before curve jumps up at the red dots before returning, while the navy After curve has no such jump and matches the rest of the clip.}
  \label{fig:height_curves}
\end{figure}

The offline solver treats its four stages one after another and locks each solved subproblem before it advances (\cref{sec:offline}).
We disable or merge individual stages and count the clips whose result stays close to, or is not clearly worse than, that of the full solver on the same clip. \Cref{tab:ablations} in the appendix lists all checks.
Without the small limb adjustments of Stage~1, the 2D error after this stage grows by more than $1$ px in $20$ of $21$ clips.
Solving bone lengths together with contact support fails the checks in $14$ of $99$ clips.
Keeping the initial contacts instead of searching for them in Stage~3 leaves a larger balance residual in $16$ of $21$ clips, and dropping the soft pose prior cuts the smoothness pass rate nearly in half. Stage~3 also has a price: on $83$ clips, the median 2D error rises from $6.2$ to $7.6\text{ px}$ (\cref{tab:progression}).
The coplanar refinement of Stage~4 (\cref{fig:height_curves}) removes all $136$ mid-joint jumps above a still foot in our $99$ diagnostic clips and leaves the contacts and ground forces of Stage~3 untouched (\cref{tab:streamlined_99}). In the full corpus, fewer than $50$ of $20{,}906$ fits keep at least one such jump.

\subsection{Long Videos}
\label{sec:eval_long_video}

\begin{figure}[!t]
  \centering
  \includegraphics[width=\columnwidth]{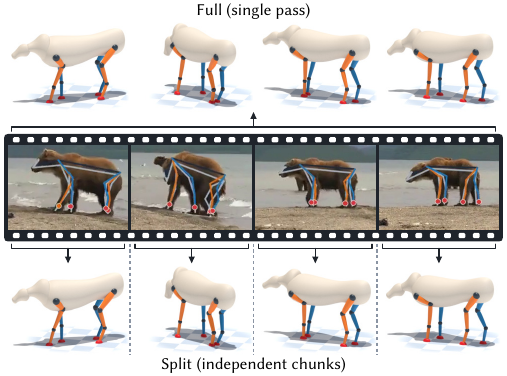}
  \caption{\textbf{The network stays consistent across long clips.} We test whether splitting a clip into independent chunks changes the recovered motion. Even when each chunk is predicted separately, it closely matches the reconstruction of the whole clip in posture, proportions, and foot contacts. Lines on the video frames show the 2D landmarks (gray) and the offline fit (colored).}
  \Description{A film strip with four frames of a walking bear. Above it are the poses from one pass over the whole clip, and below it are the nearly identical poses from four independent chunks.}
  \label{fig:long_video}
\end{figure}

The network sees only $64$ frames at a time, so we test whether it stays consistent on longer clips.
On all $119$ unseen test clips of at least $120$ frames ($12$ to $32$ seconds, $19$ species), we compare inference over the whole clip with independent inference on two to five chunks, using the same camera rotations.
As illustrated in \cref{fig:long_video}, the chunks closely match the whole clip: bone lengths differ by $1.7\%$, local 3D poses by $0.011\,S$, and contacts agree in $99.1\%$ of the cases (\cref{tab:long_video} in the appendix).
Independent chunks leave visible seams where they meet. A single pass removes them and lowers the pose and heading jumps at these cuts by nearly an order of magnitude, down to the frame-to-frame motion inside a clip.

\section{Application and Discussion}
\label{sec:discussion}

We retarget the recovered motions to skinned meshes, then discuss the assumptions that bound our current system.

\subsection{Skinned Mesh Retargeting}
\label{sec:apps}

\begin{figure}[!t]
  \centering
  \includegraphics[width=\columnwidth]{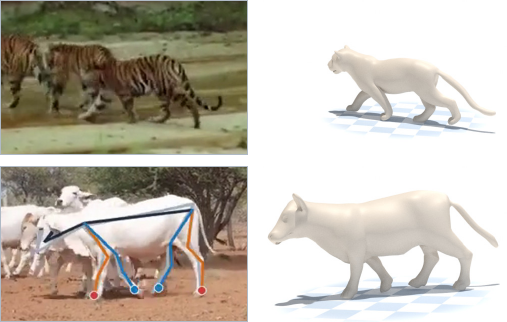}
  \caption{\textbf{Skinned mesh retargeting.} Video frames paired with PhysFauna predictions retargeted onto SMAL~\cite{zuffi2017smal} meshes for a tiger (the rightmost one) and a cow. The lines on the cow show the 2D landmarks (gray) and the offline fit (colored).}
  \Description{Two rows, a tiger and a cow, each with a video frame on the left and a skinned mesh in the same pose on the right.}
  \label{fig:applications}
\end{figure}

Because PhysFauna outputs constant bone lengths and grounded foot contacts, its trajectories retarget directly to parametric skinned meshes without per-frame bone rescaling.
We fit clip-constant shape parameters and per-frame joint rotations using flat-foot contact constraints, dual-quaternion skinning, and a passive gravity-driven tail chain.
As shown in \cref{fig:applications}, this transfers feed-forward predictions cleanly onto SMAL~\cite{zuffi2017smal} meshes across tiger and cow videos while preserving global travel and planted footfalls.

\subsection{Limitations and Failure Cases}
\label{sec:limitations}

\begin{figure}[!t]
  \centering
  \includegraphics[width=\columnwidth]{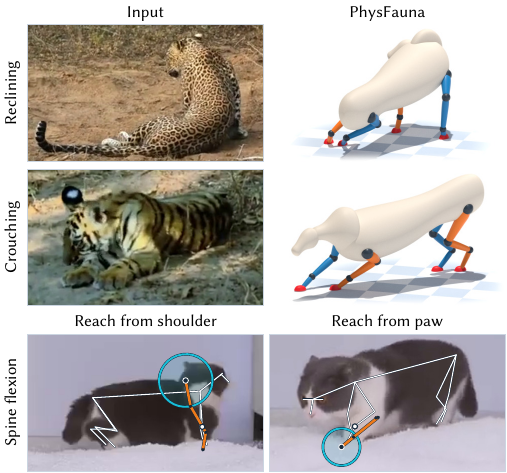}
  \caption{\textbf{Representative failure cases.} Top and middle: reclining and belly-down crouching violate our assumption that only the paws touch the ground, lifting the torso or forcing upright poses. Bottom: offline fit of a short-legged cat with a flexed spine. The ellipses show where the elbow (seen from the shoulder, left) and the wrist (seen from the paw, right) can appear, but the detected joints (white dots) lie outside.}
  \Description{Three rows. A reclining leopard and a crouching tiger are reconstructed as standing or leaning animals. For a cat with a bent spine, detected joints lie outside the ellipses that its leg bones can reach.}
  \label{fig:failures}
\end{figure}

PhysFauna relies on two simplifying assumptions that bound where it operates reliably. \Cref{fig:failures} illustrates both.
First, our offline balance and contact model assumes flat horizontal ground that only the paws touch.
Non-locomotive postures such as sitting, reclining, and belly-down crouching violate this assumption and lift the torso off the floor. The network, shown in the top two rows, learned from these offline fits and inherits the error.
Steep slopes also violate this assumption, and uncalibrated slow motion can hide flight phases (\cref{app:sim}).
The focal length of web video is unknown, and an estimate that is too short compresses paths along the viewing direction (\cref{app:loop}).
Second, modeling the trunk as one rigid ellipsoid omits spine curvature.
Given a fixed shoulder, hip, or paw and the length of the bone attached to it, projecting the resulting 3D reach sphere onto the image plane forms a reachability ellipse that bounds where the next joint can appear.
When a short-legged feline flexes its spine during a crouch, the detected elbow or wrist can fall outside this ellipse, as shown in the bottom row of \cref{fig:failures}.

Additional bounds stem from training coverage and landmark-only inputs.
Feed-forward predictions keep jumping animals too close to the ground: in the three unseen wildlife clips where the offline fit keeps all four paws at least $0.1$ spine lengths above the ground for three or more frames, all from one horse video, the network recovers less than a tenth of that height.
Such airborne frames make up only $0.01\%$ of the wildlife training corpus.
Planted paws are not locked either. In moving test clips, a paw drifts by $5\%$ of the leg length during one contact phase of the network, against less than $1\%$ in the offline fits (medians over clips).
The network also keeps the trunk too level in fast motion: in the fastest tenth of the side-view test frames, its image tilt follows only about $70\%$ of the change in the 2D tracks.
Wildlife has no 3D ground truth or measured forces, so for most species we can check only 2D agreement and contacts. Extreme full-speed sprints fall outside typical AiM3D wildlife velocities.
Finally, neither the offline solver nor the Temporal Transformer inspects RGB image appearance directly at inference time, leaving both sensitive to prolonged 2D tracker dropouts or swapped left--right landmark identities.

\subsection{Conclusion}
\label{sec:conclusion}

Physical consistency provides an effective bridge from single-camera wildlife video to multi-species 3D motion recovery.
By sequentially locking camera travel, bilateral proportions, contact-patch balance, and coplanar limbs offline, imperfect monocular tracks become world-space supervision with one shared skeleton layout. Distilling the whole corpus together with motion capture, which anchors depth, brings this capability to interactive feed-forward inference.
Extending the representation to articulated spinal flexion, sloped terrain, and image-conditioned occlusion recovery offers natural directions for future work.

\bibliographystyle{ACM-Reference-Format}
\bibliography{refs}

\appendix
\crefalias{section}{appendix}
\crefalias{subsection}{appendix}
\crefalias{subsubsection}{appendix}
\begin{table*}[!t]
  \centering
  \footnotesize
  \renewcommand{\arraystretch}{1.10}
  \caption{\textbf{Summary of Notation.} Unified mathematical notation across offline optimization and neural distillation.}
  \label{tab:notation}
  \begin{tabularx}{\linewidth}{@{}ll>{\raggedright\arraybackslash}X@{}}
    \toprule
    \textbf{Symbol} & \textbf{Scope} & \textbf{Definition and Role} \\
    \midrule
    $t,\ L$ & Global & Time (s) and nominal leg length $L$ of the species (m). \\
    $\mathbf{c}_t, \mathbf{R}_{b,t}, \theta_t$ & Trunk & World trunk center (m), body-to-world rotation ($\SO{3}$), and vertical-axis yaw angle. \\
    $\boldsymbol{\varphi}(t), \boldsymbol{\beta} \in \R^9$ & Articulation & Relative joint angles and clip-shared bilateral morphology log-scales ($6$ leg, $1$ trunk, $2$ width). \\
    $\mathbf{u}_{t,j}, w_{t,j}, \mathbf{x}_{t,j}, \mathbf{r}_{t,i}$ & Kinematics & 2D landmarks/visibility weights, world joints ($17$ points), and contact patch centers $\mathbf{x}_{\mathrm{term},i}-0.025L\mathbf{e}_z$. \\
    $\mathbf{R}_{c,t}, \mathbf{t}_t, \mathbf{K}$ & Camera & Clamped degree-3 cubic world-to-camera rotation, translation, and pinhole intrinsics ($\R^{3\times 3}$). \\
    $\mathbf{p}_{t,k}, \tilde{\mathbf{p}}_k, \zeta_k = d^0_k e^{\delta_k}, \boldsymbol{\rho}_k$ & Scene & 2D/3D static background points, anchor-frame depth with log-scale $\delta_k$, and anchor-frame camera ray with unit depth. \\
    $\mathbf{s}, \widehat{s}_{t,i}, \mathbf{f}_i(t), \boldsymbol{\tau}_i(t), \boldsymbol{\omega}$ & Support & Binary contact mask ($\{0,1\}^4$), predicted contact prob., ground force, contact moment, and world angular velocity ($\widehat{\omega}$ predicted yaw rate). \\
    $c_z(t), z_w$ & Height / Prior & $C^2$ cubic height spline ($c_z$) and $64$-D VAE latent code for window $w$. \\
    $\psi_i(t), \eta_i(t), \sigma_i$ & Limb Chart & Lateral chord-plane swivel, unconstrained span logit, and binary folding branch ($\pm 1$). \\
    $\phi_{\mathrm{reg}}(r)$ & Robust Kernel & Smooth Pseudo-Huber loss $\phi_{\mathrm{reg}}(r) = 2(\sqrt{1+r^2}-1)$~\cite{barron2019general}. \\
    \bottomrule
  \end{tabularx}
\end{table*}

\section{Interfaces, Priors, and Solver Budgets}
\label{app:interfaces}

Key mathematical symbols used across the main text and appendix derivations are summarized in~\cref{tab:notation}.

\subsection{Prepared Inputs, Priors, and Skeleton Layout}
\label{app:prior_specs}

The standalone optimizer starts from precomputed arrays rather than raw RGB frames: (1) $17$ mapped 2D landmarks per frame ($\mathbf{u}_{t,j} \in \R^2$, confidence, and availability mask); (2) coarse 3D body/camera initialization and $34$-slot working skeleton, which starts from a static template of the same or a similar species; (3) four marginal foot stance probabilities $\widehat{s}_{t,i} \in (0,1)$ ordered $(\mathrm{LF,RF,LH,RH})$; (4) predicted body-frame forward speed $\widehat{v}_f$ and yaw rate $\widehat{\omega}$ interpolated over time; (5) fixed intrinsics $\mathbf{K}$, anchor-frame scene tracks with positive initial depths $d^0_k$, ellipsoid trunk radii, and rectangular contact-patch half-sizes $(X,Y)$; and (6) nominal leg length $L$. Left/right landmark identity and intrinsics come from this prepared bundle, and dog and horse mocap sources map into PhysFauna's shared $17$-point quadruped topology. The horse motions are hSMAL fits to optical markers. The coarse initialization lifts the 2D tracks to 3D with a network trained on the mocap data, using the bone lengths of the species skeleton, and then fits body and camera. The contact and speed predictors are small Transformers that see $31$ frames at a time. On held-out takes projected through synthetic cameras without noise, the contact F1 is $0.998$ for dogs and $0.980$ for three takes of our test horse, which also served to select both models, and the forward-speed error (RMS) is $0.21\,L/\mathrm{s}$ for dogs and $0.40\,L/\mathrm{s}$ for another horse. The camera path starts from PnP on tracked ground points. Note that $L$ sets global unit normalization and need not equal total fitted leg length; the pose prior separately normalizes inputs by median limb reach.

\paragraph{Slow-Motion Timing.}
For the small number of clips flagged as slow motion, we scale the timestamps by a constant factor before fitting gravity and dynamics; all other clips use native video time.

\paragraph{Temporal Pose Prior.}
We use a frozen temporal-convolutional variational autoencoder ($64$-D latent, trained for $4{,}000$ steps on real dog and horse sequences). Sliding $32$-frame windows (stride $16$) pack $45$ channels per sample ($12$ leg link unit vectors, $2$ head/neck vectors, normalized trunk elevation, roll, and pitch), paired with a $29$-D morphology vector $b$ (anchors, segment lengths, and head/neck geometry). Forward kinematics maps $(x_w,b)$ to $19$ normalized body and limb points. Soft weighting ($0.08$) allows reconstructed locomotion to depart freely from the decoder whenever image detections or body balance disagree.

\subsection{Tracking, Occlusion Gate, and Solver Budgets}
\label{app:budgets}

Upstream camera track extraction detects Shi--Tomasi features~\cite{shi1994good} outside a $15\text{ px}$-padded animal box on $640\times 360$ images via forward--backward Pyramidal KLT ($21\times 21$ window, 4 levels, $<1.0\text{ px}$ round-trip check), replenished every 5 keyframes evenly between $80$ upper-scene horizon tracks and $80$ near-ground tracks below the lowest visible foot. Camera bundle adjustment evaluates $80\%$ of background observations using deterministic indexing, holding out $20\%$.

Before the contact search of Stage~3 (and inherited by Stage~4), a conservative side-view occlusion gate attenuates duplicated far-side leg keypoint weights to $0.20$ whenever $|\widehat{\mathbf{r}}_{\mathrm{cam}}\cdot\widehat{\mathbf{y}}_{\mathrm{body}}| > 0.45$ and paired left/right detections overlap within $\max(2\text{ px}, 0.06 S_{\mathrm{win}})$ across adjacent frames, where $S_{\mathrm{win}}$ is the 2D distance between withers and pelvis. At least two of the three joint pairs must overlap, and the legs must differ in depth by more than $0.03L$. During continuous refinement, 2D observations are blended with a local quadratic trend ($0.25\text{ s}$ half-window, $0.65$ blend weight), and reprojection errors below $4\text{ px}$ carry no cost.

All optimizations run sequentially on CPU in \texttt{float64} precision (single Torch thread per worker) using Strong-Wolfe multi-block L-BFGS~\cite{liu1989lbfgs}:
\begin{itemize}
  \item \textbf{Camera \& Travel:} $5 \times 80$ initial block iterations, then $11 \times 400$ further iterations ($0.4\text{ s}$ cam/root, $0.15\text{ s}$ bounded leg vectors).
  \item \textbf{Shared Proportions:} $8 \times 300$ iterations ($0.10\text{ s}$ leg/head splines, $0.30\text{ s}$ trunk splines).
  \item \textbf{Contact \& Support:} $4 \times 140$ L-BFGS blocks, refreshing segment-Viterbi contact search before blocks $0$ and $2$ with exact Clarabel~\cite{goulart2024clarabel} QP table caching whenever arguments repeat verbatim.
  \item \textbf{Limb Refinement:} $2 \times 160$ body-forward warm iterations (evaluating fore signs $(-1,-1)$ and $(+1,+1)$, selecting per-leg minimum), followed by $1 \times 360$ final lateral-chart iterations ($0.15\text{ s}$ internal splines; native velocity/accel and swivel differences; $40$-video-Hz span regularizers).
\end{itemize}

\section{Mathematical Formulation}
\label{app:math}

Optimization weights are consolidated in~\cref{tab:weights_cam_shape,tab:weights_sup_leg}. Formal equations omitted from the main text are detailed below.

\subsection{Camera Coordination and Morphology Kinematics}
\label{app:cam_shape_math}

\begin{table*}[!t]
  \centering
  \footnotesize
  \renewcommand{\arraystretch}{1.10}
  \caption{\textbf{Hyperparameters of Stages 1 and 2 (Camera \& Travel, Shared Proportions).}}
  \label{tab:weights_cam_shape}
  \begin{tabularx}{\linewidth}{@{}lll>{\raggedright\arraybackslash}X@{}}
    \toprule
    \textbf{Module} & \textbf{Weights \& Knot Spacings} & \textbf{Scales \& Bounds} & \textbf{Role} \\
    \midrule
    Camera Splines & $\Delta t = 0.4\text{ s}$, $\Delta t_{\mathrm{leg}} = 0.15\text{ s}$ & Leg rotation $\alpha_{\max}=0.45\text{ rad}$ & Camera/root vs.\ bounded limb splines \\
    Camera Proj. & $w_{\mathrm{img}}=1$, $w_{\mathrm{bg}}=1$, $w_{\mathrm{dep}}=0.002$ & $\sigma_{\mathrm{img}}=12\text{ px}$, $\sigma_{\mathrm{bg}}=3\text{ px}$ & Foreground keypoints \& $80\%$ scene fit \\
    Camera Contact & $w_{\mathrm{st}}=0.5$, $w_{\mathrm{fl}}=0.5$ & $\sigma_{\mathrm{st}}=0.4\,L/\text{s}$, $0.04L$, $0.02L$ & Soft stance slip \& ground height \\
    Camera Motion & $w_{\mathrm{mot}}=0.1$, $w_{\mathrm{lat}}=0.3$ & $\sigma_{\mathrm{fwd}}=1.5$, $\sigma_\omega=0.5$, $\sigma_{\mathrm{lat}}=0.3$ & Forward speed, yaw rate, zero sideslip \\
    Camera Reg. & $w_{\mathrm{loc}}=1$, $w_{\mathrm{lv}}=0.05$, $w_{\mathrm{acc}}=0.01$ & $\sigma_{\mathrm{loc}}=0.15$, $C_z\ge 0.1L$ & Smoothness \& camera height guard \\
    \midrule
    Morphology Rig & $\Delta t_{\mathrm{leg}}=0.10\text{ s}$, $\Delta t_{\mathrm{body}}=0.30\text{ s}$ & $\beta_{\max}=\ln 1.35$, tilt $0.60\text{ rad}$ & Bilateral 9-DoF constant proportions \\
    Morph.\ Vision & $w_{\mathrm{img}}=1$, $w_{\mathrm{vel}}=0.3$ & $\sigma_{\mathrm{img}}=12\text{ px}$, $\sigma_{v,\mathrm{px}}=60\text{ px/s}$ & 2D rays \& body-relative paw velocity \\
    Morph.\ Priors & $w_{\mathrm{loc}}=0.15$, $w_{\mathrm{j}}=0.05$, $w_{\beta}=0.1$ & Bend $\le 2.6\text{ rad}$, sideways bone component $\le 0.6$ & Posture, proportion \& soft-hinge priors \\
    Morph.\ Contact & $w_{\mathrm{st}}=0.35$, $w_{\mathrm{ch}}=0.6$, $w_{\mathrm{fl}}=2$ & $\sigma_{v,\mathrm{st}}=0.3\,L/\text{s}$, $0.04L$, $0.02L$ & Stance speed \& ground adherence \\
    \bottomrule
  \end{tabularx}
\end{table*}

In camera frame $\mathbf{x}^{\mathrm{cam}} = \mathbf{R}_{c,t}\mathbf{x} + \mathbf{t}_t$ (optical center $-\mathbf{R}_{c,t}\T \mathbf{t}_t$), perspective projection $\pi_{\mathbf{K}}(\mathbf{x}^{\mathrm{cam}})$ applies normalized intrinsics $(f_x,f_y,c_x,c_y)$ with near-zero depth guarding ($\max(z^{\mathrm{cam}}, 0.05L)$):
\begin{equation}
  \tilde{\mathbf{p}}_k = \mathbf{R}_{c,t_{a_k}}\T \big(d^0_k e^{\delta_k}\,\boldsymbol{\rho}_k - \mathbf{t}_{t_{a_k}}\big),
  \label{eq:anchor_bg}
\end{equation}
which constrains moving camera pose and static scene depth log-scales $\delta_k$ together across shared background tracks. Camera--travel coordination minimizes image reprojection, held-in background reprojection, soft stance terms, pose/depth smoothness, and the directional travel prior:
\begin{equation}
  \begin{aligned}
    E_{\mathrm{travel}} \propto &\;
    \phi_{\mathrm{reg}}\!\left(\frac{(\mathbf{R}_b\T \dot{\mathbf{c}}_t)_x / L - \widehat{v}_f}{1.5}\right)
    + \phi_{\mathrm{reg}}\!\left(\frac{\dot{\theta}_t - \widehat{\omega}}{0.5}\right) \\
    &\;+ \frac{w_{\mathrm{lat}}}{w_{\mathrm{mot}}} \phi_{\mathrm{reg}}\!\left(\frac{(\mathbf{R}_b\T \dot{\mathbf{c}}_t)_y / L}{0.3}\right),
  \end{aligned}
  \label{eq:travel_cue}
\end{equation}
paired with length-preserving vector rotations $\mathbf{q}_{t,i,s} = \mathbf{q}_{t,i,s-1} + \exp([\boldsymbol{\alpha}_{t,i,s}]_\times)\mathbf{v}^0_{t,i,s}$ ($\boldsymbol{\alpha}$ softly bounded at $0.45\text{ rad}$).

In morphology calibration, setting bounded bilateral log-scales $\boldsymbol{\beta} = \beta_{\max}\tanh(\boldsymbol{\gamma})$ with unconstrained parameters $\boldsymbol{\gamma}$ and $\beta_{\max} = \ln 1.35$, and relative pitch--abduction rotations
\begin{equation}
  \mathbf{Q}_{t,i,s} = \mathbf{Q}_{t,i,s-1}\mathbf{R}_y(\varphi_{t,i,s,1})\mathbf{R}_x(\varphi_{t,i,s,2})
\end{equation}
yield exact constant segment vectors over time:
\begin{equation}
  \mathbf{q}_{t,i,s}(\boldsymbol{\beta}, \boldsymbol{\varphi}) = \mathbf{q}_{t,i,0}(\boldsymbol{\beta}) + \sum_{r=1}^s l^0_{i,r} e^{\beta_{i,r}}\,\mathbf{Q}_{t,i,r}(\boldsymbol{\varphi})\,(-\mathbf{e}_z),
  \label{eq:morph_fk}
\end{equation}
regularized by finite-difference body-relative visible paw velocities ($\sigma_{v,\mathrm{px}} = 60\text{ px/s}$) to retain fast swing strokes.

\subsection{Rigid-Body Balance, Contact DP, and Flight Segments}
\label{app:support_math}

\begin{table*}[!t]
  \centering
  \footnotesize
  \renewcommand{\arraystretch}{1.08}
  \caption{\textbf{Hyperparameters of Stages 3 and 4 (Contact \& Support, Limb Refinement).}}
  \label{tab:weights_sup_leg}
  \begin{tabularx}{\linewidth}{@{}lll>{\raggedright\arraybackslash}X@{}}
    \toprule
    \textbf{Module} & \textbf{Weights \& Knot Spacings} & \textbf{Scales \& Bounds} & \textbf{Role} \\
    \midrule
    Height Spline & $\delta = 0.20$, $w_{\mathrm{jerk}}=0.002$ & $w_{hv}=0.002$, $2$-pt Gauss & Continuous physical-time $c_z(t)$ \\
    Rigid-Body QP & $w_{\mathrm{phys}}=12$, $\mu=1.0$, $f_{\mathrm{cap}}=3.5\,Mg$ & $\epsilon=10^{-10}$ (QP), $w_{\mathrm{freg}}=10^{-4}$ (fit), pyramid cone & Clarabel check + feasible wrench coordinates \\
    Contact Viterbi & $w_{\mathrm{con}}=1$, $w_{\mathrm{kin}}=0.35$, $w_{\mathrm{sys}}=12$, switch $0.035$ & $\sigma_z=0.05L$, $\sigma_v=0.20\sqrt{gL}$ & Discrete $16$-mode segment search \\
    Pose Prior & $w_{\mathrm{VAE}}=0.08$, $w_{\mathrm{far}}=0.20$ & $32$-frame window, $4\text{ px}$ deadzone & Frozen VAE swing prior + occlusion gate \\
    \midrule
    Limb Chart & $\Delta t = 0.15\text{ s}$, $40\text{ Hz}$ span grid & Deadzone $\delta_{\mathrm{dz}}=4\text{ px}$, hind $\sigma=-1$ & Warm starts + lateral chart refinement \\
    Limb Terms & $w_{\mathrm{img}}=1$, $\lambda_v=0.01$, $\lambda_a=0.1$ & $\lambda_{\mathrm{syn}}=0.2$, fore $\sigma \in \{-1,+1\}$ & Native mid-joint fit + hind synergy \\
    Limb Swivel & $\lambda_{\psi,\mathrm{vel}}=0.1$, $\lambda_{\psi,\mathrm{acc}}=0.1$ & $\lambda_{\psi,\mathrm{rest}}=0.2$, soft limit $1.2\text{ rad}$ (weight $2.0$) & Smooth leg plane \& lateral axis stability \\
    \bottomrule
  \end{tabularx}
\end{table*}

Given trunk mass $M$, diagonal body inertia $I_b$, world angular momentum $\mathbf{h} = \mathbf{R}_b I_b \mathbf{R}_b\T \boldsymbol{\omega}$, normalized lever arms $\tilde{\mathbf{r}}_{t,i} = (\mathbf{r}_{t,i} - \mathbf{c}_t)/L$, and normalized contact wrenches $\boldsymbol{\xi}_i = (\mathbf{F}_i, \mathbf{M}_i) = (\mathbf{f}_i/Mg, \boldsymbol{\tau}_i/MgL)$, \cref{eq:wrench_qp} evaluates full linear and rotational residuals for each binary stance mask $\mathbf{s} \in \{0,1\}^4$:
\begin{equation}
  \begin{aligned}
    E_{\mathrm{bal}}(t,\mathbf{s}) =&\; \min_{\substack{\boldsymbol{\xi}_i \in \mathcal{K}_i \\ \boldsymbol{\xi}_i = 0\,(s_i=0)}} \Bigg( \epsilon \|\boldsymbol{\xi}\|_2^2 \\
    &\;+ \left\| \sum_{i : s_i=1}
    \begin{bmatrix} \mathbf{I}_3 & \mathbf{0} \\ [\tilde{\mathbf{r}}_{t,i}]_\times & \mathbf{I}_3 \end{bmatrix} \boldsymbol{\xi}_i -
    \begin{bmatrix} \ddot{\mathbf{c}}_t/g + \mathbf{e}_z \\ \dot{\mathbf{h}}_t/(MgL) \end{bmatrix} \right\|_2^2 \Bigg).
  \end{aligned}
  \label{eq:wrench_qp_full}
\end{equation}
In each contact patch frame (half-sizes $X,Y$, pyramid friction $\bar{\mu}=\mu/\sqrt{2}$), convex cone $\mathcal{K}_i$ enforces $\|F_i\|_2 \le 3.5$ and the $17$-row rectangular wrench cone:
\begin{equation}
  F_z \ge 0,\quad |F_x|,|F_y| \le \bar{\mu} F_z,\quad |M_x| \le Y F_z,\quad |M_y| \le X F_z,
  \label{eq:cwc_cone}
\end{equation}
with exact coupled yaw-moment limits $M_z^{\min} \le M_z \le M_z^{\max}$:
\begin{equation}
  \begin{aligned}
    M_z^{\min} &= -\bar{\mu}(X+Y)F_z + |Y F_x - \bar{\mu} M_x| + |X F_y - \bar{\mu} M_y|, \\
    M_z^{\max} &= +\bar{\mu}(X+Y)F_z - |Y F_x + \bar{\mu} M_x| - |X F_y + \bar{\mu} M_y|.
  \end{aligned}
  \label{eq:cwc_yaw}
\end{equation}

Trunk height is parameterized as a bounded $C^2$ cubic B-spline with knots at contact-cell boundaries ($\delta = 0.20$),
\begin{equation}
  c_z(t) = L \sum_{k} (a^0_k + \delta\tanh r_k) B_k(t),
  \label{eq:height_spline}
\end{equation}
whose analytical second derivative $\ddot{c}_z(t)$ integrates vertical force equilibrium within each cubic cell via 2-point Gauss--Legendre quadrature.

Segment-Viterbi contact selection scores each stance mask $\mathbf{s} \in \{0,1\}^4$ using four marginal predicted probabilities $\widehat{s}_{t,i}$ and Froude-normalized foot grounding:
\begin{equation}
  \begin{aligned}
    \ell^{\mathrm{contact}}_{t,\mathbf{s}} &= -\frac{1}{4}\sum_{i=1}^4 \big[s_i\log\widehat{s}_{t,i} + (1-s_i)\log(1-\widehat{s}_{t,i})\big], \\
    \ell^{\mathrm{kin}}_{t,\mathbf{s}} &= \frac{1}{4}\sum_{i=1}^4 s_i\left[\left(\frac{r_{t,i,z}}{0.05L}\right)^2 + \frac{\|\dot{\mathbf{r}}_{t,i,xy}\|_2^2}{0.20^2 g L}\right],
  \end{aligned}
  \label{eq:emissions}
\end{equation}
paired with $E_{\mathrm{bal}}(t,\mathbf{s})$ and bounded-duration flight candidate intervals $I_{\mathrm{flt}}=\{a,\dots,b\}$. On each airborne candidate, overlapping $c_z(t)$ spline columns $\mathcal{I}$ solve a closed-form local KKT system using 2-point Gauss quadrature evaluations $(\mathbf{B}_Q,\mathbf{D}_Q,\mathbf{J}_Q)$ and local free-fall metric $\mathbf{H} = (\mathbf{B}_Q\T \mathbf{W}\mathbf{B}_Q)/\sigma_{\mathrm{rec}}^2 + 0.02\tau_0^2(\mathbf{D}_Q\T\mathbf{W}\mathbf{D}_Q)/\sigma_{\mathrm{rec}}^2 + 0.002\tau_0^6(\mathbf{J}_Q\T\mathbf{W}\mathbf{J}_Q)$ ($\tau_0 = \sqrt{L/g}$; distinct from continuous L-BFGS weight $w_{hv}=0.002$ in \cref{tab:weights_sup_leg}) subject to free-fall equality $\mathbf{A}\,\Delta\mathbf{r} = \mathbf{b}_{\mathrm{flt}}$ ($\mathbf{A} = L\,\ddot{\mathbf{B}}_Q[\mathcal{Q}_{\mathrm{flt}},\mathcal{I}]$, $\mathbf{b}_{\mathrm{flt}} = -g - \ddot{c}_{z,\mathrm{cur}}$):
\begin{equation}
  \Delta\mathbf{r}_{\mathcal{I}} = \mathbf{H}^{-1}\mathbf{A}\T \big(\mathbf{A}\mathbf{H}^{-1}\mathbf{A}\T\big)^{+}\mathbf{b}_{\mathrm{flt}},
  \label{eq:flight_kkt}
\end{equation}
rejecting proposals that exceed $10^{-5}\,\text{m/s}^2$ equality error, use more than $98\%$ of $\delta = 0.20$, or change the trunk height by more than $0.108L$. Continuous fitting subsequently softens vertical and rotational equilibrium against sampled poses and feasible wrenches.

Soft motion prior regularization over $32$-frame sliding windows (stride $16$, $45$ pose features $x_w$, $29$-D morphology $b$) jointly optimizes explicit pose variables and per-window latents $z_w$ via a weighted ($0.08$) feature, 19-point reconstruction, and latent penalty:
\begin{equation}
  \begin{aligned}
    E_N = \sum_w \Bigg[
      &\left\|\frac{x_w - D_\theta(z_w, b)}{\sigma}\right\|^2_{\mathrm{avg}}
      + 0.001\|z_w\|^2_{\mathrm{avg}} \\
      &+ \left\|\frac{P(x_w,b) - P(D_\theta(z_w,b),b)}{0.15}\right\|^2_{\mathrm{avg}}
    \Bigg].
  \end{aligned}
  \label{eq:vae_prior}
\end{equation}

\subsection{Coplanar Limb IK and Conic Clearance}
\label{app:limb_math}

Given endpoint chord $\mathbf{d} = F_i - H_i$, $d = \|\mathbf{d}\|_2$, $\mathbf{e} = \mathbf{d}/d$, continuous lateral axis $\mathbf{a} = (\mathbf{e} \times \mathbf{e}^{\mathrm{body}}_y)/\|\mathbf{e} \times \mathbf{e}^{\mathrm{body}}_y\|_2$, $\mathbf{v} = \mathbf{e} \times \mathbf{a}$, and outward plane direction $\mathbf{u}(\psi_i) = \cos\psi_i\,\mathbf{a} + \sin\psi_i\,\mathbf{v}$, triangle inequalities bound feasible span $b = b_{\min} + (b_{\max}-b_{\min})[10^{-4} + 0.9998\,\mathrm{sigmoid}(\eta_i)]$:
\begin{equation}
  b_{\min} = \max(|l_2 - l_3|, |d - l_1|),\quad
  b_{\max} = \min(l_2 + l_3, d + l_1).
  \label{eq:span_bounds}
\end{equation}
Two-triangle construction places intermediate joints exactly while keeping all segment lengths invariant:
\begin{equation}
  \begin{aligned}
    A_i &= H_i + x_1 \mathbf{e} + \sqrt{\max(l_1^2 - x_1^2, 0)}\,\mathbf{u}(\psi_i), \\
    B_i &= A_i + x_2 \mathbf{e}_2 + \sigma_i \sqrt{\max(l_2^2 - x_2^2, 0)}\,\mathbf{u}_2,
  \end{aligned}
  \label{eq:analytic_ik}
\end{equation}
where $x_1 = (l_1^2 + d^2 - b^2)/(2d)$, $x_2 = (l_2^2 + b^2 - l_3^2)/(2b)$, $\mathbf{e}_2 = (F_i - A_i)/b$, and $\mathbf{u}_2 = (\mathbf{e}\times\mathbf{u}(\psi_i))\times\mathbf{e}_2$, with $\sigma_i = -1$ fixed on hindlimbs and searched independently over $\{-1,+1\}$ on forelimbs via two warm body-forward fits before refitting cleanly on the lateral chart. When continuous PCHIP resampling yields stretched intermediate chords, minimal fixed-height horizontal clamping applies:
\begin{equation}
  \mathbf{F}^{\mathrm{corr}}_{i,xy} = \mathbf{H}_{i,xy} + \min\!\left(1,\, \frac{r_{xy}}{\|\mathbf{F}_{i,xy} - \mathbf{H}_{i,xy}\|_2}\right)(\mathbf{F}_{i,xy} - \mathbf{H}_{i,xy}),
  \label{eq:foot_reach_proj}
\end{equation}
with $r_{xy} = \sqrt{\max((l_1+l_2+l_3)^2 - \Delta z^2, 0)}$, while impossible vertical gaps error explicitly.

\subsection{Jump Refinement and Physics Simulation}
\label{app:sim}

\paragraph{Time Scale of the Leaping Deer.}
The leap comes from a training video (``Our Ultimate Deer Hunting Compilation'' by Backwoods Life, YouTube video \texttt{-zJJJLn70V0}, from $16{:}58$) that is slowed down by an unknown constant factor.
We use a factor of $4.7$, for which the image path of the trunk in flight matches free fall at a nominal leg length of $0.8\text{ m}$.
Ballistic flight is therefore an assumption here and not a result.
The video repeats each image four times, which suggests a factor of $4.0$ if the camera recorded at $30\text{ fps}$; all times would then be $18\%$ longer.

\paragraph{Jump Refinement.}
The corpus fit treats this clip as real time. It shows no flight, and its lowest paw stays below $0.15\text{ m}$.
Correcting the time scale alone restores the flight, with the lowest paw at $0.52\text{ m}$, but leaves a false contact in the middle.
Three further settings, which the corpus fits do not use, remove this contact and raise the trunk peak by $5\text{ cm}$ to $1.03\text{ m}$, with the lowest paw at $0.48\text{ m}$.
The solver searches for flight phases of up to $0.8\text{ s}$ instead of $0.45\text{ s}$.
It repeats the camera and skeleton fit with the trunk height during flight measured from the shoulders and pelvis against the tracked background.
It also favors constant horizontal velocity during flight, which shifts the path of the leaping deer by at most $6.6\text{ cm}$.
None of these settings prescribes a jump height or a contact schedule.
The landing is not fully recovered: the video shows both front feet on the ground, but the contact search lets only the left one carry weight.

\paragraph{Simulated Body and Controller.}
The body has a rigid trunk, a neck, a head, and four legs with three segments and a spherical foot each.
Each of its $14$ joints has two motors with perpendicular axes, and we draw the norm of the two torques.
The mass is $450\ell^3$ in kilograms for a fitted leg length $\ell$ in meters ($206\text{ kg}$ for the leaping deer, whose fitted legs average $0.77\text{ m}$), a generic rule and not an estimate of the animal.
The leg motors of the leaping deer are limited to between $592$ and $1091\text{ N\,m}$, and at least one motor is at its limit during most of push-off and landing.
The floor is flat and rigid with a friction coefficient of $1$. Every body part can touch it, but body parts do not collide with each other.
A run starts from the first pose and velocity of the tracked motion, which we smooth with a $24\text{ ms}$ Gaussian.
Every $33\text{ ms}$ the controller simulates three rounds of $48$ candidate motions over the next $0.27\text{ s}$ and applies the best one.

\paragraph{Repeated Runs of the Leap.}
Without the reward for paw height the trunk peaks equally high ($0.91\text{ m}$), but the lowest paw reaches $0.28\text{ m}$ instead of $0.46\text{ m}$ and the horizontal error grows to $14.5\text{ cm}$.
Seven more runs with other random seeds lift the lowest paw to between $0.45$ and $0.48\text{ m}$.
Their landing loads ($33\text{ ms}$ means) range from $3.1$ to $8.9$ body weights, against $5.8$ in the run shown.
In two of them a foreleg briefly hits the ground, with up to $3.3$ body weights.

\paragraph{Unseen Wildlife Clips.}
\Cref{tab:physics_clips} lists the $30$ tracked clips. Four of them are shown in \cref{fig:physics_strips}.
We picked $19$ of the clips by hand for visible motion.
The other $11$ follow a rule that we fixed before simulating them: at least $2.5\ell$ of travel, an available source video, a large and visible animal, no use in another figure, and at most three clips per species.
Each clip was simulated once, and no run was left out because of its result.
The controller tracks the network's motion and receives its predicted contacts. The metric size of the animal and the camera rotations come from the offline fit of the same clip.
The horizontal error reaches $10\text{ cm}$ in four clips: the two runs in which other body parts touch the ground, a running horse, and a tiger whose front feet are off the ground for most of the recovered motion.

\begin{table}[!t]
  \centering\footnotesize
  \caption{\textbf{Tracking the network's motions on unseen wildlife clips.} One row per clip. Path is the length of the simulated path in leg lengths $\ell$. Errors are RMS over the run against the tracked motion. The last column is the share of time in which a body part other than a foot touches the ground.}
  \label{tab:physics_clips}
  \setlength{\tabcolsep}{2.5pt}
  \begin{tabular*}{\columnwidth}{@{\extracolsep{\fill}}lrrrrrrr@{}}
    \toprule
    & \textbf{Time} & \textbf{Path} & \textbf{Horiz.} & \textbf{Vert.} & \textbf{Trunk} & \textbf{Joints} & \textbf{Other} \\
    \textbf{Species} & (s) & ($\ell$) & (cm) & (cm) & ($^\circ$) & ($^\circ$) & \textbf{contact} \\
    \midrule
    Bear & 11.0 & 7.0 & 1.5 & 1.2 & 1.2 & 2.3 & -- \\
    Boar & 4.6 & 4.6 & 0.7 & 0.6 & 0.9 & 2.4 & -- \\
    Cougar & 3.2 & 3.1 & 1.2 & 1.1 & 1.0 & 2.2 & -- \\
    Cow & 10.0 & 5.8 & 1.9 & 1.7 & 1.6 & 2.4 & -- \\
    Deer & 6.7 & 3.1 & 3.0 & 1.0 & 1.3 & 2.8 & -- \\
    & 4.6 & 2.9 & 5.2 & 1.1 & 1.5 & 3.5 & -- \\
    & 9.4 & 4.8 & 2.8 & 1.5 & 1.4 & 2.3 & -- \\
    & 14.6 & 7.8 & 1.8 & 1.3 & 0.8 & 1.9 & -- \\
    Goat & 9.8 & 5.2 & 2.0 & 1.0 & 1.3 & 2.5 & -- \\
    & 2.8 & 4.2 & 1.0 & 1.6 & 1.1 & 2.5 & -- \\
    Hippo & 11.4 & 3.1 & 3.8 & 1.1 & 2.5 & 3.1 & -- \\
    Horse & 3.2 & 9.6 & 2.8 & 2.3 & 2.4 & 3.7 & -- \\
    & 9.7 & 2.4 & 18.4 & 4.1 & 17.4 & 6.0 & 6\% \\
    & 4.4 & 13.7 & 9.7 & 3.0 & 4.7 & 5.6 & -- \\
    & 17.6 & 20.5 & 4.1 & 1.8 & 1.6 & 3.2 & -- \\
    & 4.2 & 11.4 & 7.1 & 2.6 & 2.7 & 4.5 & -- \\
    & 3.2 & 12.5 & 32.9 & 6.7 & 10.0 & 7.0 & -- \\
    & 2.1 & 7.9 & 3.0 & 2.3 & 3.7 & 4.5 & -- \\
    & 5.6 & 16.5 & 8.3 & 3.5 & 2.2 & 4.5 & -- \\
    Moose & 5.4 & 6.6 & 4.0 & 1.6 & 1.2 & 2.7 & -- \\
    Rhino & 9.7 & 4.1 & 16.2 & 2.5 & 12.5 & 5.0 & 3\% \\
    Tiger & 6.5 & 4.4 & 1.7 & 1.2 & 1.3 & 2.3 & -- \\
    & 7.0 & 8.3 & 1.5 & 1.1 & 1.2 & 2.5 & -- \\
    & 3.3 & 2.8 & 1.9 & 1.3 & 1.5 & 2.1 & -- \\
    & 8.3 & 2.8 & 10.5 & 9.1 & 14.0 & 7.4 & -- \\
    Wolf & 2.3 & 6.1 & 1.6 & 1.3 & 2.5 & 4.7 & -- \\
    & 13.9 & 19.5 & 4.1 & 2.3 & 2.4 & 3.5 & -- \\
    & 13.7 & 16.9 & 1.2 & 0.8 & 1.1 & 2.5 & -- \\
    Zebra & 6.7 & 5.8 & 7.1 & 2.1 & 1.3 & 3.5 & -- \\
    & 5.9 & 5.7 & 2.7 & 1.7 & 0.9 & 2.0 & -- \\
    \midrule
    Median & 6.6 & 5.8 & 2.9 & 1.6 & 1.5 & 3.0 & \\
    \bottomrule
  \end{tabular*}
\end{table}

\paragraph{Paired Tracking Protocol.}
\label{app:paired}
\Cref{tab:physics_tracking} uses one conversion for all methods, fixed before the first simulation.
Each motion is scaled to the nominal leg length of its species, so the three bodies of a clip share leg length, mass, and motor limits. Bone lengths are clip medians of the motion itself, and the trunk pose is the best rigid fit to withers, pelvis, shoulders, and hips.
Each motion receives one constant height shift that puts its lowest foot on the floor in the median frame. The controller derives the support from the height and speed of the paws, with the same rule for all.
A run stops if the trunk falls below $0.42$ leg lengths, tips over, or leaves the tracked path.
Compared with Kirin, PhysFauna has $14$ percentage points more clean runs ($95\%$ interval $[7, 25]$, resampling source videos), and its errors are lower by $0.037$ leg lengths ($[0.026, 0.052]$) and $2.7^\circ$ ($[2.2, 3.7]$).
For PhysFauna (Offline) only the trunk error is clearly lower than for Kirin.
Of the $15$ failing runs of Kirin, $13$ touch the floor with the head. Leveling its floor with a plane through its own paws repairs five runs and breaks two.
The first training run of our network gives the same result ($96$ clean runs). We also tested one shared body, another random seed, another floor rule, and stronger smoothing on $19$ randomly drawn clips. PhysFauna always has $19$ clean runs, Kirin $17$ or $18$, and PhysFauna (Offline) $13$ to $15$ (main setting: $19$, $17$, and $15$).
All errors are measured against the tracked motion itself. The test shows whether a motion can be carried out, not whether it matches the animal.

\paragraph{Drawing.}
We draw our reconstructions, and those of Kirin, with one clay body that is scaled to the recovered skeleton.
The body is only for display and is not estimated.
Where a leg segment lies inside it, we extend the drawn leg sideways to the body surface, and no joint is moved. Paws predicted slightly below the floor are drawn on it.
The robot shells of the simulated animals are also only drawings.
Their force arrows are $33\text{ ms}$ means of the ground forces in the plane of travel.
When the leaping deer lands, they leave out a sideways force of $3.1$ body weights on its right front foot. In \cref{fig:physics_strips} no such force exceeds $0.14$ body weights.
The torque discs are $33\text{ ms}$ means as well. They reach full red at $1200\text{ N\,m}$, and in \cref{fig:physics_strips} at half of body weight times leg length.
One body weight is drawn as $0.2$ leg lengths in \cref{fig:teaser}, $0.22$ in \cref{fig:deer_leap}, and $0.45$ in \cref{fig:physics_strips}.

\section{Diagnostic Metrics and Ablation Screens}
\label{app:diagnostics}

\begin{table*}[!t]
  \centering
  \footnotesize
  \renewcommand{\arraystretch}{0.96}
  \caption{\textbf{Per-Species Progression Results.} Medians on the $83$-clip, $8$-species cohort (2D error in px$\downarrow$, slip in $L$/video-s$\downarrow$).}
  \label{tab:app_species8}
  \begin{tabularx}{\linewidth}{@{}l c *{3}{>{\centering\arraybackslash}X} *{3}{>{\centering\arraybackslash}X}@{}}
    \toprule
    & & \multicolumn{3}{c}{\textbf{2D Reprojection Error (px $\downarrow$)}} & \multicolumn{3}{c}{\textbf{Stance Horiz.\ Slip ($L$/video-s $\downarrow$)}} \\
    \cmidrule(lr){3-5} \cmidrule(lr){6-8}
    \textbf{Species} & \textbf{Clips} & Camera & Pose & Proportions & Camera & Pose & Proportions \\
    \midrule
    Cat & 12 & 14.64 & 8.31 & \textbf{7.60} & 0.224 & 0.072 & \textbf{0.058} \\
    Dog & 10 & 11.87 & 7.51 & \textbf{6.45} & 0.121 & 0.059 & \textbf{0.058} \\
    Deer & 15 & 9.29 & 6.57 & \textbf{5.81} & 0.090 & \textbf{0.047} & \textbf{0.047} \\
    Horse & 15 & 10.45 & 5.46 & \textbf{5.07} & 0.146 & \textbf{0.081} & \textbf{0.081} \\
    Elephant & 6 & 19.04 & 15.27 & \textbf{10.91} & 0.092 & 0.069 & \textbf{0.065} \\
    Cougar & 9 & 7.88 & 5.06 & \textbf{4.40} & 0.097 & 0.042 & \textbf{0.039} \\
    Bear & 8 & 12.26 & 8.39 & \textbf{6.81} & 0.101 & 0.060 & \textbf{0.059} \\
    Rabbit & 8 & 12.12 & 8.33 & \textbf{7.20} & 0.074 & \textbf{0.045} & \textbf{0.045} \\
    \midrule
    \textbf{All (Cohort Median)} & \textbf{83} & 11.08 & 7.10 & \textbf{6.23} & 0.116 & 0.060 & \textbf{0.057} \\
    \bottomrule
  \end{tabularx}
\end{table*}

Corpus screening scores full fits along five consistency axes via $s(x; a, b) = 100\,\mathrm{clip}((b-x)/(b-a),\, 0,\, 1)$:
\begin{itemize}
  \item \textbf{2D Alignment ($I$):} $e_{2\mathrm{D}}/S_{\mathrm{px}}$ normalized by $S_{\mathrm{px}}$, the median diagonal of the box between the 10th and 90th percentile of the visible keypoints ($a=0.02$, $b=0.15$).
  \item \textbf{Temporal Continuity ($T$):} single-frame angular spikes ($>25^\circ$) and intervals $>90^\circ/100\text{ ms}$ ($a=0.005$, $b=0.08$).
  \item \textbf{Paw-Motion Retention ($E$):} $1.2\text{ s}$ windows with excursion $> \max(6\text{ px}, 0.03S_{\mathrm{px}})$, combining log-amplitude ($a=\ln 1.25$, $b=\ln 3$) and correlation error ($1-\rho$; $a=0.20$, $b=1.0$).
  \item \textbf{Grounding Consistency ($G$):} stance slip $v_{\mathrm{slip}}/\sqrt{gL}$ ($0.40$), mean foot elevation ($0.25$), max penetration ($0.20$), and single-frame contact flips ($0.15$).
  \item \textbf{Reduced Dynamics Balance ($D$):} Clarabel optimal force and moment residual RMS ($a=0.05$, $b=0.50$).
\end{itemize}
Clips without enough visible paw motion have no such score. Training treats it as $0$, which gives their contact labels a very small weight. All completed offline fits are retained for score-weighted distillation without a hard cutoff. For diagnostic auditing, a \emph{stable-foot mid-joint jump} flags adjacent native frames ($\Delta t < 0.151\text{ s}$) where hip-relative foot displacement stays $<0.03L/0.1\text{ s}$ while a middle joint jumps $>0.15L/0.1\text{ s}$.

In our $99$-clip and $21$-clip ablation suites (see \cref{tab:ablations}), \emph{relative quality screens} check non-degradation versus the archived full baseline across image reprojection, support slip, independently solved Clarabel wrench residuals, limb angular speeds, and zero added stable-foot mid-joint jumps. A clip passes if its 2D error grows by at most $1$ px, its slip by at most $0.02\,L/\text{s}$ or $15\%$, its balance residual by at most $0.005$ or $15\%$ (the larger value counts), and its limb turning speed by at most $15\%$. For Stage~1, the body and camera paths must stay within $0.1L$ and their rotations within $5^\circ$ of the full solver. \emph{Strict middle-joint closeness} specifically excludes unchanged trunk/head/foot DOFs and requires middle-joint local P95 displacement $\le 0.05L$ alongside visible mid-joint reprojection P95 worsening $\le 1\text{ px}$ at the video frames. The $21$ clips were used to develop the limb refinement, and the other $78$ had been viewed before. $50$ of the $99$ clips were drawn from fits that clear our quality checks. On the $99$ clips the repeated run covers Stages 3 and 4, on the $21$ clips all four stages.

\section{Extended Results}
\label{app:extended_results}

\begin{figure}[!t]
  \centering
  \includegraphics[width=\columnwidth]{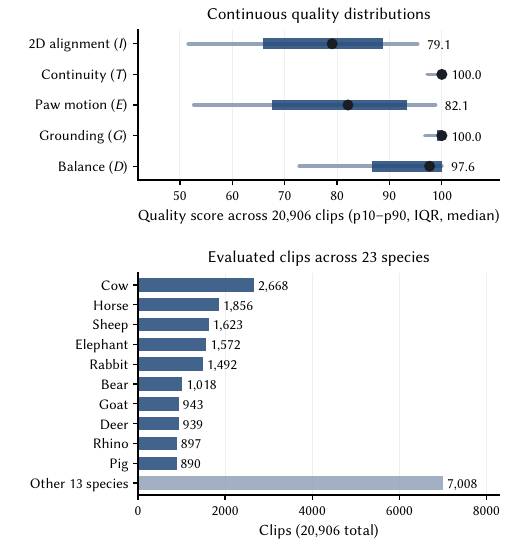}
  \caption{\textbf{Corpus quality distributions and species coverage.} Top: continuous five-axis quality distributions (p10--p90, IQR, and median across $20{,}906$ evaluated clips; $17{,}510$ for paw motion). Bottom: evaluated clip volume across $23$ species.}
  \Description{Top: ranges and medians of five quality scores over 20,906 clips. Bottom: horizontal bars with the number of clips for the ten most frequent species and for the other thirteen together.}
  \label{fig:reach_scan}
\end{figure}

\begin{table}[!t]
  \centering
  \footnotesize
  \caption{\textbf{Sequential Step Progression of PhysFauna (Offline).} Medians across the $83$-clip ($8$-species) progression set. Acc.\ is the RMS acceleration of the feet relative to the trunk. Slip and acceleration use video time. The second and third rows are two separate fits from the first, with fixed and with free bone lengths. $^*$On the contacts before Stage~3, some of which Stage~3 releases. On its own contacts the slip is $0.030$.}
  \label{tab:progression}
  \begin{tabularx}{\linewidth}{@{}l>{\raggedleft\arraybackslash}X>{\raggedleft\arraybackslash}X>{\raggedleft\arraybackslash}X@{}}
    \toprule
    \textbf{Step} & \textbf{2D (px)}$\downarrow$ & \textbf{Slip ($L$/s)}$\downarrow$ & \textbf{Acc.\ ($L/\text{s}^2$)}$\downarrow$ \\
    \midrule
    Camera \& Travel & 11.08 & 0.116 & -- \\
    Articulated Pose & 7.10 & 0.060 & -- \\
    Shared Proportions & \textbf{6.23} & \textbf{0.057} & 5.00 \\
    Contact \& Support & 7.63 & 0.110$^*$ & \textbf{4.15} \\
    \bottomrule
  \end{tabularx}
\end{table}

\Cref{tab:progression,tab:streamlined_99} give per-stage results for $83$ clips and invariant checks for $99$ clips. \Cref{tab:app_species8} lists complete per-species camera and morphology metrics across the $83$-clip progression cohort (releasing trunk tilt splines raises median trunk pitch rate RMS from $7.57$ to $13.51\text{ deg/s}$ on $76/83$ clips and roll RMS from $12.29$ to $21.07\text{ deg/s}$ on $70/83$ clips before Stage~3 stabilizes them). \Cref{fig:reach_scan,tab:app_species23} report the $23$-species quality distributions and full catalog coverage.

\begin{table}[!t]
  \centering
  \footnotesize
  \caption{\textbf{Full-Pipeline Evaluation on 99 Multi-Species Clips (23 Species).} Coplanar refinement removes all discrete mid-joint jumps while preserving upstream support and bone-length invariants.}
  \label{tab:streamlined_99}
  \begin{tabularx}{\linewidth}{@{}>{\raggedright\arraybackslash}X r@{}}
    \toprule
    \textbf{Metric} & \textbf{Measured Value} \\
    \midrule
    Stable-Foot Mid-Joint Jumps (Before $\rightarrow$ After) $\downarrow$ & $136 \rightarrow \mathbf{0}$ \\
    Upstream Invariants Preserved (Body/Cam/Foot/Wrench) & $\mathbf{99/99}$ \\
    Max Constant Bone-Length Error (m) $\downarrow$ & $2.22 \times 10^{-15}$ \\
    Median 2D Reprojection Error (px) $\downarrow$ & $7.67$ \\
    Median Stance Contact Speed ($L$/s) $\downarrow$ & $0.021$ \\
    Median SRB Wrench Residual RMS $\downarrow$ & $0.057$ \\
    Max Continuous Inter-Frame Reach Clamping ($L$) & $0.0726$ \\
    Median Leg Refinement Runtime (CPU) & $\mathbf{1.35\text{ s/clip}}$ \\
    \bottomrule
  \end{tabularx}
\end{table}

\paragraph{Dataset coverage.} \Cref{tab:app_species23} accounts for the full catalog, including unavailable footage and early camera failures.

\begin{table}[!t]
  \centering
  \footnotesize
  \renewcommand{\arraystretch}{0.90}
  \caption{\textbf{Complete AiM3D processing ledger.} Of $29{,}979$ catalog entries, $20{,}906$ completed offline reconstruction (High-Conf.\ indicates clips scoring above $90$ on all checks except 2D alignment), $1{,}603$ failed early camera fitting (Err.), and the source videos of $7{,}470$ could not be downloaded or decoded (Unav.).}
  \label{tab:app_species23}
  \begin{tabular*}{\columnwidth}{@{\extracolsep{\fill}} l r r r r @{}}
    \toprule
    \textbf{Species} & \textbf{Fit} & \textbf{High-Conf.} & \textbf{Err.} & \textbf{Unav.} \\
    \midrule
    Bear & 1,018 & 165 & 98 & 369 \\
    Boar & 449 & 75 & 31 & 170 \\
    Cat & 794 & 44 & 77 & 274 \\
    Cougar & 205 & 63 & 41 & 99 \\
    Cow & 2,668 & 618 & 104 & 833 \\
    Deer & 939 & 264 & 66 & 318 \\
    Dog & 628 & 53 & 57 & 254 \\
    Elephant & 1,572 & 207 & 87 & 507 \\
    Fox & 628 & 114 & 69 & 212 \\
    Goat & 943 & 174 & 72 & 248 \\
    Hippo & 708 & 74 & 60 & 306 \\
    Horse & 1,856 & 462 & 245 & 633 \\
    Leopard & 356 & 79 & 44 & 216 \\
    Moose & 735 & 125 & 40 & 236 \\
    Panther & 42 & 3 & 15 & 35 \\
    Pig & 890 & 177 & 59 & 298 \\
    Rabbit & 1,492 & 88 & 112 & 402 \\
    Raccoon & 863 & 42 & 38 & 312 \\
    Rhino & 897 & 166 & 53 & 473 \\
    Sheep & 1,623 & 213 & 32 & 355 \\
    Tiger & 369 & 90 & 42 & 237 \\
    Wolf & 836 & 147 & 117 & 376 \\
    Zebra & 395 & 109 & 44 & 307 \\
    \midrule
    \textbf{Total} & \textbf{20,906} & \textbf{3,552} & \textbf{1,603} & \textbf{7,470} \\
    \bottomrule
  \end{tabular*}
\end{table}
\subsection{Comparison Protocols and Sensitivity}
\label{app:comparisons}

\paragraph{Image alignment.}
At $640\!\times\!360$ we form a common box around available tracked landmarks on wild clips or projected reference landmarks on PFERD~\cite{li2024poses}, the horse motion capture dataset, with a $28$-pixel margin. This supplies localization even when the animal is partly occluded. We preserve timestamps and left/right order. Wildlife residuals use the cached confidence gate $g>0.2$, retaining $1{,}165$ of $1{,}180$ routine and $379$ of $384$ challenging foot observations. All four endpoints count on PFERD. The two image regressors receive one frame. PhysFauna processes temporal detections, camera intrinsics and rotation estimates. Its wild gallery uses cached intrinsics. All six columns in \cref{fig:neural_comparison,fig:hard_cases} share one isotropic zoom per row. We map Kirin's original coordinates $(x,y,z)$ to $(x,-z,y)$ in our initial world frame. We match median spine lengths once per clip, translate the withers--pelvis midpoint to ours at each frame and project through our estimated camera. We fit no rotations. Kirin predicts no ground, so we draw its floor at its lowest paw in the shown frame. This display removes differences in global travel and affects no scores. \Cref{tab:multi_method_gallery} reports full per-method 2D foot projection residuals against the cached tracks; note that AniMer and 3D-Fauna take only RGB images, whereas 4D-Fauna and PhysFauna share identical ViTPose-H tracks. On the rearing horse, the horse-specific 4DEquine~\cite{lyu20264dequine} reaches $6.68\text{ px}$ after per-clip optimization versus $7.74\text{ px}$ for PhysFauna.

\begin{table}[!t]
  \centering\footnotesize
  \caption{\textbf{2D foot projection error on wildlife clips.} Median over clips of each clip's median distance between the four projected feet and the cached 2D tracks, for the four routine and two challenging clips in \cref{fig:neural_comparison,fig:hard_cases} ($391$ frames). ViTPose-H shows the 2D detector input.}
  \label{tab:multi_method_gallery}
  \begin{tabular*}{\columnwidth}{@{\extracolsep{\fill}}lrr@{}}
    \toprule
    \textbf{Method} & \textbf{Routine} (px)$\downarrow$ & \textbf{Challenging} (px)$\downarrow$ \\
    \midrule
    AniMer~\cite{lyu2025animer} & 20.96 & 25.51 \\
    3D-Fauna~\cite{li2024fauna} & 17.66 & 28.02 \\
    4D-Fauna~\cite{zhao2025aim} & 8.80 & 15.00 \\
    \textbf{PhysFauna} & \textbf{5.23} & \textbf{7.87} \\
    \midrule
    ViTPose-H (2D input) & 1.84 & 3.13 \\
    \bottomrule
  \end{tabular*}
\end{table}

\paragraph{Native mesh predictions.}
We use AniMer's RGB evaluation loader and invert its crop affine after projection. The network retains the central $192$ of $256$ input columns. We measure both SMAL joint centers $(10,14,20,24)$ and surface landmarks $(3,4,5,6)$ of its 26-point output. For 3D-Fauna and 4D-Fauna we use the same square crop, $1.15$ times the longer side of the box, with gray padding. Each method retains its native projection matrix. The distal ends of inferred bones $(8,17,11,14)$ are proxies assigned by canonical quadrant. They lack guaranteed anatomical correspondence. We convert the camera axes to right, down, forward. In \cref{fig:neural_comparison,fig:hard_cases} we render the predicted meshes and overlay each method's own skeleton in 2D using the same camera as its mesh. We follow AniMer's SMAL joint tree and the $20$ posed bones of each Fauna baseline. We draw occluded limbs as well. Some deformation bones project beyond the silhouette. We retain their endpoints and evaluate silhouettes on the meshes alone.

\paragraph{Video mesh fitting.}
For 4D-Fauna~\cite{zhao2025aim} and for 4DEquine~\cite{lyu20264dequine}, that is, its network AniMoFormer followed by per-clip post-optimization (PO), we prompt SAM2.1~\cite{ravi2025sam2} with each shared box independently. We keep all masks, including occlusions and segmentation errors. We fit 4D-Fauna separately to each clip for $25$ epochs using eight-frame windows and the same ViTPose-H detections as PhysFauna. We restore the keypoint weight of $50$ specified by the released script, which the pinned configuration loader otherwise sets to zero.

We evaluate 4DEquine's motion branch on horses. AniMoFormer predicts VAREN parameters from $16$ frames. The released PO code runs $75$ Adam steps on pose, global orientation, shape, tail scale and camera, emphasizing ViTPose++~\cite{xu2024vitposepp} keypoints. It then updates only shape and tail scale for $100$ steps, emphasizing silhouette agreement. We follow this code schedule (revision \texttt{746c1f4}). The paper's supplement describes two $100$-step AdamW stages. The initial predictor includes muscle deformation and the refiner omits it. We use VAREN joints $(10,15,20,25)$. Replacing them with surface markers $(9,10,15,16)$ gives $102.8$ and $110.2$~mm on renders before and after PO, respectively.

\paragraph{Foot configuration.}
We order endpoints left fore, right fore, left hind, right hind. Reference hSMAL indices are $(8,13,22,27)$ and our indices are $(7,10,13,16)$, all zero-based. Given the matrices $P,G$ of predicted and reference foot positions after per-frame centering, we use
\[
  s=\max\!\left(0,\frac{\langle P,G\rangle_F}{\lVert P\rVert_F^2}\right)
\]
over a whole window. This fitted scale uses the reference. We report the mean point error of $sP$ and the median pixel error of native projections before fitting. Each camera mode contributes six windows. The $18$ windows sample different intervals across nine takes. We resample takes jointly $20{,}000$ times for foot configuration and $10{,}000$ times for sequence metrics, reporting percentile limits. Paired effects use the median of within-take differences. Neither frames nor camera windows are treated as independent animals.

\paragraph{Sensitivity to inputs.}
On the rendered benchmark, $456$ of $3{,}583$ in-image reference foot centers fall outside AniMer's retained input. Widening the supplied square to keep the entire box inside the retained region includes all $3{,}583$, yet joint error increases from $228.1$ to $251.7$ mm. The released demo preprocessing gives $270.2$ mm. Restricting the evaluation crop to the $442$ frames containing all four reference feet, with scales held fixed, gives $210.7$ mm for AniMer joints, $369.4$ mm for 3D-Fauna and $73.6$ mm for PhysFauna with supplied calibration. A fixed global left/right swap gives $411.8$, $441.2$ and $430.1$ mm on the full set, respectively. We retain the original ordering. Replacing supplied intrinsics and body size by nominal values (a focal length of $640$ instead of $680$ pixels, unit body size) changes our KLT error by a paired $1.6$ mm ($95\%$ interval $[-2.2,5.4]$). Replacing the optical-flow rotations by one fixed level camera for all frames (level input), with learned rotation correction, gives $68.7$ mm under the same nominal assumptions, so on these renders the estimated rotations do not lower the foot error.

\paragraph{Silhouettes without joint correspondences.}
We rasterize the predicted meshes and reference hSMAL surface at $640\!\times\!360$ in the original image plane. We take the median silhouette intersection over union over frames, then windows within a take, then takes. On renders, AniMer scores $0.581$ ($0.566$ with padding), 3D-Fauna $0.557$ and 4D-Fauna $0.745$. PO increases AniMoFormer's score from $0.738$ to $0.832$ and improves overlap on all nine takes. PhysFauna predicts a skeleton, so we omit it from this surface comparison.

\paragraph{Real camera diagnostic.}
We use three synchronized cameras to observe five disjoint windows from one real PFERD take. This take was in our training set, so these views test sensitivity to imaging conditions on a seen motion. The landmark noise of travel-aware training was also fitted to the detections in these views. We use existing windows selected for visibility and travel, process each view independently and aggregate over cameras before windows. The $900$ view-frames use fitted hSMAL reference poses. All $3{,}600$ projected foot centers lie inside AniMer's retained input. As reported in \cref{tab:real_views}, relative 3D errors are larger than on the renders for all systems. AniMoFormer before PO yields $203.2$~mm versus $186.4$~mm for PhysFauna. PO lowers its image error to $2.52$ pixels while its 3D error rises to $255.8$~mm. Identity, motion and image formation change together.

\begin{table}[!t]
\centering\footnotesize
\caption{\textbf{Real PFERD views.} The same box and foot metrics as in \cref{tab:external_gt}. The camera calibration is used to project the reference. Our network uses the image width as focal length and KLT per view.}
\label{tab:real_views}
\begin{tabular*}{\columnwidth}{@{\extracolsep{\fill}}lrr@{}}
\toprule
Method & Image (px) & Relative 3D (mm) \\
\midrule
AniMer, joint centers & 10.12 & 447.1 \\
AniMer, surface landmarks & 13.18 & 459.3 \\
3D-Fauna, distal bone ends & 16.52 & 558.5 \\
4D-Fauna, bone ends & 12.47 & 484.9 \\
AniMoFormer w/o PO & 7.17 & 203.2 \\
AniMoFormer + PO & 2.52 & 255.8 \\
ViTPose-H input & 2.00 & --- \\
\textbf{PhysFauna} & 3.64 & 186.4 \\
\bottomrule
\end{tabular*}
\end{table}

\paragraph{Why we separate travel.}
For a world point $\mathbf{x}_t$, camera rotation $\mathbf{R}_{c,t}$ and translation $\mathbf{t}_t$ (optical center $-\mathbf{R}_{c,t}\T\mathbf{t}_t$), the camera point is $\mathbf{R}_{c,t}\mathbf{x}_t + \mathbf{t}_t$. Applying $\mathbf{R}_{c,t}\T$ alone leaves $\mathbf{x}_t + \mathbf{R}_{c,t}\T\mathbf{t}_t$. In a control using the exact projected poses and known rotations, omitting camera translations in a lifting routine gives median relative horizontal endpoint error $0.782$ across $18$ windows. Restoring the translations reduces this to $0.0002$. This is a test of coordinate conversion. We therefore exclude methods that report only camera-relative geometry from the travel comparison.

\paragraph{Horse sequences.}
In the $18$ rendered videos, the camera follows the horse at a distance of $5.0$ to $5.9\text{ m}$. It circles the horse by $14^\circ$ or by $43^\circ$, or swings back and forth within $18^\circ$, with six clips each. We reproduce the $384$-pixel square crops used by PhysPony on the $18$ rendered videos from the stored $1.5\times$ expanded, temporally smoothed mask boxes. In $25$ of the $900$ frames, Mask R-CNN finds no horse, and the box falls back to the projected reference landmarks. We retain these frames. With the last detected box instead, the median path error of PhysFauna changes from $0.23$ to $0.24\text{ m}$ and its PA-17 stays at $52.3\text{ mm}$. Our detector uses the central two thirds as its localization prior. The full-frame condition undoes the crop transforms and uses focal length $640$ pixels. The crop-only condition retains detections in the square, resized to $360$ pixels and centered on a $640\!\times\!360$ canvas with focal length $360$ pixels. Both use KLT rotations and unit body size. The hSMAL parameters exported by PhysPony reproduce its 17 evaluation points to within $2\times10^{-6}$ m. PA uses a proper rotation, translation and uniform scale. For travel we measure the horizontal distance $d$ between first and last trunk midpoints in each reconstruction's own median spine lengths. We report $|d-d_\mathrm{ref}|/\max(d_\mathrm{ref},0.25)$. This scalar is insensitive to path shape and direction.

\paragraph{PhysPony simulation protocol.}
We use the released PhysPony tracker (revision \texttt{0eed3654}) with the source frame rate for each clip. Its kinematic stage, PhysPony (kinematic), supplies all $2{,}692$ samples across $18$ renders, $15$ real PFERD views and five wildlife clips. The tracker operates at $30$~Hz. For a source sample $k$ at rate $f$, its state index is $\mathrm{round}(30k/f)-1$ because the first state follows the first control interval. We map $k=0$ to state zero for scoring (the two real-video rollouts leave it out) and omit it from the reference check. Across all $42$ exported rollouts, root-relative disagreement between the tracker reference and the zero-shape kinematic reconstruction stays below $0.5$~mm. We stop scoring at the last available source sample and compare all methods on that same prefix.

On the five recorded windows in \cref{tab:real_views}, we repeat the shared Mask R-CNN localization protocol of \cref{sec:eval_ext} with full-frame KLT for PhysFauna. Over all $900$ view-frames, PA-17 is $168.3$~mm for PhysPony (kinematic) and $112.5$~mm for PhysFauna. Relative travel errors are $0.736$ and $0.214$, respectively. We take the median across cameras within each window, then across windows. This comparison uses 17 landmarks and self-localized crops, whereas \cref{tab:real_views} evaluates foot positions with reference boxes.

\begin{table}[t]
\centering\footnotesize
\caption{\textbf{PhysPony tracking on matched prefixes.} Four-digit numbers are PFERD takes of the test horse (ID2), and angles give the camera motion of the render. Coverage counts source samples before the rollout ends. The last two rows leave out the first sample. PA-17 (mm) compares the simulated rollout, initial kinematic estimate, and PhysFauna on exactly those same samples.}
\label{tab:pony_rollouts}
\begin{tabular*}{\columnwidth}{@{\extracolsep{\fill}}llrrr@{}}
\toprule
Tracker and input & Coverage & Sim. & Kinematic & PhysFauna \\
\midrule
Pretrained, renders & $220/900$ & 150.5 & 90.9 & 51.5 \\
Pretrained, real views & $210/900$ & 201.0 & 165.2 & 123.0 \\
\midrule
Adapted, render 0005 ($14^\circ$) & $49/50$ & 99.8 & 54.0 & 51.4 \\
Adapted, render 0006 ($43^\circ$) & $49/50$ & 129.0 & 88.5 & 72.7 \\
Adapted, render 0007 ($18^\circ$) & $11/50$ & 287.4 & 244.7 & 113.8 \\
\midrule
Adapted, real video 0006 & $22/149$ & 112.7 & 72.3 & 62.8 \\
Adapted, real video 0013 & $4/149$ & 209.9 & 167.8 & 169.5 \\
\bottomrule
\end{tabular*}
\end{table}

\paragraph{Rollout outcomes.}
On the five wildlife clips, the pretrained tracker returns $71$ of $892$ samples and never reaches the last source sample. Sample coverage alone cannot identify a fall. Four of five initial per-clip adaptation runs reached $400{,}949{,}248$ samples each, taking $8.1$ hours per clip (median on one NVIDIA A10G). Three are the renders in \cref{tab:pony_rollouts}; environment success flags are positive for the first two and negative for the third. The fourth, a rearing horse in the wild shown in \cref{fig:physpony_compare}, produced $20/48$ samples and an unsuccessful rollout. A second wildlife job stopped with a CUDA error after $131{,}072$ samples and is excluded.

We additionally ran the official per-clip adaptation on two $5$-second ($150$-frame, $30$~fps) real held-out PFERD ID2 sequences using the same revision (\texttt{0eed3654}) and full $400{,}949{,}248$-sample budget ($8.4$ and $8.9$ hours on one NVIDIA A10G). Both rollouts ended early: take~0006 (camera~23348, frames $[300,450)$) survived $23/150$ frames ($0.733$~s), and take~0013 (camera~23416, frames $[200,350)$) survived $5/150$ frames ($0.133$~s). During training, the official curriculum tightened the pose termination distance from $5.0$ to $0.5$, and late episode lengths fell from roughly $37$ to $9.7$ steps on take~0006 and from $8$ to $3.0$ steps on take~0013. Mask~R-CNN fell back to placeholder boxes on $14$ frames of take~0006 and $9$ frames of take~0013; on take~0013 those fallbacks concentrate at the start (frames $0$--$4$ and $6$--$9$), overlapping its termination window. Whether ID2 appears in PhysPony's pretraining set is unknown (the released pretraining configs list only ID4 clips, with no official held-out manifest). Because the simulated rows in \cref{tab:pony_rollouts} cover only the opening $0.733$~s and $0.133$~s, we also report full $149$-pair PA-17 against the fitted hSMAL references: PhysFauna reaches $67.0$~mm versus $81.0$~mm for PhysPony's initial kinematic stage on take~0006 (relative travel error $0.312$ vs.\ $0.129$), and $89.7$~mm versus $91.4$~mm on take~0013 (relative travel error $0.315$ vs.\ $1.471$).

\paragraph{Kirin release coordinates.}
We use original 35-slot trajectories, remove the duplicate root and map $(x,y,z)$ to $(z,x,y)$ following the release renderer. The processed 34-slot release omits the last sample of each sequence. In the rearing example, a single rigid fit from the original to the processed coordinates rotates the up axis by $88.95^\circ$ with a per-coordinate RMS residual of $6.7\times10^{-6}$ in archive units. A display assuming identical up axes would place this horse on its side. Across $533$ pairs, $24$ such angles exceed $45^\circ$ and $14$ clips have point RMS residuals above $10^{-3}$. These diagnostic fits do not enter scoring or display.

\paragraph{Pairing and camera inputs.}
The available pairs include $145$ of the $253$ clips passing our offline screen and $388$ others. We lack local counterparts for the remaining $667$ test clips. We match archived frame identifiers at $10$ Hz, omit the final frame for comparison to the processed release and exclude differences crossing the $52$ time gaps. On the common windows, original and processed Kirin give the same aggregate 3D descriptors to the precision of \cref{tab:wild_152}. Restoring the final frames ($31{,}475$ total) gives minimum speeds of $0.199$, $0.011$ and $0.082\,\ell/\mathrm{s}$ for original Kirin, PhysFauna (Offline) and PhysFauna with level input, respectively.

The $533$-clip network tests use cached smoothed tracks, gates and intrinsics. Offline bundle adjustment supplies the privileged rotation condition. For a second set of $145$ clips ($44$ sources, $32$ clips shared with the screened set), we can verify the mapping to clean source frames and recompute KLT. This changes only the input rotations, with learned correction enabled. The median paired speed change against original Kirin is $-0.105\,\ell/\mathrm{s}$ ($95\%$ interval $[-0.155,-0.075]$), taking the median within source and resampling sources $2{,}000$ times. The analogous acceleration interval is $[-1.17,-0.16]$ using each method's own leg length, but $[-0.85,0.17]$ using the same Kirin divisor. We draw no accuracy conclusion from acceleration.

\paragraph{Selection and contact masks.}
The screened $145$ clips have much higher minimum paw speed in Kirin ($0.327$) than the other $388$ ($0.146$). Separately, an evaluation mask requiring contact probability at least $0.5$ on both adjacent frames yields median 3D paw speeds of $0.311$ for Kirin, $0.042$ for PhysFauna (Offline) and $0.132\,\ell/\mathrm{s}$ for PhysFauna with level input across the $533$ clips. PhysFauna (Offline) uses this same evidence in fitting, so the mask cannot independently evaluate contact accuracy.

\paragraph{Supervision conversion.}
In \cref{tab:source_ablation} the converted teacher uses processed Kirin poses. We align clip yaw to the offline estimate, estimate the floor from the second percentile of foot height, normalize by median spine length, construct compatible landmarks and solve camera translation against shared tracks. We derive contact targets from height below $0.09S$ and horizontal speed below $0.45S/\mathrm{s}$. Offline uses its own stance labels. All rows of \cref{tab:source_ablation,tab:neural_bench} share the training recipe of the full model ($50$ epochs of $16{,}000$ windows, speed balancing, fitted landmark noise on the mocap windows, camera augmentation, last epoch) except for the change that the row names. The network without tilt correction lacks the correction head and the camera perturbation. The network with the strict filter keeps the mocap windows. It and the rows \emph{Kirin labels only}, \emph{Our labels only}, and \emph{Mocap + Kirin labels} weight all clips equally. Each row is trained twice with different random seeds.

The 3D error and contact F1 are means over the eleven takes and over five draws of a synthetic side-view camera and of $2\text{ px}$ landmark noise, on the first $128$ frames of each take. The wild metric is the median per-clip image residual on input landmarks with gate above $0.1$, using the supplied camera rotations after the tilt correction of the network. A paw counts as supporting if the network labels it as planted or if it moves slower than $0.3\,\ell/\mathrm{s}$, where $\ell$ is the median distance from the withers or pelvis point to the paw along the joints of the leg. This is about $1.2$ times the leg length of \cref{tab:wild_152}, which starts at the shoulder or hip joint. The share of planted paws near the ground in \cref{sec:eval_wild} and the paw drift in \cref{sec:limitations} use the same $\ell$. A supporting paw floats if it is more than $0.05\,\ell$ above the median height of the supporting paws of its clip. This ignores constant height offsets such as that of the converted Kirin clips. Measured from the floor of each network, the shares of \emph{Mocap + Kirin labels} and \emph{Mocap + our labels, equal weights} are $16.9\%$ and $1.5\%$ instead of $6.2\%$ and $1.4\%$. An animal travels if its offline fit moves more than two spine lengths at over $0.5$ spine lengths per second. In the other clips a slow paw may simply be held up. Over all $1{,}200$ clips, the shares are closer together, and \emph{Mocap + Kirin labels} has the lowest one: $4.9\%$, against $6.5\%$ and $5.9\%$ for uniform and weighted offline labels and $5.6\%$ for PhysFauna. On the $253$ screened clips, the order of these four rows remains ($3.5\%$, $2.4\%$, $2.3\%$, and $1.3\%$), but Mocap only drops to $1.8\%$ and comes second.

\paragraph{Runtime and applications.}
Given tracks and camera cues, the network takes $3.4$ ms per clip (median over the $253$ screened test clips on an NVIDIA RTX 5070 Ti). Separately, a timing run over $26$ wildlife clips from nine species measured $66.1$ ms per frame ($15.1$ frames/s): $8.4$ ms for detection, $53.5$ ms for pose estimation, $3.4$ ms for KLT and $0.09$ ms for the network, including its windowing. All values are medians over clips, so the parts do not add up exactly. Reading the video is not included. SMAL retargeting on tiger and cow gives spine-normalized leg RMSE of $0.056$ and $0.057\,S$, respectively, and median stance slip of about $0.07$ and $0.04\,S/\mathrm{s}$.

\subsection{Offline Solver Against Ground Truth}
\label{app:offline_gt}

\begin{table}[!t]
  \centering\footnotesize
  \caption{\textbf{Offline stages against ground truth.} Medians over the takes of the rendered horse videos that the solver finishes: $13$ of $18$ with the original ground and $12$ of $18$ with a textured ground, not the same ones. Path error is in meters, PA-17 and PA-12 are in millimeters, and 2D is the distance to the detected landmarks in pixels. The last row is the network on the same videos.}
  \label{tab:offline_gt}
  \setlength{\tabcolsep}{2pt}
  \begin{tabular*}{\columnwidth}{@{\extracolsep{\fill}}lrrrrrrrr@{}}
    \toprule
    & \multicolumn{4}{c}{\textbf{Original ground}} & \multicolumn{4}{c}{\textbf{Textured ground}} \\
    \cmidrule(lr){2-5}\cmidrule(l){6-9}
    \textbf{Result} & \textbf{Path} & \textbf{PA-17} & \textbf{PA-12} & \textbf{2D} & \textbf{Path} & \textbf{PA-17} & \textbf{PA-12} & \textbf{2D} \\
    \midrule
    Initialization & 1.44 & 109.5 & 74.4 & 26.34 & 1.31 & 155.4 & 78.0 & 38.36 \\
    Stage 1 & 0.89 & 129.9 & 88.3 & 7.70 & 0.82 & 160.3 & 81.3 & 6.76 \\
    Stage 2 & 1.05 & 132.5 & 120.8 & \textbf{4.48} & 0.72 & 116.9 & 95.3 & \textbf{3.71} \\
    Stage 3 & 1.05 & 126.9 & 117.4 & 6.03 & 0.72 & 111.1 & 87.7 & 5.55 \\
    PhysFauna (Offline) & 1.05 & 125.7 & 121.0 & 7.53 & 0.72 & 106.6 & 88.3 & 6.78 \\
    \midrule
    \textbf{PhysFauna} & \textbf{0.23} & \textbf{49.4} & \textbf{44.8} & 7.40 & \textbf{0.41} & \textbf{55.5} & \textbf{45.5} & 7.52 \\
    \bottomrule
  \end{tabular*}
\end{table}

We run the offline solver on the $18$ rendered videos with the settings of the wildlife corpus and the landmarks that the network receives. It stops during initialization on five of them. On each of the other $13$, the network has the lower path error and the lower PA-17 (\cref{tab:offline_gt}). The six takes that no learned part of the solver has seen give the same result (path $0.91$ against $0.20\text{ m}$, PA-17 $118$ against $50\text{ mm}$). In return, paws that the solver labels as planted hardly move ($0.02$ against $0.21\text{ m/s}$).

One reason is the ground of these renders, a checker of $2.5\text{ cm}$. Only $4\%$ of the background track steps follow its true motion, so the solver cannot separate the camera from the animal. After seeing these errors, we rendered the videos again with a textured ground and no other change, and $96\%$ of the steps follow. On the nine videos that finish in both versions, the path error of the solver falls from $0.69$ to $0.36\text{ m}$ and its PA-17 from $145$ to $88\text{ mm}$, while the network hardly changes ($0.18$ and $0.17\text{ m}$, $51$ and $52\text{ mm}$).
The textured ground does not prevent the solver from stopping, which it now does on six videos. With a simpler initialization that we made because of these stops (a reference camera that does not turn and the median of three estimates of the vertical), all $18$ videos finish. The path error is then $1.02\text{ m}$ on the original and $0.33\text{ m}$ on the textured ground, but PA-17 is about $100\text{ mm}$ on both.

The other reason is depth. Stage~2 follows the landmarks most closely, but it turns their errors into wrong depth and raises PA-12 on every take. On the textured videos, PA-17 falls from $107$ to $80\text{ mm}$ if the solver starts from the true motion, and to $55\text{ mm}$ if it also receives exact landmarks.
These renders are also harder than most wildlife clips, because the ground moves by about $15$ pixels per frame, against $2$ in a sample of $83$ clips.

\subsection{Loop Closure}
\label{app:loop}

\begin{figure}[!t]
  \centering
  \includegraphics[width=\columnwidth]{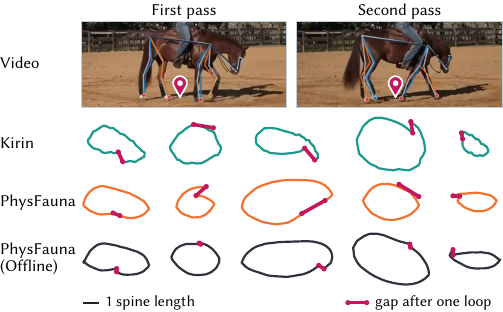}
  \caption{\textbf{Coming back to the same place.} Top: a ridden horse passes the same place twice (pin). Bottom: the paths recovered between the two passes, seen from above, for all five such loops in our screened unseen clips. The photos belong to the first one. Each path is drawn in its own spine length. Without drift, the red gap would vanish. Lines on the horse show the 2D landmarks (gray) and our projected offline fit (colored).}
  \Description{Two video frames of a ridden horse at the same place, and below them five closed paths each for Kirin, PhysFauna, and PhysFauna (Offline). The gaps are smallest for PhysFauna (Offline).}
  \label{fig:loop}
\end{figure}

\Cref{fig:loop} shows all five returns to an earlier place that we find in the screened unseen clips.
A return counts if the two frames are at least $4\text{ s}$ apart, the animal was at least one body height away in between, and the ground point below its trunk comes back to within $12\%$ (sideways) and $3\%$ (in height) of the body height.
All five come from one video, whose camera stands in one place and pans and zooms.
Between the passes, the horse walks $10$ to $17$ spine lengths in $12$ to $16\text{ s}$.
The gap is $0.13$ to $0.41$ spine lengths for PhysFauna (Offline), $0.40$ to $1.31$ for Kirin, and $0.44$ to $1.73$ for PhysFauna. Kirin's values are for its processed release; the original files give a median of $0.93$ instead of $0.76$.
The network has a smaller gap than Kirin in two loops, and in one of them with the other training run.
A small gap does not mean that the shape is right. In seven long clips of this video, all methods shorten the path along the viewing direction to about half of its true extent (medians $0.43$ to $0.55$).
A likely cause is the focal length. Our estimate is $0.41$ to $0.51$ times the value that we obtain from the background with a purely rotating camera.

\subsection{Gait Measurements}
\label{app:gait}

Of the $20{,}906$ offline fits, $2{,}002$ travel more than two spine lengths at over $0.5$ spine lengths per second.
We keep the $1{,}080$ of them with at least three footfalls on three or more feet and with stride times whose standard deviation is below $35\%$ of their median.
Speed is the horizontal path of the root over the length of the clip, in spine lengths per second, and the duty factor is the mean over all strides.
The correlation with speed is significant in $13$ of the $19$ species with at least ten clips after Holm correction.
Stride length relative to trunk height, which does not depend on the playback speed of the video, gives a weaker trend ($-0.48$).
We interpret trends rather than absolute values. A contact rule based on paw speed (below $35\%$ of body speed or $0.15$ spine lengths per second) gives duty factors about $0.17$ lower on the same strides, but the same trend ($-0.76$).
$56$ of the clips repeat a shot of another clip, and leaving out these repeats does not change the correlation.
The contact prior was trained on dogs and horses and could carry part of the rule over to other species. As a check without it, we measure in side views the share of time in which a foot moves backward relative to the trunk in the 2D tracks alone. In the $385$ such clips with strides of at least $1\text{ s}$ (for shorter ones, sampling and smoothing at $10\text{ Hz}$ lower this share), it also falls with speed ($-0.43$, against $-0.52$ for our contacts in the same clips).

\subsection{Ablation Details}
\label{app:ablation}

In \cref{tab:neural_bench}, a supporting paw floats if it is more than $5\%$ of the leg length above the ground level of its clip. The two training runs behind each row differ by at most $0.004\,S$, $0.32\text{ px}$, $0.7$ points, and $17\text{ mm}$.

\paragraph{Supervision Sources.}
\Cref{tab:source_ablation} lists all supervision sources on a fixed pool of $8{,}276$ wildlife clips, for which Kirin's motion is available, and the full corpus.
Kirin 3D labels are a weak teacher even next to motion capture.
Weighting each clip by its reconstruction quality changes these four measures only slightly, both on the pool and on the full corpus. Over all $1{,}200$ unseen clips, which include poorly tracked ones, it lowers the share of floating paws from $6.5\%$ to $5.9\%$ on the pool and from $6.3\%$ to $5.6\%$ on the full corpus.
Scaling the mixture to the full corpus of $17{,}807$ clips gives the lowest 2D errors on wildlife, with and without weights, while the 3D error on the mocap takes stays as low as with motion capture alone.

\begin{table}[!t]
  \centering\footnotesize
  \caption{\textbf{Supervision sources for the same student network.} Body-local 3D error in spine units $S$ and contact F1 on eleven held-out mocap takes, 2D error on $253$ screened unseen wildlife clips, and the share of supporting paws that float more than $5\%$ of the leg length above the ground level of the clip, on the $153$ unseen clips in which the animal travels (\cref{app:comparisons}). Every row is the mean of two training runs, which differ by at most $0.003\,S$, $0.05$, $0.35\text{ px}$, and $0.8$ points.}
  \label{tab:source_ablation}
  \setlength{\tabcolsep}{2.5pt}
  \begin{tabular*}{\columnwidth}{@{\extracolsep{\fill}}lrrrr@{}}
    \toprule
    \textbf{Supervision} & \textbf{3D} ($S$)$\downarrow$ & \textbf{F1}$\uparrow$ & \textbf{2D} (px)$\downarrow$ & \textbf{Float} (\%)$\downarrow$ \\
    \midrule
    Mocap only & 0.045 & 0.862 & 8.39 & 3.9 \\
    Kirin labels only & 0.209 & 0.425 & 9.80 & 7.3 \\
    Our labels only & 0.110 & 0.816 & 6.19 & 2.0 \\
    \midrule
    Mocap + Kirin labels & 0.046 & 0.858 & 9.41 & 6.2 \\
    Mocap + our labels, equal weights & 0.044 & 0.865 & 6.10 & 1.4 \\
    Mocap + our labels, weighted & \textbf{0.043} & 0.859 & 6.02 & 1.3 \\
    \midrule
    All clips, equal weights & 0.044 & \textbf{0.873} & \textbf{5.85} & \textbf{1.1} \\
    \textbf{PhysFauna (full corpus)} & \textbf{0.043} & 0.860 & 5.92 & \textbf{1.1} \\
    \bottomrule
  \end{tabular*}
\end{table}

\paragraph{Offline Stages.}
\Cref{tab:ablations} gives the checks behind \cref{sec:eval_offline}.
Running Stage~1 as one optimization instead of two keeps the 2D and background errors, but the body or camera path shifts by more than $0.1L$ in $10$ of $21$ clips.
In one of the $14$ clips that fail when proportions and support are solved together, a foot cannot be reached.
Skipping Stage~3 leaves a larger balance residual in $17$ of $21$ clips, and in $12$ the feet slip more on the contacts that each run assumes.
In Stage~4, testing only one forelimb bend direction, without warm starts, gives a different middle-joint pose in $8$ of $21$ clips, and the 2D error becomes clearly worse in one of them.

\begin{table}[!t]
  \centering
  \footnotesize
  \caption{\textbf{Offline stage-locking ablations.} Each check compares a variant with the full solver on the same clip, on sets of $99$ and $21$ clips.}
  \label{tab:ablations}
  \begin{tabularx}{\columnwidth}{@{}>{\raggedright\arraybackslash}p{.36\columnwidth} l >{\raggedright\arraybackslash}X@{}}
    \toprule
    \textbf{Variant} & \textbf{Clips} & \textbf{Diagnostic Pass Rate} \\
    \midrule
    w/o Camera limb adj. & 21 & 2D error within $1$ px: $1/21$ \\
    Stage~1 in one run & 21 & Path within $0.1L$: $11/21$ \\
    Stages~2 and 3 in one run & 99 & Overall $85/99$; $1$ reach failure \\
    Fixed initial contacts & 21 & Balance fails $16/21$ \\
    w/o Stage~3 & 21 & Balance fails $17/21$; slip on own contacts $12/21$ \\
    w/o Soft VAE prior & 99 & Overall $51/99$; smooth.\ $54/99$ \\
    Single forelimb branch & 21 & Middle joints within $0.05L$: $13/21$ \\
    Full solver, run again & 99 / 21 & Passes $99/99$ ($21/21$); middle joints $98/99$ ($20/21$) \\
    \bottomrule
  \end{tabularx}
\end{table}

\paragraph{Long Videos.}
\Cref{tab:long_video} compares one pass over a whole clip with independent inference on its chunks.
Both runs use the camera rotations solved on the whole clip, so the test covers only the network.

\begin{table}[!t]
  \centering\footnotesize
  \caption{\textbf{Single-pass versus split inference on long test clips.} Medians across $119$ unseen clips spanning $19$ species and $204$ cut boundaries, each divided into $2$--$5$ independent chunks. Travel error is relative to the full-run travel, or to $0.25S$ if the animal travels less than that.}
  \label{tab:long_video}
  \begin{tabular*}{\columnwidth}{@{\extracolsep{\fill}}lrr@{}}
    \toprule
    \textbf{Metric} & \textbf{Full} & \textbf{Split} \\
    \midrule
    2D reprojection error (px)$\downarrow$ & 7.01 & \textbf{6.74} \\
    Cut-boundary pose jump ($S$/step)$\downarrow$ & \textbf{0.0047} & 0.0358 \\
    Cut-boundary speed jump ($S$/s)$\downarrow$ & \textbf{0.016} & 0.025 \\
    Cut-boundary yaw jump (deg)$\downarrow$ & \textbf{0.32} & 2.77 \\
    \midrule
    Bone-length diff.\ (\%)$\downarrow$ & \multicolumn{2}{r}{1.72} \\
    Body-local 3D pose diff.\ ($S$)$\downarrow$ & \multicolumn{2}{r}{0.0111} \\
    Foot contact agreement (\%)$\uparrow$ & \multicolumn{2}{r}{99.1} \\
    Relative travel endpoint error (\%)$\downarrow$ & \multicolumn{2}{r}{4.4} \\
    \bottomrule
  \end{tabular*}
\end{table}

\section{Feed-Forward Neural Implementation Details}
\label{app:neural_details}

\paragraph{Observation Encoding, Kinematics, and Camera Recovery.}

At each frame $t$, camera intrinsics $\mathbf{K}$ map detected $17$-point 2D landmarks $\mathbf{u}_{t,j}$ into normalized camera rays $\boldsymbol{\rho}_{t,j} = ((u_{t,j}-c_x)/f_x, (v_{t,j}-c_y)/f_y)$ ($34$-D), paired with RMS-scaled 2D coordinates centered on the visibility-weighted landmark mean ($34$-D), finite-difference ray velocities ($34$-D), per-joint validity gates $g_{t,j} \in [0,1]$ ($17$-D), that center, the log scale, and the mean gate ($4$-D), and $10$ camera terms: world-up in camera coordinates $\mathbf{R}_{c,t}\mathbf{e}_z$, camera angular velocity, horizontal yaw increment $(\cos\Delta\psi_t, \sin\Delta\psi_t)$, normalized log focal length, and log playback rate ($133$-D total). Clip-constant morphology $\mathbf{m}\in\R^{23}$ stores spine-normalized local positions for withers, pelvis, symmetric fore/hind hip anchors, eight bone lengths, and head-frame eye offsets; combined with $14$ unit bone directions via differentiable FK, bone lengths stay fixed to $\le 10^{-7}S$. Trunk horizontal travel blends the predicted trunk-frame velocity, rotated into the world by $\mathbf{R}_{b,t}$, with stance-foot odometry ($\alpha=0.65$ when consecutive stance probability exceeds $0.45$), and camera translation $\mathbf{t}_t$ follows per frame by visibility-weighted linear least squares.

\paragraph{Splits, Weighting, and Architecture Budgets.}
We split the wildlife clips by source video into $17{,}807$ training clips ($4{,}301$ videos), $1{,}718$ validation clips ($381$ videos), and $1{,}381$ test clips ($391$ videos). After training, we compared the 2D tracks and, where the video was available, the image features of all test clips with those of the training and validation clips, and found repeated footage. Four test videos repeat several shots of a training video in the same order, so we leave out all their $150$ clips. We also leave out $31$ single clips that share a shot with a training or validation video. The network is tested on the remaining $1{,}200$ clips from $377$ videos. At least $35$ of them repeat footage of another test clip. Leaving these out changes no 2D error in \cref{tab:neural_bench,tab:source_ablation} by more than $0.1$ px. Of the $1{,}200$ clips, $253$ from $22$ species score above $90$ on temporal continuity, paw-motion retention, grounding, and balance; the 2D alignment score is not used for this selection. We add $54$ training, $13$ validation, and $11$ held-out test mocap takes ($10\text{ Hz}$, each training take resampled at three time offsets). Nine of the $377$ test videos were picked by hand as showcase examples before training; all others were drawn at random within each species. Each clip's five diagnostic scores $(I,T,E,G,D)$ and weighted 2D error $e_{2\mathrm{D}}$ (px) set the factorized loss weights in \cref{eq:factorized_loss}:
\begin{equation*}
  \begin{aligned}
    w_{\mathrm{img}} &= \mathrm{clip}\!\left(\tfrac{I-45}{45},\,0.05,\,1\right),\quad
    w_{\mathrm{px}} = \exp\!\left(-\tfrac{\max(0,e_{2\mathrm{D}}-4)}{5.5}\right),\\
    w_{\mathrm{pose}} &= \max(0.04, w_{\mathrm{img}}^2 w_{\mathrm{px}}),\quad
    w_{\mathrm{con}} = \max\!\big(0.04,\; \tilde{G}\,\tilde{E}\big),\\
    w_{\mathrm{dyn}} &= \max\!\big(0.04,\; \tilde{D}\,\tilde{T}\big),\quad
    w_{\mathrm{morph}} = \max\!\big(0.05,\; w_{\mathrm{pose}}(0.2 + 0.8\,\tilde{T})\big),\\
    \tilde{G} &= \mathrm{clip}\!\left(\tfrac{G-65}{35}, 0.05, 1\right),\quad
    \tilde{E} = \mathrm{clip}\!\left(\tfrac{E-40}{55}, 0.05, 1\right),\\
    \tilde{D} &= \mathrm{clip}\!\left(\tfrac{D-45}{55}, 0.05, 1\right),\quad
    \tilde{T} = \mathrm{clip}\!\left(\tfrac{T-75}{25}, 0.05, 1\right).
  \end{aligned}
\end{equation*}

Synthetic mocap cameras sample lateral ($35\%$), head-on $\pm 35^\circ$ ($35\%$), rear ($15\%$), and orbiting ($15\%$) views with landmark noise, joint dropout, and $50\%$ mirror flips. Our Pre-LN Transformer ($8$ layers, $d=384$, $8$ heads, $14.80\text{M}$ params, $64$-frame Hann windows) trains with $L_1$ losses on morphology, joints, trunk orientation, velocity, and height, and with cosine limb-direction, contact BCE, smooth $L_1$ ray and camera-space trunk position, gravity-direction, stance-height, and smoothness losses. The Flow Matching model pairs a $4$-layer encoder with an $8$-layer AdaLN-Zero DiT ($29.58\text{M}$ params) over $[\mathbf{m};\mathbf{x}_{1:T}]$ along OT paths ($\text{EMA}=0.999$, $15\%$ CFG dropout, one or two legs masked for $8$--$24$ frames in $25\%$ of the windows). For online robustness, $85\%$ of windows inject synthetic KLT errors (constant pitch and roll offsets plus rotation drift), $50\%$ jitter focal length ($\sigma=0.12$), $15\%$ drop camera inputs, and a zero-initialized global head predicts residual horizon pitch and roll.

\paragraph{Travel-Aware Training.}
Speed balancing repeats each wildlife clip one to five times according to its median trunk speed, with bin edges at $0.3$, $1$, $2$ and $3\,S/\mathrm{s}$.
Mocap windows are drawn from the same speed bins with a probability proportional to the bin size raised to the power $0.3$.
In $80\%$ of the mocap windows, each landmark receives a constant offset and first-order autoregressive noise.
Their spreads (robust estimates that ignore outliers) and lag-one correlations, which range from $0.39$ for paws to $0.90$ for the head, are measured on ViTPose detections of the $900$ real view-frames in \cref{tab:real_views}, which come from one training take, and a random factor between $0.5$ and $1.25$ scales the noise of each window.
Each leg also receives an outlier of one to five frames with probability $0.35$, and half of these lock onto the opposite leg.
The remaining windows use independent Gaussian noise of $2.5$ px. Reprojection targets stay clean.
All networks in this paper that use this recipe train for $50$ epochs of $16{,}000$ windows, and we keep the last epoch.

\Cref{tab:travel} compares this recipe with standard training.
With standard training, recovered paths above $2.5\text{ m/s}$ are about a quarter too short.
Replacing detected landmarks with ground-truth projections closes roughly half of this gap, and changing the weight of stance-foot odometry has almost no effect.
Only $1\%$ of the wildlife training frames exceed two spine lengths per second.
We also tried to anchor travel to static background tracks. This helps when the true camera is given, but estimated cameras made paths worse on validation videos, so we do not use it.

\begin{table}[!t]
  \centering\footnotesize
  \caption{\textbf{Training for travel.} Eighteen rendered test videos of one held-out horse. ATE is the horizontal root error after scaling to the true spine length and rigid alignment (median over nine takes). Fast columns are medians over the $9$ clips above $2.5\text{ m/s}$, and path ratio is recovered over true path length. Rows with two values are two training seeds. Wild 2D is the median over all $1{,}200$ unseen wildlife clips.}
  \label{tab:travel}
  \setlength{\tabcolsep}{2.5pt}
  \begin{tabular*}{\columnwidth}{@{\extracolsep{\fill}}lrrrr@{}}
    \toprule
    \textbf{Training} & \textbf{ATE} (m)$\downarrow$ & \textbf{Fast ATE} (m)$\downarrow$ & \textbf{Fast ratio} & \textbf{Wild 2D} (px)$\downarrow$ \\
    \midrule
    Standard & 0.46 / 0.46 & 1.00 / 1.07 & 0.77 / 0.75 & 7.08 / 7.11 \\
    Travel-aware & \textbf{0.31} / \textbf{0.23} & \textbf{0.76} / \textbf{0.73} & \textbf{0.86} / \textbf{0.86} & 7.10 / 7.09 \\
    \bottomrule
  \end{tabular*}
\end{table}

\begin{table}[!t]
  \centering
  \footnotesize
  \setlength{\tabcolsep}{2.2pt}
  \caption{\textbf{Per-family 2D errors and camera-noise sensitivity (px $\downarrow$).} Evaluates the $253$ screened unseen clips across morphological families (top) and synthetic rotation drift $\sigma$ (bottom). Motion capture covers only dogs and horses. All species occur in the wildlife training videos, but none of the test videos do. All columns use the median over landmarks. The Flow model was trained without travel-aware training and without camera augmentation.}
  \label{tab:app_groups_noise}
  \begin{tabular}{@{}l r r r r@{}}
    \toprule
    \textbf{Subset / $\sigma$} & \textbf{Mocap-only} & \textbf{Offline} & \textbf{PhysFauna} & \textbf{Flow ($K{=}4$)} \\
    \midrule
    Dog/Horse ($62$) & $7.28$ & $\mathbf{5.11}$ & $5.37$ & $5.20$ \\
    Ungulates ($89$) & $8.63$ & $\mathbf{5.59}$ & $6.23$ & $6.03$ \\
    Carnivores ($38$) & $10.31$ & $\mathbf{5.52}$ & $5.80$ & $6.48$ \\
    Large \& Compact ($64$) & $9.97$ & $\mathbf{6.46}$ & $6.52$ & $6.59$ \\
    \midrule
    $\sigma = 0^\circ$ / $2^\circ$ & -- & $5.52$ / -- & $5.89$ / $6.04$ & $5.96$ / $6.04$ \\
    $\sigma = 5^\circ$ / $10^\circ$ & -- & -- & $6.37$ / $7.37$ & $6.22$ / $6.95$ \\
    \bottomrule
  \end{tabular}
\end{table}

\paragraph{Cross-Species Groups and Camera-Noise Details.}
\Cref{tab:app_groups_noise} compiles median 2D errors across the four animal families ($253$ unseen test clips) and under injected RMS rotation drift $\sigma$ from $0^\circ$ to $10^\circ$ (corresponding mocap side MPJPE shifts across $\sigma$ from $0.0433$ to $0.0445\,S$ for regression and $0.0448$ to $0.0492\,S$ for Flow Matching).

\begin{figure}[!t]
  \centering
  \includegraphics[width=\columnwidth]{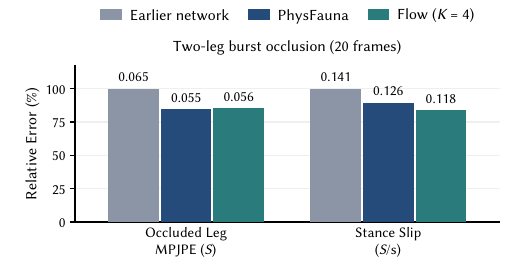}
  \caption{\textbf{Sustained occlusion.} Occluded-leg MPJPE and stance slip when two legs are hidden for $20$ frames in head-on views of $11$ held-out mocap takes, relative to an earlier regression network without travel-aware training or camera augmentation. Only the Flow Matching model saw such occlusions in training.}
  \Description{Bar chart of occluded-leg error and stance slip for an earlier regression network, PhysFauna, and four-sample Flow Matching under a 20-frame occlusion of two legs.}
  \label{fig:app_flow_occlusion}
\end{figure}

\paragraph{Generative Flow Matching Head under Sustained Occlusion.}
When a leg stays hidden for many frames, several poses fit the same 2D tracks. We therefore also evaluated an Optimal-Transport Flow Matching~\cite{lipman2023flow} head that draws four samples and keeps the best one by 2D error, stance height, slip, and acceleration. It was trained on the same clips and targets, but it also takes the quality scores as input, and one or two legs were masked for $8$--$24$ frames in a quarter of its windows. \Cref{fig:app_flow_occlusion} hides two legs for $20$ frames in head-on views of the $11$ held-out mocap takes. Against an earlier regression network without travel-aware training or camera augmentation ($0.0649\,S$ and $0.141\,S/\mathrm{s}$), Flow Matching lowers occluded-leg MPJPE to $0.0555\,S$ and stance slip to $0.118\,S/\mathrm{s}$. With travel-aware training, PhysFauna reaches $0.0548\,S$ and $0.126\,S/\mathrm{s}$ in a single pass, although it never saw such occlusions. Without occlusion, Flow Matching has slightly higher side-view 3D error ($0.0448$ vs.\ $0.0433\,S$) and wild 2D residual ($5.96$ vs.\ $5.89\text{ px}$), and takes about ten times as long on the GPU ($31.1\text{ ms}$ per clip against $3.1\text{ ms}$ for the earlier regression network in the same timing run). We therefore retain deterministic regression as our interactive default in the main paper.

\end{document}